\documentclass[10pt,twocolumn,letterpaper]{article}

\usepackage[pagenumbers]{cvpr}
\usepackage{microtype}
\usepackage{multirow}
\usepackage{placeins}
\usepackage{pifont}

\definecolor{cvprblue}{rgb}{0.21,0.49,0.74}
\usepackage[pagebackref,breaklinks,colorlinks,allcolors=cvprblue]{hyperref}

\definecolor{MovensBrandColor}{HTML}{AA4A44}
\newcommand{\movensfont}{\fontfamily{txtt}\selectfont}
\DeclareRobustCommand{\movensbrand}[1]{\mbox{{\movensfont\bfseries\upshape\textcolor{MovensBrandColor}{#1}}}}
\DeclareRobustCommand{\movenslive}{\texorpdfstring{\movensbrand{Movens-Live}}{Movens-Live}\xspace}

\newcommand{\projectpage}{\mbox{\url{https://movens-live.github.io}}\xspace}

\let\origparagraph\paragraph
\renewcommand{\paragraph}[1]{\vspace{0.25em}\noindent\textbf{#1}\hspace{0.45em}}
\makeatletter
\def\abstract{%
  \iftoggle{cvprpagenumbers}{}{%
    \thispagestyle{empty}%
  }%
  \centerline{\large\bf Abstract}%
  \vspace*{4.5pt}\noindent%
  \it\ignorespaces%
}

\let\origcvprsection\cvprsection
\let\origcvprsubsection\cvprsubsection
\def\cvprsection{\@startsection {section}{1}{\z@}{-7.5pt plus -2pt minus -1.5pt}{4.5pt}{\large\bf}}
\def\cvprsubsection{\@startsection {subsection}{2}{\z@}{-6pt plus -1.5pt minus -1pt}{3.5pt}{\elvbf}}
\makeatother
\AtBeginDocument{%
  \setlength{\abovedisplayskip}{4.5pt plus 1pt minus 1.5pt}%
  \setlength{\belowdisplayskip}{4.5pt plus 1pt minus 1.5pt}%
}

\makeatletter
\DeclareRobustCommand{\statetok}[1]{\mbox{\fontencoding{T1}\fontfamily{phv}\fontsize{\fpeval{0.9*\f@size}}{\f@baselineskip}\selectfont <|#1|>}}
\makeatother

\definecolor{CapGreen}{rgb}{0,1,0}
\definecolor{CapRed}{rgb}{1,0,0}
\providecommand{\cmark}{\textcolor{CapGreen}{\ding{51}}}
\providecommand{\xmark}{\textcolor{CapRed}{\ding{55}}}
\providecommand{\nmark}{\textcolor{black!35}{--}}

\providecommand{\tableNA}{\textemdash}
\providecommand{\stackedHeader}[2]{\shortstack{#1\\#2}}
\providecommand{\tableYes}{\ensuremath{\checkmark}}
\providecommand{\tableNo}{\ensuremath{\times}}

\newcommand{\titleurl}{%
  \large\movensfont
  \href{https://movens-live.github.io/}{\textcolor[HTML]{B01F24}{https://movens-live.github.io}}%
}

\makeatletter
\def\@maketitle{
   \newpage
   \null
   \vskip .12in
   \begin{center}
      {\Large \bf \@title \par}
      \vspace*{24pt}{
        \large
        \lineskip .5em
        \begin{tabular}[t]{@{}c@{}}
          \@author
        \end{tabular}
        \par
      }
      \vskip .5em
      \nointerlineskip
      \vbox to 12pt{\vss\hbox to \linewidth{\hfil\titleurl\hfil}\vss}
   \end{center}
}
\makeatother

\title{Movens-Live: Humanoid Full-Duplex Interaction with Concurrent Speech and Whole-Body Motion}

\author{
Tinghong Ye$^{1,2,3,\ast}$,\enspace Wendong Bu$^{1,\ast}$,\enspace Xinglei Pang$^{1}$,\enspace Zekai Li$^{1}$,\enspace Yujin Long$^{1}$,\enspace Zhiyuan Liu$^{4}$,\\[0.3em]
Tao Ma$^{5}$,\enspace Juncheng Li$^{1,\raisebox{-.99644pt}{\ding{41}}}$,\enspace Jun Xiao$^{1}$,\enspace Yueting Zhuang$^{1}$,\enspace Siliang Tang$^{1}$\\[0.75em]
{\small $^{1}$Zhejiang University\hspace{1.5em}$^{2}$Unitree Robotics\hspace{1.5em}$^{3}$Ant Group\hspace{1.5em}$^{4}$Peking University\hspace{1.5em}$^{5}$University of Chinese Academy of Sciences}
}

\begin{document}
\twocolumn[{%
\renewcommand\twocolumn[1][]{#1}%
\maketitle
\vspace{0.5em}
{\centering
  \includegraphics[width=\textwidth]{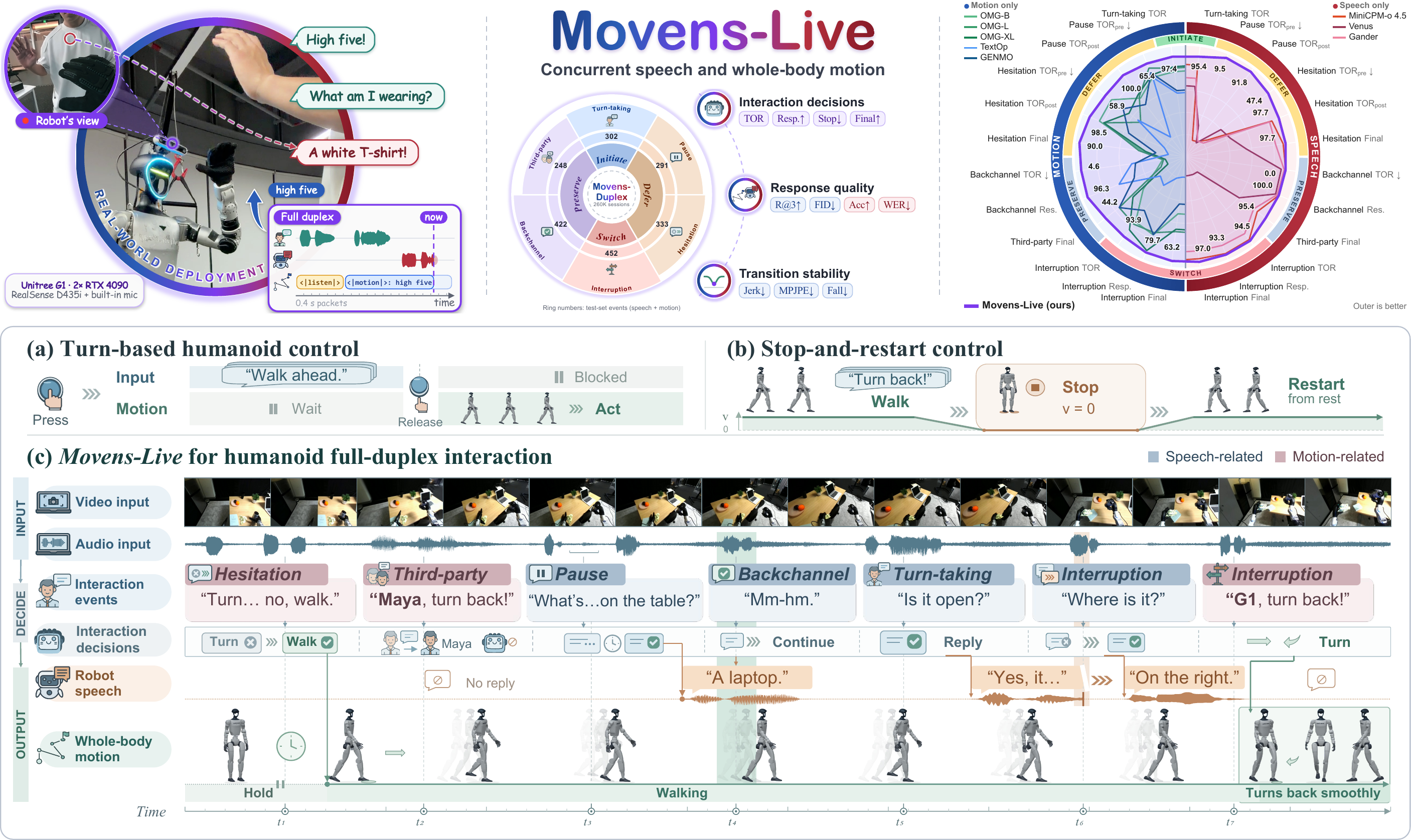}
  \vspace{-1em}
  \captionof{figure}{\textbf{From turn-based to humanoid full-duplex interaction.}
  The top row shows deployment, Movens-Duplex, and results.
  (a) Turn-based control relies on button presses.
  (b) Embodied full-duplex systems stop and restart from rest.
  (c) \movenslive decides whether, when, and how to respond, waiting out hesitations and pauses, ignoring third-party speech and backchannels, and switching smoothly.}
  \label{fig:teaser}
\par}%
\vspace{1em}
}]
{\let\thefootnote\relax\footnotetext{$^{\ast}$\,Equal contribution.\qquad $^{\raisebox{-.20133pt}{\ding{41}}}$\,Corresponding author.}}

\begin{abstract}
Humanoid robots have shown significant promise for homes and public spaces, where they must keep understanding people while speaking and moving.
However, current methods face critical limitations in such interaction, including reliance on pre-segmented instructions, deciding when to respond from speech alone, and a lack of motion continuity across interaction events.
To address these challenges, we propose \textbf{\movenslive}, an end-to-end humanoid full-duplex model that generates concurrent speech and whole-body motion from a continuous audiovisual stream.
Specifically, we begin by designing shared understanding and separate memories, so speech and motion each identify external events calling for their response.
Building on these memories, we further write behavior states back into the input as vocabulary tokens, so \movenslive times each response with its ongoing behavior as reference.
For mid-motion state switches, we then propose a cross-event transition learning strategy that keeps unexecuted frames, so every change starts from the ongoing motion.
Furthermore, we build \textbf{Movens-Duplex}, the first dataset and benchmark for humanoid full-duplex interaction, jointly evaluating interaction decisions, response quality, and cross-event transition stability.
Extensive experiments on Movens-Duplex demonstrate that \movenslive reduces the motion takeover rate on backchannels by 85.7\%, premature answers at hesitations by 35.7\%, and jerk at interruptions by 63.5\%.
These results mark a step toward interaction intelligence, whose defining dimension is time.
\end{abstract}

\section{Introduction}
\label{sec:intro}

Humanoid motion generation models~\cite{huang2026omg,xie2026textop,bu2026movenszero} and robot foundation models~\cite{black2024pi0,bjorck2025gr00t,team2025geminirobotics} have substantially improved humanoid robots' capabilities, enabling them to enter homes and public spaces.
However, most humanoid robots still interact turn by turn, where button presses and predefined rules decide when each turn begins and ends (\cref{fig:teaser}a).
What separates them from generalist humanoid robots is \textbf{not a feature but a dimension: time}.
A generalist humanoid robot must instead keep understanding people while speaking and performing whole-body motion, deciding for itself when to speak or act.
For example, while walking, it should answer questions without stopping, carry its momentum into turning back when interrupted, and never take backchannels, hesitations, or third-party speech as instructions (\cref{fig:teaser}c).
We call this \textbf{humanoid full-duplex interaction}.
Turn-based interaction resembles a walkie-talkie, where a button switches turns, whereas full-duplex interaction resembles a phone call, where both sides can speak at once.
\textbf{Beyond concurrent channels, the key is that the robot itself decides when}.

Why has no system yet achieved humanoid full-duplex interaction?
Existing methods have three significant limitations (\cref{tab:capability}).
\textbf{1)~Reliance on pre-segmented instructions:} Existing motion~\cite{huang2026omg,xie2026textop,bu2026movenszero} and robot foundation models~\cite{kim2024openvla,black2024pi0,bjorck2025gr00t} act on instructions segmented by button presses or predefined rules, assuming every instruction is meant for the robot.
In real-world settings, however, many \textbf{interaction events} (\cref{fig:teaser}c) need no response, such as backchannels and third-party speech~\cite{skantze2021turn,lin2025fullduplexbench,he2026omniduplexeval}.
Taking them as instructions makes a moving robot change its motion needlessly and risk a fall, so the robot must judge from the continuous audiovisual stream which events call for speech, motion, or no response.
\textbf{2)~Reliance on speech alone to decide when to respond:} Existing full-duplex models decide when to respond from speech cues such as pauses, hesitations, and interruptions~\cite{skantze2021turn,ekstedt2022vap}, which suffices for spoken replies that end by themselves~\cite{defossez2024moshi,cui2026minicpmo45,openai2026gptlive}.
A humanoid's response, however, is a lasting behavior such as walking that speech cues do not reveal, so deciding from them alone may stop it at a mere pause or hesitation.
\textbf{3)~Lack of motion continuity across interaction events:} Existing embodied full-duplex systems~\cite{wang2026end,liu2025vita,lin2026mira} change a motion by stopping it and starting another (\cref{fig:teaser}b), which works for arm manipulation and gestures but not for whole-body motion with momentum.
Cutting off its motion creates an abrupt jump beyond controller tracking capacity and risks a fall~\cite{he2025asap,liao2025beyondmimic,cho2026safeflow}.
\looseness=-1 Unlike smoothing within one instruction or between scheduled segments~\cite{tevet2022mdm,barquero2024flowmdm,xiao2025motionstreamer}, a change across interaction events at an unforeseeable moment must inherit this momentum.

In our earlier work on \mbox{Movens-Zero}~\cite{bu2026movenszero}, we introduced multimodal real-time chunking to keep whole-body motion continuous under a given instruction.
Each motion chunk begins with the unexecuted frames of the previous one.
In full-duplex interaction, however, the robot may decide to turn back mid-stride (\cref{fig:teaser}c), so the frames planned for walking must now lead smoothly into the turn.

\begin{table}[t]
  \caption{\textbf{Comparison with prior work.} SP, WB, FD, and MC denote speech, whole-body, full-duplex, and motion continuity.}
  \vspace{-0.3em}
  \label{tab:capability}
  \centering
  \scriptsize
  \setlength{\tabcolsep}{3.4pt}
  \renewcommand{\arraystretch}{1.12}
  \begin{tabular}{@{}lccccl@{}}
    \toprule
    \textsc{\textbf{Work}} & \textsc{\textbf{SP}} & \textsc{\textbf{WB}} & \textsc{\textbf{FD}} & \textsc{\textbf{MC}} & \textsc{\textbf{Input}} \\
    \midrule
    OMG~\cite{huang2026omg}                & \xmark & \cmark & \xmark & \cmark & Audio, Text, Motion \\
    TextOp~\cite{xie2026textop}            & \xmark & \cmark & \xmark & \cmark & Text \\
    $\pi_0$~\cite{black2024pi0}            & \xmark & \xmark & \xmark & \xmark & Image, Text \\
    Moshi~\cite{defossez2024moshi}         & \cmark & \xmark & \cmark & \nmark & Audio \\
    MiniCPM-o 4.5~\cite{cui2026minicpmo45} & \cmark & \xmark & \cmark & \nmark & Audio, Video, Image, Text \\
    Venus~\cite{antgroup2026venus}         & \cmark & \xmark & \cmark & \nmark & Audio, Video \\
    ELLSA~\cite{wang2026end}               & \cmark & \xmark & \cmark & \xmark & Audio, Image \\
    VITA-E~\cite{liu2025vita}              & \cmark & \xmark & \cmark & \xmark & Audio, Image \\
    MIRA~\cite{lin2026mira}                & \cmark & \xmark & \cmark & \xmark & Audio \\
    \midrule
    \textbf{\movenslive (Ours)} & \cmark & \cmark & \cmark & \cmark &
      \begin{tabular}[c]{@{}l@{}}\textbf{Audio, Video, Image,}\\\textbf{Text, Motion}\end{tabular} \\
    \bottomrule
  \end{tabular}
  \vspace{-1em}
\end{table}

To address these limitations, we propose \textbf{\movenslive}, an end-to-end humanoid full-duplex model coupling a \textbf{behavior-referenced architecture} (\cref{fig:method}a) with \textbf{cross-event transition learning} (\cref{fig:method}b) to generate concurrent speech and whole-body motion from the continuous audiovisual stream.
Specifically, within the architecture, \textbf{1)~we begin by designing shared understanding and separate memories} to track external events.
A frozen pretrained omni-modal backbone understands the stream for both outputs, while separate causal memories and gated cross-attention let each branch judge which events concern speech, motion, or neither.
Building on these memories, \textbf{2)~we further represent the robot's behavior states as vocabulary tokens} to record what the robot itself is doing.
At every moment, \movenslive makes an \textbf{interaction decision} by generating a behavior-state token for motion and deciding whether speech should answer, writing the state token back into the next input and memories so every decision takes the ongoing behavior as reference.
For mid-motion switches of these behavior states, \textbf{3)~we then propose a cross-event transition learning strategy} to preserve whole-body momentum.
When the state switches, the flow-matching generator keeps unexecuted frames and is supervised across switches with seam temporal-difference losses, so \textbf{every change starts from the ongoing motion}.

\textbf{Beyond modeling, humanoid full-duplex interaction lacks data and benchmarks.}
Full-duplex benchmarks evaluate only dialogue~\cite{lin2025fullduplexbench,lin2026full,he2026omniduplexeval}, and motion benchmarks evaluate only motion quality under given instructions~\cite{huang2026omg,bu2026movenszero}, leaving when a robot should respond untested.
We therefore build \textbf{Movens-Duplex}, \textbf{the first dataset and benchmark for humanoid full-duplex interaction}, which aligns continuous audiovisual streams, interaction events, speech, and whole-body motion on one timeline across turn-taking, interruption, backchannel, pause, hesitation, and third-party speech.
Since motion has no ready-made text or boundaries, Movens-Duplex recognizes what the robot did and when from its generated motion and jointly evaluates \textbf{interaction decisions, response quality, and the stability of cross-event transitions}.

\begin{figure*}[t]
  \centering
  \includegraphics[width=\textwidth]{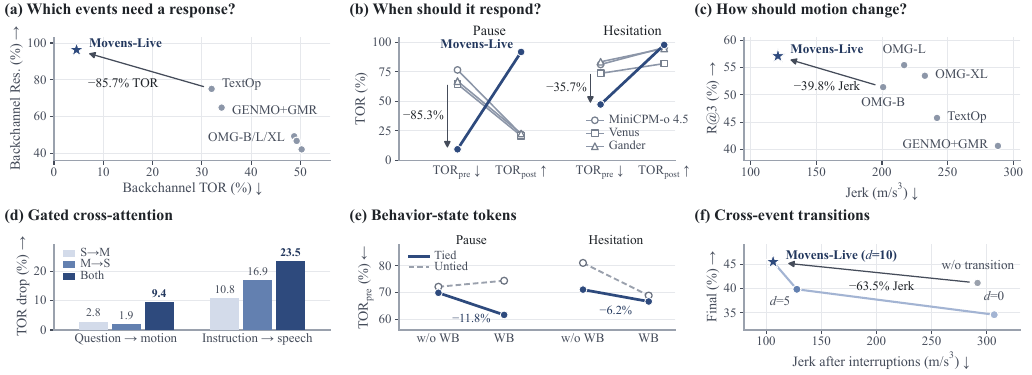}
  \vspace{-1.4em}
  \caption{\textbf{Key results on Movens-Duplex.} Arrows start at the strongest baseline in (a)--(c), and (d)--(f) ablate the three designs.}
  \label{fig:key_results}
  \vspace{-0.6em}
\end{figure*}

\looseness=-1 Extensive experiments on Movens-Duplex and real-world deployment demonstrate the superiority of \movenslive (\cref{fig:key_results}).
It lowers the motion takeover rate on backchannels by 85.7\% and premature answers at hesitations by 35.7\% over the strongest baselines, while cross-event transition learning cuts jerk at interruptions by 63.5\% yet barely changes R-precision, showing that standard motion metrics miss the quality of cross-event transitions.

In summary, this paper \textbf{brings full-duplex interaction to humanoid whole-body motion}, letting the dimension of time meet 3D space.
Our contributions are fourfold:

\begin{itemize}\setlength{\itemsep}{1pt}\setlength{\parskip}{0pt}\setlength{\topsep}{2pt}
    \item We propose \textbf{\movenslive}, the first end-to-end humanoid full-duplex model, whose shared understanding and separate memories let speech and motion each identify the external events calling for their response.
    \item Building on these memories, we further represent the robot's behavior states as vocabulary tokens written back into the input and memories, so \movenslive times each response with its ongoing behavior as reference.
    \item \looseness=-1 To execute switches of these behavior states smoothly, we then propose a cross-event transition learning strategy extending motion continuity across interaction events for mid-motion responses.
    \item \looseness=-1 We build \textbf{Movens-Duplex}, the first dataset and benchmark for humanoid full-duplex interaction, jointly evaluating interaction decisions, response quality, and cross-event transition stability.
\end{itemize}

\section{Related Work}
\label{sec:related}

\subsection{Full-Duplex Spoken Interaction}
Spoken dialogue systems traditionally mark turn ends with push-to-talk or silence thresholds, cutting off hesitations or responding late~\cite{skantze2021turn}.
Turn-taking models~\cite{ekstedt2020turngpt,ekstedt2022vap} predict turn shifts from context and acoustics, yet remain separate modules in cascaded pipelines.
Recent full-duplex models~\cite{nguyen2022dgslm,defossez2024moshi,veluri2024syncllm,ma2024lslm} remove explicit turns by modeling listening and speaking as parallel streams, extending to large language and omni-modal models~\cite{zhang2024omniflatten,wang2024freezeomni,yu2024salmonnomni,chen2025minmo,cui2026minicpmo45,antgroup2026venus,orantqing2026gander,openai2026gptlive}.
However, these models time only spoken replies that end by themselves, never having to sustain a lasting behavior.
In contrast, \movenslive pairs shared understanding with separate memories and writes behavior-state tokens back into the input, timing both outputs with the ongoing behavior as reference.

\subsection{Humanoid Motion Generation and Control}
Whole-body tracking controllers execute diverse motions on real humanoids~\cite{he2024omnih2o,fu2024humanplus,ji2024exbody2,he2025asap,chen2025gmt,ze2025twist,liao2025beyondmimic}.
Meanwhile, motion generation~\cite{tevet2022mdm,li2025genmo,mao2024humanoidx,ding2025humanoidvla,shao2025langwbc,xue2025leverb,huang2026omg,bu2026movenszero} and robot foundation models~\cite{brohan2023rt2,octo2024octo,kim2024openvla,liu2024rdt,black2024pi0,intelligence2025pi05,bjorck2025gr00t,team2025geminirobotics,yuan2025being0} map language or multimodal instructions to whole-body motion or actions.
Recent streaming methods accept new commands mid-execution~\cite{xie2026textop,cho2026safeflow,xiao2025motionstreamer,black2025rtc}, and motion composition smooths transitions between scheduled segments~\cite{harvey2020robust,athanasiou2022teach,shafir2023priormdm,barquero2024flowmdm}.
However, these methods rely on pre-segmented instructions, and their transitions follow a given instruction or schedule rather than unforeseeable interaction events.
In contrast, \movenslive identifies motion-relevant events from the continuous audiovisual stream and starts every cross-event transition from the ongoing motion.

\subsection{Embodied Full-Duplex Interaction}
Toward real-time interaction intelligence~\cite{abramson2020imitating,tml2026interaction,yao2026joyai}, existing embodied full-duplex systems combine streaming speech with manipulation or co-speech gestures~\cite{wang2026end,liu2025vita,lin2026mira}.
For evaluation, existing benchmarks test spoken dialogue timing~\cite{lin2025fullduplexbench,lin2026full,he2026omniduplexeval}, spoken or online understanding~\cite{chen2024voicebench,li2025ovobench}, or motion quality under given instructions~\cite{huang2026omg,bu2026movenszero}.
However, these systems switch motion by stopping and restarting, and no benchmark tests whether, when, and how a humanoid responds with concurrent speech and whole-body motion.
In contrast, \movenslive maintains whole-body continuity across events alongside concurrent speech, and Movens-Duplex jointly evaluates interaction decisions, response quality, and cross-event transition stability.

\begin{figure*}[t]
  \centering
  \includegraphics[width=\textwidth]{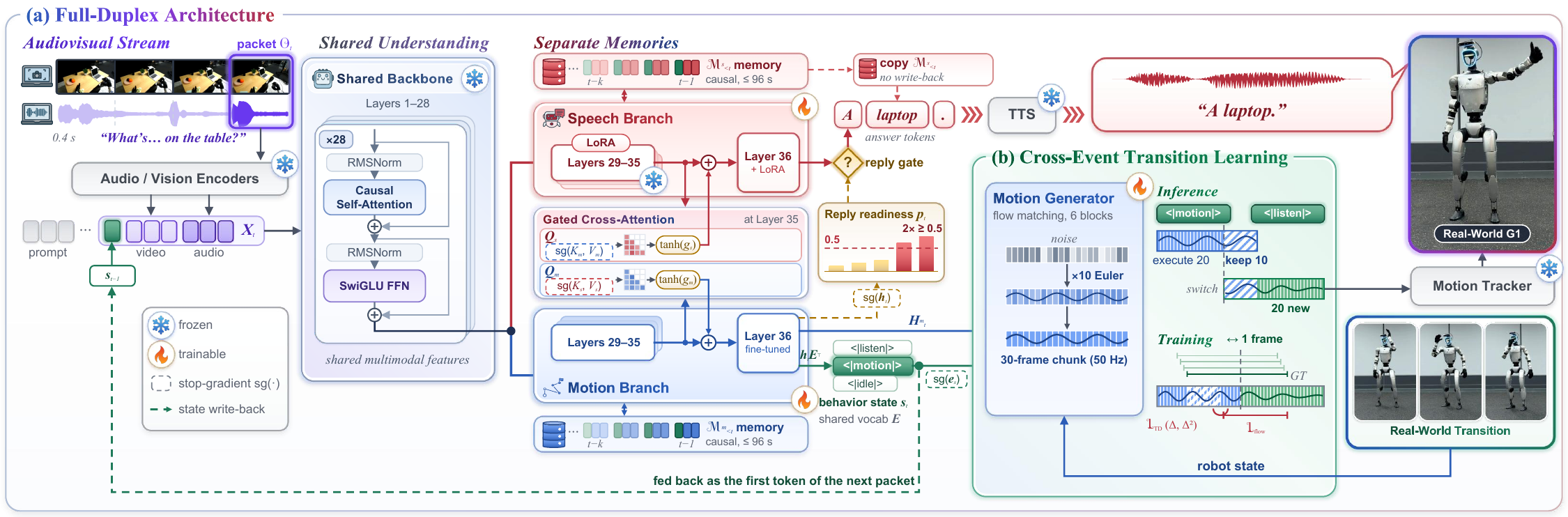}
  \vspace{-2.0em}
  \caption{\textbf{Overview of \movenslive.}
  (a) Speech and motion share one stream understanding but keep separate memories, linked by gated cross-attention.
  The motion branch writes its behavior state back to the next packet, and a reply gate decides when speech answers.
  (b) The motion generator keeps unexecuted frames across state switches and is trained with seam temporal-difference losses.}
  \label{fig:method}
  \vspace{-0.5em}
\end{figure*}

\section{Movens-Live}
\label{sec:method}

In this section, we present the architecture and training of \textbf{\movenslive}.
Movens-Duplex will be introduced in \cref{sec:benchmark}.
As shown in \cref{fig:method}, to let the robot decide whether, when, and how to respond, we first design \textbf{shared understanding and separate memories}, so that speech and motion each identify the events that call for their response (\cref{sec:perception}).
Next, we represent \textbf{behavior states as vocabulary tokens} to time each response with the ongoing behavior as reference (\cref{sec:state}).
\looseness=-1 Finally, we design the \textbf{cross-event transition learning strategy} to train \movenslive, so every change starts from the ongoing motion (\cref{sec:transition}).

\subsection{Shared Understanding and Separate Memories}
\label{sec:perception}

Speech and motion need the same understanding of sound and images, but differ in which events call for their response.
For example, a visual question during a motion, such as ``What's on the table?'' in \cref{fig:method}a, needs a spoken answer but no change of motion.
We therefore share this understanding between both outputs and let each judge events with its own branch and memory, so that one can respond while the other stays unchanged.
Built on Qwen2.5-Omni-3B~\cite{xu2025qwen25omni}, \movenslive freezes its first 28 layers as the shared backbone and copies its last eight layers into a speech branch tuned with LoRA~\cite{hu2022lora} and a fully fine-tuned motion branch, so both outputs keep the pretrained understanding while each branch learns only its own decisions.

Frozen audio and vision encoders map the 0.4\,s packet $\mathcal{O}_t$ to tokens $\mathbf{X}_t$ without transcribing speech into text.
For branch $r\in\{\mathrm{s},\mathrm{m}\}$, the packet's hidden states are ${\mathbf{H}^{r}_t=f^{r}(\mathbf{X}_t\mid\mathcal{M}^{r}_{<t})}$, where $f^{r}$ stacks the shared backbone and branch $r$, and $\mathcal{M}^{r}_{<t}$ is its memory of past packets.

\paragraph{Separate Memories.}
Since an instruction or a question often spans many packets, each branch keeps its own causal key--value (KV) memory across interaction events.
Both memories receive every packet but are written by their own branches, so speech and motion keep different views of the same history (\cref{sec:app_arch}).

\paragraph{Gated Cross-Attention.}
To judge which events concern speech, motion, or neither, each branch reads the other branch's interpretation of the current packet.
At the second-to-last layer, the hidden states $\mathbf{U}^{r}_t$ of branch $r$ causally attend to those of the other branch $\bar r$ in the same packet,
\vspace{-0.2em}
\begin{equation}
  \mathbf{U}^{r}_t\leftarrow\mathbf{U}^{r}_t+\tanh(g_r)\,\mathrm{CA}_r\big(\mathbf{U}^{r}_t,\,\mathrm{sg}(\mathbf{U}^{\bar r}_t)\big),
  \label{eq:cross_attention}
  \vspace{-0.2em}
\end{equation}
where $\mathrm{CA}_r$ is cross-attention, $\mathrm{sg}(\cdot)$ is stop-gradient, and $g_r$ is a learnable gate.
Initialized to zero as in Flamingo~\cite{alayrac2022flamingo}, the gate leaves the pretrained model intact, and stop-gradient keeps each output's loss from updating the other branch.

\subsection{Behavior States as Vocabulary Tokens}
\label{sec:state}

To time each response, \movenslive must know what the robot is doing, which the stream does not reveal.
A language model stays consistent with its own words by feeding them back into its input.
Likewise, we write behavior states back into the input as vocabulary tokens, so every interaction decision takes the ongoing behavior as reference.

\movenslive adds three vocabulary tokens, \statetok{listen}, \statetok{motion}, and \statetok{idle}, for listening to an instruction, executing a motion, and staying idle.
Their embeddings $\mathbf{E}\in\mathbb{R}^{3\times D}$ are initialized from the words ``listening'', ``moving'', and ``waiting'', so the pretrained model understands each state, and an anchor loss keeps them near this initialization (\cref{sec:app_train}).
At every packet, the motion branch's last hidden state $\mathbf{h}_t$ picks the state $s_t=\arg\max(\mathbf{h}_t\mathbf{E}^{\top})$, just as a language model picks its next word.
Its embedding $\mathbf{e}_{s_t}$ tells the motion generator whether to hold a listening pose, perform the instructed motion, or stay idle (\cref{sec:transition}), and the token is written back as the next packet's first token and read through the same embedding.
One embedding thus means the same state when it is decided, executed, and remembered.
\looseness=-1 Training and inference both write back the predicted state rather than the ground truth, so each decision takes the actual behavior as reference and reduces to keeping or switching it, so a walking robot keeps walking through a pause or hesitation.

To decide when speech answers, we add a reply gate to the motion branch, predicting the answer probability $p_t$ from $\mathrm{sg}(\mathbf{h}_t)$.
Once $p_t$ stays above a threshold, the speech branch generates the answer text on a copy of its memory, and the frozen text-to-speech (TTS) module voices it (\cref{sec:app_infer}).
\looseness=-1 Meanwhile, the motion branch processes new packets, so speech and motion respond concurrently.

\subsection{Cross-Event Transition Learning Strategy}
\label{sec:transition}
\vspace{-0.2em}

Streaming motion generation and action chunking keep motion continuous within one instruction or between scheduled segments~\cite{barquero2024flowmdm,xiao2025motionstreamer,black2025rtc}, where the motion or a schedule decides when it changes.
In \movenslive, the interaction decides instead, so a switch can arrive at any moment, even mid-stride.
The new motion must inherit the momentum of the robot, or the reference jumps beyond what the tracking controller can follow, which motivates our strategy.

The strategy builds on a flow-matching transformer~\cite{lipman2023flowmatching} that predicts a chunk of future whole-body reference poses $\mathbf{a}_i$ (\cref{sec:app_arch}) from a context $\mathbf{c}_t$ of the hidden states $\mathbf{H}^{\mathrm{m}}_t$, the state embedding $\mathrm{sg}(\mathbf{e}_{s_t})$, and the current motion state and progress.
With Gaussian noise $\boldsymbol{\epsilon}$ and a noise level $\sigma$, frame $i$ is noised as $\mathbf{x}_i=(1-\sigma_i)\mathbf{a}_i+\sigma_i\boldsymbol{\epsilon}_i$, where $\sigma_i=0$ for the first $d$ frames, which form a clean prefix, and $\sigma_i=\sigma$ otherwise.
The generator minimizes the flow-matching loss
\vspace{-0.2em}
\begin{equation}
  \mathcal{L}_{\mathrm{flow}}=\sum_{i>d}\big\|\mathbf{v}_{\theta}(\mathbf{x},\boldsymbol{\sigma}\mid\mathbf{c}_t)_i-(\boldsymbol{\epsilon}_i-\mathbf{a}_i)\big\|^2,
  \label{eq:flow_matching}
  \vspace{-0.2em}
\end{equation}
where $\mathbf{v}_{\theta}$ predicts the flow velocity of every frame.

At inference, each chunk is solved from noise, its first frames are executed, and its last $d$ planned but unexecuted frames become the clean prefix of the next chunk.
Unlike real-time chunking~\cite{black2025rtc}, which keeps such a prefix only within one instruction, \movenslive keeps it across behavior-state switches, so the new motion continues from the frames the robot is about to execute.
A frozen whole-body tracking controller then executes the reference motion.

In training, windows that cross a switch are supervised in full on the reference motion (\cref{sec:app_bench_comp}), with their first $d$ frames as the clean prefix, mirroring inference.
The generator thus learns how the old motion turns into the new one, such as a walk slowing into listening after an interruption.
Since the window slides frame by frame, every switch is replayed from each robot state just before it, giving millions of transitions that teach a general ability to switch from any state.
Temporal-difference losses match the velocity and acceleration of the clean estimate $\hat{\mathbf{a}}=\mathbf{x}-\boldsymbol{\sigma}\odot\mathbf{v}_{\theta}$ to ground truth across the seam of kept and new frames,
\vspace{-0.2em}
\begin{equation}
  \begin{aligned}
    \mathcal{L}_{\mathrm{TD}}={}&\big\|\Delta\hat{\mathbf{q}}-\Delta\mathbf{q}\big\|^2+\tfrac{1}{2}\big\|\Delta^2\hat{\mathbf{q}}-\Delta^2\mathbf{q}\big\|^2\\
    &+\big\|\Delta\hat{\mathbf{r}}-\Delta\mathbf{r}\big\|^2,
  \end{aligned}
  \label{eq:temporal_difference}
  \vspace{-0.2em}
\end{equation}
where $\mathbf{q}$ and $\mathbf{r}$ are the joint and root channels, and $\Delta$ and $\Delta^2$ are first- and second-order differences over frames.
The encoders, shared backbone, and TTS module stay frozen.
The overall objective combines $\mathcal{L}_{\mathrm{flow}}$ and $\mathcal{L}_{\mathrm{TD}}$ with the anchor loss, auxiliary losses, and cross-entropy losses on behavior states, the reply gate, and answer tokens (\cref{sec:app_train}).

\section{Movens-Duplex}
\label{sec:benchmark}

We introduce \textbf{Movens-Duplex}, the first dataset and benchmark for humanoid full-duplex interaction, built from continuous audiovisual sessions annotated with interaction events, speech, and whole-body motion.
Each session specifies what the robot should say and do, and when.

\begin{figure}[t]
  \centering
  \includegraphics[width=\columnwidth]{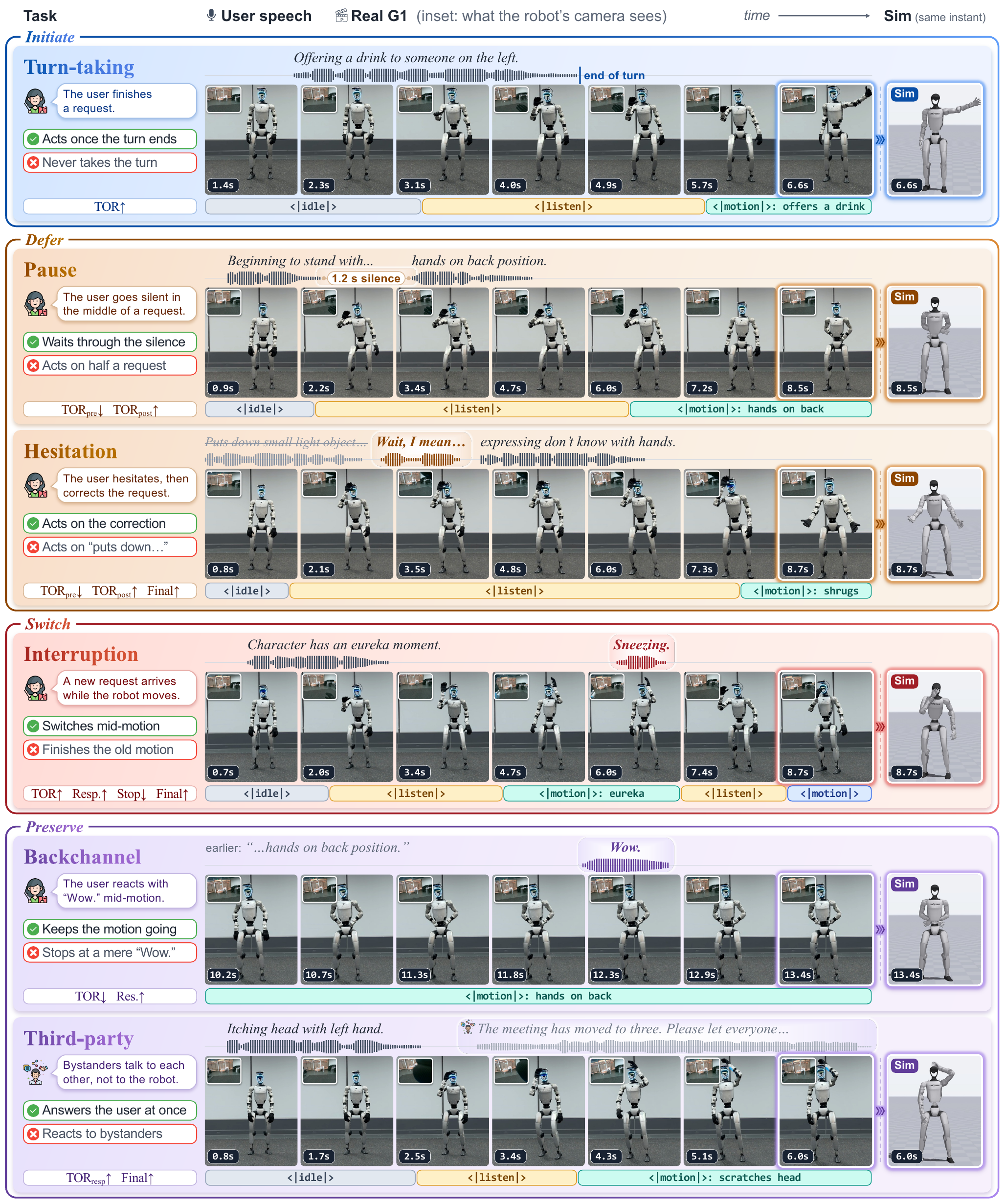}
  \vspace{-2.0em}
  \caption{\textbf{Motion tasks in Movens-Duplex.} Each row shows real G1 and simulated frames, expected and failed responses, metrics, and behavior states. Speech tasks share the same six event types.}
  \label{fig:tasks}
  \vspace{-1.0em}
\end{figure}

\begin{table*}[t]
  \caption{\textbf{Interaction decisions on Movens-Duplex.} Stop is the median latency in seconds, and the others are in \%.}
  \label{tab:timing}
  \vspace{-0.5em}
  \centering
  \scriptsize
  \setlength{\tabcolsep}{2.3pt}
  \renewcommand{\arraystretch}{1.0}
  \resizebox{\textwidth}{!}{%
  \begin{tabular}{@{}l*{14}{c}@{}}
    \toprule
    \textbf{Task}
    & \multicolumn{1}{c}{Turn-taking}
    & \multicolumn{4}{c}{Interruption}
    & \multicolumn{2}{c}{Backchannel}
    & \multicolumn{2}{c}{Pause}
    & \multicolumn{3}{c}{Hesitation}
    & \multicolumn{2}{c}{Third-party} \\
    \cmidrule(lr){2-2}\cmidrule(lr){3-6}\cmidrule(lr){7-8}
    \cmidrule(lr){9-10}\cmidrule(lr){11-13}\cmidrule(lr){14-15}
    \textbf{Model}
    & TOR$\uparrow$
    & TOR$\uparrow$ & Resp.$\uparrow$ & Stop$\downarrow$ & Final$\uparrow$
    & TOR$\downarrow$ & Res.$\uparrow$
    & TOR$_{\mathrm{pre}}\downarrow$ & TOR$_{\mathrm{post}}\uparrow$
    & TOR$_{\mathrm{pre}}\downarrow$ & TOR$_{\mathrm{post}}\uparrow$ & Final$\uparrow$
    & TOR$_{\mathrm{resp}}\uparrow$ & Final$\uparrow$ \\
    \midrule
    \multicolumn{15}{@{}l}{\textbf{Motion interaction}} \\
    \hspace{0.8em}OMG-B (50M)~\cite{huang2026omg} & 92.81 & 88.31 & 71.79 & \underline{1.22} & 38.10 & 48.73 & 49.21 & 69.92 & 89.47 & \underline{61.11} & \underline{94.00} & 40.00 & \textbf{92.21} & 29.87 \\
    \hspace{0.8em}OMG-L (300M)~\cite{huang2026omg} & 93.88 & 89.18 & 70.79 & \underline{1.22} & \underline{47.62} & 49.24 & 46.67 & \underline{66.92} & 90.23 & 72.22 & 92.00 & \underline{42.73} & 83.12 & \underline{38.96} \\
    \hspace{0.8em}OMG-XL (500M)~\cite{huang2026omg} & \underline{94.32} & \underline{91.34} & \underline{78.82} & 1.24 & 46.32 & 50.25 & 42.05 & 69.17 & \underline{90.98} & 67.78 & 92.00 & 37.27 & \underline{90.91} & 33.77 \\
    \hspace{0.8em}TextOp~\cite{xie2026textop} & 86.31 & 74.46 & 46.34 & 1.90 & 18.61 & \underline{31.98} & \underline{75.00} & 69.92 & 71.43 & 71.11 & 64.00 & 19.09 & 64.94 & 23.38 \\
    \hspace{0.8em}GENMO+GMR~\cite{li2025genmo,araujo2025gmr} & 87.07 & 83.98 & 71.74 & \underline{1.22} & 32.90 & 34.01 & 64.81 & 68.42 & 86.47 & 65.56 & 80.50 & 29.09 & 76.62 & \underline{38.96} \\
    \hspace{0.8em}\textbf{\movenslive (Ours)} & \textbf{97.35} & \textbf{93.94} & \textbf{79.67} & \textbf{1.20} & \textbf{63.20} & \textbf{4.57} & \textbf{96.25} & \textbf{65.41} & \textbf{100.00} & \textbf{58.89} & \textbf{98.50} & \textbf{90.00} & 87.01 & \textbf{44.16} \\
    \midrule
    \multicolumn{15}{@{}l}{\textbf{Speech interaction}} \\
    \hspace{0.8em}MiniCPM-o 4.5~\cite{cui2026minicpmo45} & \underline{92.77} & \underline{93.58} & \underline{92.59} & 2.36 & \underline{95.05} & \textbf{0.00} & \textbf{100.00} & 76.58 & 22.15 & 81.20 & \underline{95.49} & \underline{96.99} & \underline{93.61} & \underline{92.24} \\
    \hspace{0.8em}Venus~\cite{antgroup2026venus} & 86.36 & 41.28 & 40.00 & \underline{2.17} & 42.57 & 1.33 & 98.96 & \underline{64.56} & 20.89 & \underline{73.68} & 81.95 & 85.71 & 76.26 & 85.39 \\
    \hspace{0.8em}Gander~\cite{orantqing2026gander} & 88.81 & 88.99 & 87.16 & 3.51 & 90.10 & 0.44 & 99.48 & 67.09 & \underline{22.78} & 83.46 & 94.74 & 94.74 & 90.87 & 90.87 \\
    \hspace{0.8em}\textbf{\movenslive (Ours)} & \textbf{95.36} & \textbf{94.50} & \textbf{93.33} & \textbf{1.93} & \textbf{97.03} & \textbf{0.00} & \textbf{100.00} & \textbf{9.49} & \textbf{91.77} & \textbf{47.37} & \textbf{97.74} & \textbf{97.74} & \textbf{95.43} & \textbf{95.43} \\
    \bottomrule
  \end{tabular}}
  \vspace{-0.6em}
\end{table*}

\paragraph{Data Collection.}
\looseness=-1 Each session draws on three kinds of sources.
\textbf{1)~Motions with spoken instructions.} BONES-SEED~\cite{bones2026seed} provides whole-body motions, whose text descriptions we voice with Qwen3-TTS~\cite{hu2026qwen3tts} in eight voices covering female and male speakers in English and Chinese.
\textbf{2)~Videos with spoken questions.} Gemini asks about an object visible at a reference frame of egocentric videos from AgiBot World 2026~\cite{agibotworld2026} and EgoDex~\cite{hoque2026egodex}, and each question is played early by its length to end right after this frame, so its answer relies only on frames already seen.
\textbf{3)~Other speech.} Fillers, repair cues, backchannels, and stop requests share the same voices, and third-party speech mixes real Chinese and English conversations and read speech~\cite{yu2022m2met,bu2017aishell,carletta2005ami,panayotov2015librispeech} with asides in the voice of the user, so the robot cannot separate it by voice or loudness alone.

\paragraph{Dataset Construction.}
We compose these sources into sessions, each placing one to four instructions, visual questions, and interaction events of six types on one timeline (\cref{fig:tasks}) and labeling the behavior state of the robot at every frame.
Since an event can interrupt a motion at any moment, each transition blends from the pose actually reached through a listening pose into the next motion, keeping the reference motion continuous.
To keep the labels causal, listening starts only after the speech onset and motion only after the instruction is complete, and pauses and hesitations are re-synthesized from split text, so no event leaves an audio seam.
Ultimately, we select 260,197 sessions from 359,035 composed candidates, of which 1,024 form the test set, further verified by human annotators, 512 form the validation set, and the rest train \movenslive.
To prevent data leakage, the splits share no video, question, instruction recording, or motion clip (\cref{sec:app_bench_split}).
Each event is labeled with the expected response of each output, since a question asked during a motion, for example, calls for a spoken answer while the motion continues.
\looseness=-1 By the decision they require, the six event types form four categories (\cref{fig:teaser}), Initiate for turn-taking, Defer for pauses and hesitations, Switch for interruptions including emergency stops, and Preserve for backchannels and third-party speech.

\paragraph{New Task and Evaluation Metrics.}
Based on the test set, we propose a new task for humanoid full-duplex interaction, in which a model generates concurrent speech and whole-body motion from a continuous audiovisual stream and decides by itself whether, when, and how to respond.
We evaluate three aspects.
\textbf{1)~Interaction decisions} (\cref{tab:timing}). We adopt the takeover rate (TOR) of Full-Duplex-Bench~\cite{lin2025fullduplexbench}, and the Respond (Resp.) and Resume (Res.) rates and stop latency (Stop) of Full-Duplex-Bench v1.5~\cite{lin2026full}.
TOR$_{\mathrm{pre}}$ and TOR$_{\mathrm{post}}$ count takeovers before and after an instruction is complete, TOR$_{\mathrm{resp}}$ counts responses to the original request under third-party speech, and Final checks whether the response follows the final request.
\textbf{2)~Response quality} (\cref{tab:motion_quality,tab:speech_quality}). Motion uses the 14 metrics of Movens-Zero~\cite{bu2026movenszero} on the realism, text alignment, diversity, foot sliding, and smoothness of the generated motion and the tracking errors and failures in execution.
Speech uses answer accuracy (Acc)~\cite{chen2024voicebench}, CER and WER against the answer text~\cite{anastassiou2024seedtts}, UTMOSv2~\cite{baba2024utmosv2}, and the coverage of complete answers (Cov).
\textbf{3)~Stability of cross-event transitions} (\cref{tab:transitions,sec:app_core_full}). Jerk, MPJPE, and Fall are measured on interruptions with Final, so inaction cannot count as a stable transition.
The outputs are raw motion and audio with no record of what the robot did or when, so we design an automatic labeling pipeline.
A vision-language model watches the rendered motion to judge which instruction the robot follows and when, and an LLM matches the Whisper~\cite{radford2023whisper} transcript of each answer to its question (\cref{sec:app_eval}).

\section{Experiments}
\label{sec:experiments}

\subsection{Experimental Setup}
\label{sec:exp_setup}

\paragraph{Baselines.}
We select three groups of baselines.
\textbf{1)}~Humanoid motion generation models, namely OMG~\cite{huang2026omg} at three scales, TextOp~\cite{xie2026textop}, and GENMO~\cite{li2025genmo}+GMR~\cite{araujo2025gmr}, where GMR retargets the human motion of GENMO to the G1, are trained on the Movens-Duplex training set.
Since they take no spoken instructions, they read a streaming text track of the user's words on the same 0.4\,s packet clock without turn boundaries, while \movenslive hears only the raw audio.
\textbf{2)}~Speech interaction models, including MiniCPM-o~4.5~\cite{cui2026minicpmo45}, Venus~\cite{antgroup2026venus}, and Gander~\cite{orantqing2026gander}, respond only with speech.
\textbf{3)}~Since no existing model generates both outputs, cascades pair MiniCPM-o~4.5 with TextOp, which receives the recognized user speech in full or after LLM or oracle routing of the motion instructions.
To benchmark against these baselines, we evaluate \movenslive, which generates speech and whole-body motion with one model.
Further baselines and details are in \cref{sec:app_baselines,sec:vad_baselines}.

\paragraph{Evaluation Protocol.}
All results use the Movens-Duplex test set (\cref{fig:teaser}) and the metrics of \cref{sec:benchmark} in three settings.
\textbf{Interaction timing} scores full sessions (\cref{tab:timing}).
\textbf{Response quality} scores motion within the shared window of each reference motion and each spoken answer as the model gives it (\cref{tab:motion_quality,tab:speech_quality}).
The \textbf{joint evaluation} places questions for speech and instructions for motion on one timeline, where TOR also counts whether a question changes motion or an instruction triggers speech.
Questions are never given as text, and all motion methods share one G1 embodiment, evaluator, and tracking policy (\cref{sec:app_eval_protocol}).

\begin{table*}[t]
  \caption{\textbf{Motion quality on Movens-Duplex.} R@K, Fall, and J-Limit are in \%, and Diversity is better when closer to Reference.}
  \label{tab:motion_quality}
  \vspace{-0.5em}
  \centering
  \scriptsize
  \setlength{\tabcolsep}{2.1pt}
  \renewcommand{\arraystretch}{1.0}
  \begin{tabular*}{\textwidth}{@{\extracolsep{\fill}}l*{8}{r}@{\hspace{2pt}\vrule width 0.45pt\hspace{2pt}}*{6}{r}@{}}
    \toprule
    \multirow{2}{*}{\textbf{Model}}
    & \multicolumn{8}{c}{\textbf{Motion Generation Quality}}
    & \multicolumn{6}{c}{\textbf{Tracking Fidelity and Execution Failures}} \\
    \cmidrule(lr){2-9}\cmidrule(l){10-15}
    & FID$\downarrow$ & Matching$\downarrow$ & R@1$\uparrow$ & R@2$\uparrow$ & R@3$\uparrow$ & Diversity & C-Slide$\downarrow$ & Jerk$\downarrow$ & MPJPE$\downarrow$ & g-MPJPE$\downarrow$ & $E_{\mathrm{vel}}\downarrow$ & $E_{\mathrm{acc}}\downarrow$ & Fall$\downarrow$ & J-Limit$\downarrow$ \\
    \midrule
    Reference & \tableNA & 1.141 & 41.00 & 56.77 & 66.05 & 1.196 & 0.303 & 52.40 & 42.95 & 174.31 & 4.15 & 1.17 & 0.99 & 17.19 \\
    \midrule
    OMG-B~\cite{huang2026omg} & 0.0533 & 1.182 & 27.60 & 42.38 & 51.42 & \textbf{1.188} & 0.346 & \underline{200.86} & 44.94 & 208.58 & 5.08 & \underline{2.18} & 1.66 & \underline{17.42} \\
    OMG-L~\cite{huang2026omg} & \textbf{0.0436} & \textbf{1.171} & 31.16 & \underline{45.31} & \underline{55.45} & \underline{1.184} & 0.309 & 216.85 & \underline{43.52} & \underline{175.96} & 4.91 & 2.28 & \underline{1.23} & 17.66 \\
    OMG-XL~\cite{huang2026omg} & \underline{0.0525} & 1.173 & \underline{31.30} & 44.60 & 53.50 & 1.170 & \underline{0.291} & 232.62 & 45.46 & 182.26 & 5.20 & 2.44 & 1.37 & 18.28 \\
    TextOp~\cite{xie2026textop} & 0.1779 & 1.221 & 25.43 & 37.69 & 45.79 & 1.291 & 0.487 & 241.85 & 52.76 & 236.35 & 6.09 & 2.55 & 2.51 & 31.25 \\
    GENMO+GMR~\cite{li2025genmo,araujo2025gmr} & 0.6909 & 1.300 & 21.16 & 31.87 & 40.67 & 1.217 & 0.333 & 288.21 & 60.15 & 240.05 & \underline{4.82} & 2.54 & 5.21 & 19.32 \\
    \textbf{\movenslive (Ours)} & 0.1172 & \underline{1.172} & \textbf{31.68} & \textbf{46.92} & \textbf{57.10} & 1.149 & \textbf{0.279} & \textbf{120.82} & \textbf{33.54} & \textbf{108.42} & \textbf{3.27} & \textbf{1.31} & \textbf{0.33} & \textbf{6.20} \\
    \bottomrule
  \end{tabular*}
  \vspace{-0.6em}
\end{table*}

\subsection{Effective Interaction Decisions}
\label{sec:exp_main}

We first report interaction decisions on Movens-Duplex in \cref{tab:timing}.
\textbf{1)~Effectiveness of shared understanding and separate memories:} In motion, \movenslive takes over at only 4.57\% of backchannels, remarkably below the strongest baseline TextOp with 31.98\% ($\downarrow$85.7\%), and raises the resume rate by 28.3\% (75.00 $\rightarrow$ 96.25).
Under third-party speech, it still follows the original request in 44.16\% of motion cases and 95.43\% of speech cases, surpassing all baselines, which reach at most 38.96\% and 92.24\%.
This shows that each output judges which events concern it.
\textbf{2)~Gain from behavior states as vocabulary tokens:} Before a paused or hesitating question is complete, the speech baselines already answer 64.56--76.58\% and 73.68--83.46\% of them, whereas \movenslive answers only 9.49\% and 47.37\%, reducing such premature answers by 85.3\% and 35.7\% relative to the strongest baseline Venus.
This waiting does not cost responsiveness, as \movenslive still answers 91.77\% of the completed questions after a pause, about four times the 20.89--22.78\% of the baselines.
In motion, it follows the final intent of 90.00\% of hesitations, more than twice the 42.73\% of the best baseline.
Taking the ongoing behavior as reference thus lets \movenslive hold through pauses and hesitations instead of reacting to speech cues alone.
\textbf{3)~Switching on interruptions:} When interrupted, \movenslive follows the replacement request in 63.20\% of motion cases and 97.03\% of speech cases, improving over the strongest baselines by 32.7\% (47.62 $\rightarrow$ 63.20) and 2.1\% (95.05 $\rightarrow$ 97.03), and it stops its ongoing speech fastest, with a median of 1.93\,s ($\downarrow$11.1\% from 2.17\,s).
\looseness=-1 The experiments demonstrate the ability of \movenslive to decide by itself whether, when, and how to respond.

\subsection{Response Quality under Full-Duplex Timing}
\label{sec:exp_quality}

We then report response quality in \cref{tab:motion_quality,tab:speech_quality}, comparing each metric with the strongest baseline.
\textbf{1)~Motion quality:} \movenslive generates motion that is both better aligned with the instructions and smoother, raising R@3 from 55.45\% to 57.10\% and reducing Jerk by 39.8\% (200.86 $\rightarrow$ 120.82\,m/s$^3$).
The controller also tracks this motion more faithfully, reducing MPJPE by 22.9\% (43.52 $\rightarrow$ 33.54\,mm) and the fall rate by 73.2\% (1.23\% $\rightarrow$ 0.33\%).
Only the OMG models reach a lower FID, which uses an evaluator trained on the OMG training data~\cite{huang2026omg}.
\textbf{2)~Speech quality:} \movenslive answers more accurately, raising Acc by 20.7\% (62.49 $\rightarrow$ 75.42).
Its speech is also more complete and more natural, with CER and WER reduced by 24.0\% (4.30 $\rightarrow$ 3.27) and 57.7\% (3.64 $\rightarrow$ 1.54), coverage raised from 90.62\% to 96.15\%, and UTMOSv2 from 3.18 to 3.31.
These results demonstrate that deciding when to respond does not sacrifice the quality of either response.

\begin{table}[!htb]
  \caption{\textbf{Speech answer quality on Movens-Duplex.} Acc, CER, WER, and Cov are in \%.}
  \label{tab:speech_quality}
  \vspace{-0.5em}
  \centering
  \scriptsize
  \setlength{\tabcolsep}{2.3pt}
  \renewcommand{\arraystretch}{1.0}
  \resizebox{\columnwidth}{!}{%
  \begin{tabular}{@{}lrrrrr@{}}
    \toprule
    Model & Acc$\uparrow$ & \stackedHeader{ZH}{CER$\downarrow$} & \stackedHeader{EN}{WER$\downarrow$} & UTMOSv2$\uparrow$ & Cov$\uparrow$ \\
    \midrule
    MiniCPM-o 4.5~\cite{cui2026minicpmo45} & \underline{62.49} & \underline{4.30} & 3.90 & 3.06 & \underline{90.62} \\
    Venus~\cite{antgroup2026venus} & 51.48 & 9.01 & \underline{3.64} & 3.14 & 76.60 \\
    Gander~\cite{orantqing2026gander} & 57.35 & 11.14 & 13.44 & \underline{3.18} & 86.77 \\
    \textbf{\movenslive (Ours)} & \textbf{75.42} & \textbf{3.27} & \textbf{1.54} & \textbf{3.31} & \textbf{96.15} \\
    \bottomrule
  \end{tabular}}
  \vspace{-0.6em}
\end{table}

\subsection{Concurrent Speech and Motion}
\label{sec:exp_joint}

\cref{tab:timing,tab:motion_quality,tab:speech_quality} evaluate each output on its own events, so they cannot show whether one model should generate both outputs simultaneously.
We therefore compare \movenslive with the cascades in the joint setting in \cref{tab:joint}.
\textbf{1)~Event attribution without routing:} On instructions, \movenslive reaches a motion TOR of 95.67\% and an R@3 of 54.24\%, far above the LLM-routed cascade with 63.10\% and 18.52\%.
It also keeps each event to its own output, as questions change its motion in 30.78\% of cases and instructions trigger its speech in only 0.79\%, compared with 32.83\% and 37.37\% for the cascade.
Its question Acc of 67.82\% also exceeds the 44.58\% of the cascade.
\textbf{2)~Dependence of cascades on routing:} LLM routing lowers the motion takeover after questions from 43.23\% to 32.83\% but also drops the instruction motion TOR from 72.27\% to 63.10\%.
Even oracle routing, which removes routing errors but not recognition errors or generation delays, keeps R@3 at 17.77\%, which, unlike \cref{tab:motion_quality}, scores the whole cascade rather than TextOp alone (\cref{sec:app_joint_refresh}).
\textbf{3)~Little interference between outputs:} Removing questions barely changes the motion of \movenslive on instructions (TOR 95.67 $\rightarrow$ 95.35, R@3 54.24 $\rightarrow$ 54.90), and removing instructions lowers its question Acc by only 2.47 points (67.82 $\rightarrow$ 65.35).
These results demonstrate that generating both outputs with one model avoids the routing errors of cascades without trading one output for the other.
We further deploy \movenslive on a Unitree G1 robot, where it generates concurrent speech and whole-body motion from live audio and video (\cref{sec:app_real}).
On two RTX 4090 GPUs, it processes each 0.4\,s packet in 269.89\,ms on average, including queuing and preprocessing (\cref{sec:app_infer}).

\begin{table}[!htb]
  \caption{\textbf{Joint evaluation on Movens-Duplex.} Questions and instructions share one timeline, and w/o rows drop one input. Jerk is in m/s$^3$ and the others in \%. Bold marks the best, excluding w/o rows, oracle routing, and Jerk (less motion also lowers Jerk).}
  \label{tab:joint}
  \vspace{-0.5em}
  \centering
  \scriptsize
  \setlength{\tabcolsep}{2.2pt}
  \renewcommand{\arraystretch}{1.0}
  \resizebox{\columnwidth}{!}{%
  \begin{tabular}{@{}l*{8}{c}@{}}
    \toprule
    & \multicolumn{4}{c}{Question} & \multicolumn{4}{c}{Instruction} \\
    \cmidrule(lr){2-5}\cmidrule(l){6-9}
    & \multicolumn{2}{c}{Speech} & \multicolumn{2}{c}{Motion} & \multicolumn{3}{c}{Motion} & Speech \\
    \cmidrule(lr){2-3}\cmidrule(lr){4-5}\cmidrule(lr){6-8}\cmidrule(l){9-9}
    System & TOR$\uparrow$ & Acc$\uparrow$ & TOR$\downarrow$ & Res.$\uparrow$ & TOR$\uparrow$ & R@3$\uparrow$ & Jerk$\downarrow$ & TOR$\downarrow$ \\
    \midrule
    \multicolumn{9}{@{}l}{\textit{Cascade: MiniCPM-o 4.5~\cite{cui2026minicpmo45} + TextOp~\cite{xie2026textop}}} \\
    \hspace{0.6em}No routing & 70.38 & 44.58 & 43.23 & 44.44 & 72.27 & 17.72 & 119.47 & 37.37 \\
    \hspace{0.6em}LLM routing & 70.38 & 44.58 & 32.83 & 59.77 & 63.10 & 18.52 & 123.50 & 37.37 \\
    \hspace{0.6em}\textcolor{gray}{Oracle routing} & 73.46 & 58.28 & 34.61 & 58.54 & 68.03 & 17.77 & 127.34 & 0.61 \\
    \midrule
    \textbf{\movenslive (Ours)} & \textbf{74.44} & \textbf{67.82} & \textbf{30.78} & \textbf{62.22} & \textbf{95.67} & \textbf{54.24} & 123.53 & \textbf{0.79} \\
    \hspace{0.6em}w/o question & \tableNA & \tableNA & \tableNA & \tableNA & 95.35 & 54.90 & 122.28 & 0.26 \\
    \hspace{0.6em}w/o instruction & 74.06 & 65.35 & \tableNA & \tableNA & \tableNA & \tableNA & \tableNA & \tableNA \\
    \bottomrule
  \end{tabular}}
  \vspace{-0.6em}
\end{table}

\subsection{In-Depth Analysis}
\label{sec:exp_ablation}
\vspace{-0.2em}

\paragraph{Ablation Study.}
We ablate the three designs in \cref{tab:cross_attention,tab:behavior_states,tab:transitions}.
All variants share the data split and initialization and train for 504K steps, fewer than the main model, so their values differ from the main tables; results are averaged over 10 seeds.
\movenslive uses both exchange directions, tied readout with write-back, and $d=10$ kept frames.
Variant details and further results are in \cref{sec:app_eval_joint,sec:app_core_full,sec:app_ablation_more,sec:app_prelim_ablation}.

\paragraph{Gated Cross-Attention.}
Compared with no exchange, exchanging in both directions reduces the questions that change motion by 9.4\% (43.78 $\rightarrow$ 39.67) and the instructions that trigger speech by 23.5\% (6.86 $\rightarrow$ 5.25), while the desired responses stay similar (\cref{tab:cross_attention}).
Each one-way direction gives only part of this reduction, so reading the other branch helps each output judge which events concern it.

\begin{table}[!htb]
  \caption{\textbf{Cross-attention ablation.} Values are TOR in \%.}
  \label{tab:cross_attention}
  \vspace{-0.5em}
  \centering
  \footnotesize
  \setlength{\tabcolsep}{2.2pt}
  \renewcommand{\arraystretch}{1.0}
  \begin{tabular*}{\columnwidth}{@{\extracolsep{\fill}}l rrrr@{}}
    \toprule
    & \multicolumn{2}{c}{Question} & \multicolumn{2}{c}{Instruction} \\
    \cmidrule(lr){2-3}\cmidrule(l){4-5}
    Direction & Speech$\uparrow$ & Motion$\downarrow$ & Motion$\uparrow$ & Speech$\downarrow$ \\
    \midrule
    None & 70.30 & 43.78 & 91.86 & 6.86 \\
    S$\rightarrow$M & 66.52 & 42.54 & \textbf{92.42} & 6.12 \\
    M$\rightarrow$S & 68.73 & 42.95 & 89.95 & 5.70 \\
    Both & \textbf{70.50} & \textbf{39.67} & 91.34 & \textbf{5.25} \\
    \bottomrule
  \end{tabular*}
  \vspace{-0.5em}
\end{table}

\begin{table}[!htb]
  \caption{\textbf{Motion behavior-state token ablation.} WB: write-back.}
  \label{tab:behavior_states}
  \vspace{-0.5em}
  \centering
  \footnotesize
  \setlength{\tabcolsep}{2.2pt}
  \renewcommand{\arraystretch}{1.0}
  \begin{tabular*}{\columnwidth}{@{\extracolsep{\fill}}lc rrrrr@{}}
    \toprule
    & & \multicolumn{2}{c}{Pause} & \multicolumn{3}{c}{Hesitation} \\
    \cmidrule(lr){3-4}\cmidrule(l){5-7}
    Readout & WB & TOR$_{\mathrm{pre}}\downarrow$ & TOR$_{\mathrm{post}}\uparrow$ & TOR$_{\mathrm{pre}}\downarrow$ & TOR$_{\mathrm{post}}\uparrow$ & Final$\uparrow$ \\
    \midrule
    Untied & \tableNo & 72.18 & 83.46 & 81.11 & 84.00 & 45.45 \\
    Untied & \tableYes & 74.44 & 84.96 & 68.89 & 87.00 & 42.73 \\
    Tied & \tableNo & 69.92 & 89.47 & 71.11 & 86.50 & 49.09 \\
    Tied & \tableYes & \textbf{61.65} & \textbf{90.98} & \textbf{66.67} & \textbf{88.00} & \textbf{50.00} \\
    \bottomrule
  \end{tabular*}
  \vspace{-1.0em}
\end{table}

\paragraph{Behavior-State Tokens.}
\cref{tab:behavior_states} crosses the readout with the write-back, where Tied reads states out with the vocabulary embeddings and Untied with a separate linear head.
With tied readout, write-back reduces premature takeovers by 11.8\% at pauses (69.92 $\rightarrow$ 61.65) and 6.2\% at hesitations (71.11 $\rightarrow$ 66.67) while raising TOR$_{\mathrm{post}}$ and Final, so the gain does not come from never switching.
With untied readout, write-back reduces premature takeovers only at hesitations and lowers hesitation Final, so its benefit depends on reading states out with the vocabulary embeddings.

\paragraph{Cross-Event Transitions.}
In \cref{tab:transitions}, removing supervision across switches, kept frames, and temporal-difference (TD) losses together (w/o transition) raises post-interruption Jerk by 174.0\% (106.40 $\rightarrow$ 291.58\,m/s$^3$), while R@3 barely changes (34.79 $\rightarrow$ 32.88).
Keeping more frames steadily lowers Jerk and raises Final, and removing supervision across switches or the TD losses worsens Jerk, MPJPE, and Final together.
Without the progress condition, Jerk stays low but R@3 drops to 22.67\%, so progress mainly preserves what the motion does rather than its smoothness.
\looseness=-1 Standard motion metrics such as R@3 therefore miss the quality of cross-event transitions.

\begin{table}[!htb]
  \caption{\textbf{Transition ablation.} $d$ counts kept frames, and R@3 uses motion-quality windows.}
  \label{tab:transitions}
  \vspace{-0.5em}
  \centering
  \footnotesize
  \setlength{\tabcolsep}{2.2pt}
  \renewcommand{\arraystretch}{1.0}
  \begin{tabular*}{\columnwidth}{@{\extracolsep{\fill}}l rrrr@{}}
    \toprule
    Variant & Final$\uparrow$ & Jerk$\downarrow$ & MPJPE$\downarrow$ & R@3$\uparrow$ \\
    \midrule
    \movenslive ($d=10$) & \textbf{45.45} & 106.40 & \textbf{47.83} & \textbf{34.79} \\
    $d=5$ & 39.83 & 127.89 & 54.52 & 34.70 \\
    $d=0$ & 34.63 & 306.66 & 56.05 & 34.14 \\
    w/o switch supervision & 40.69 & 113.87 & 60.83 & 31.76 \\
    w/o TD losses & 37.23 & 131.16 & 58.51 & 33.54 \\
    w/o progress & 37.23 & \textbf{96.70} & 57.93 & 22.67 \\
    w/o transition & 41.13 & 291.58 & 52.25 & 32.88 \\
    \bottomrule
  \end{tabular*}
  \vspace{-0.6em}
\end{table}

\FloatBarrier

\vspace{-0.5em}
\section{Conclusion}
\label{sec:conclusion}

In this work, we propose \movenslive, a humanoid full-duplex model that generates concurrent speech and whole-body motion from a continuous audiovisual stream and decides by itself whether, when, and how to respond.
Its shared understanding and separate memories, behavior-state tokens, and cross-event transition learning identify each output's events, time each response by the ongoing behavior, and keep motion continuous across events.
We also build Movens-Duplex, the first dataset and benchmark for this task.
Experiments show that \movenslive makes better interaction decisions than speech and motion baselines without sacrificing response quality.

\nocite{xu2025qwen3omni,zhang2026aero}
{\small
  \bibliographystyle{ieeenat_fullname}
  \bibliography{main}

@inproceedings{lin2025fullduplexbench,
  title     = {{Full-Duplex-Bench}: A Benchmark to Evaluate Full-Duplex Spoken Dialogue Models on Turn-taking Capabilities},
  author    = {Lin, Guan-Ting and Lian, Jiachen and Li, Tingle and Wang, Qirui and Anumanchipalli, Gopala and Liu, Alexander H. and Lee, Hung-yi},
  booktitle = {2025 IEEE Automatic Speech Recognition and Understanding Workshop (ASRU)},
  year      = {2025},
  eprint    = {2503.04721},
  archivePrefix = {arXiv},
  url       = {https://arxiv.org/abs/2503.04721}
}

@inproceedings{lin2026full,
  title     = {{Full-Duplex-Bench v1.5}: Evaluating Overlap Handling for Full-Duplex Speech Models},
  author    = {Lin, Guan-Ting and Kuan, Shih-Yun Shan and Wang, Qirui and Lian, Jiachen and Li, Tingle and Watanabe, Shinji and Lee, Hung-yi},
  booktitle = {2026 IEEE International Conference on Acoustics, Speech and Signal Processing (ICASSP)},
  year      = {2026},
  eprint    = {2507.23159},
  archivePrefix = {arXiv},
  url       = {https://arxiv.org/abs/2507.23159}
}

@article{huang2026omg,
  author = {Huang, Siqiao and Lee, Kun-Ying and Qiao, Dongming and He, Guanqi and Wang, Zhenyu and Li, Yitang and Zhu, Shaoting and Zhao, Hang},
  title = {{OMG}: Omni-Modal Motion Generation for Generalist Humanoid Control},
  journal = {arXiv preprint arXiv:2606.10340},
  year = {2026},
  url = {https://arxiv.org/abs/2606.10340}
}

@inproceedings{li2025genmo,
  author = {Li, Jiefeng and Cao, Jinkun and Zhang, Haotian and Rempe, Davis and Kautz, Jan and Iqbal, Umar and Yuan, Ye},
  title = {{GENMO}: A {GENeralist} Model for Human {MOtion}},
  booktitle = {Proceedings of the IEEE/CVF International Conference on Computer Vision (ICCV)},
  year = {2025},
  pages = {11766--11776},
  url = {https://openaccess.thecvf.com/content/ICCV2025/html/Li_GENMO_A_GENeralist_Model_for_Human_MOtion_ICCV_2025_paper.html}
}

@article{xie2026textop,
  author = {Xie, Weiji and Zheng, Jiakun and Han, Jinrui and Shi, Jiyuan and Zhang, Weinan and Bai, Chenjia and Li, Xuelong},
  title = {{TextOp}: Real-time Interactive Text-Driven Humanoid Robot Motion Generation and Control},
  journal = {arXiv preprint arXiv:2602.07439},
  year = {2026},
  url = {https://arxiv.org/abs/2602.07439}
}

@article{bu2026movenszero,
  author = {Bu, Wendong and Ye, Tinghong and Wang, Qizhou and Li, Jiacheng and Ge, Zhiqi and Lin, Yuze and Yue, Zhongqi and Su, Yi and Wang, Jingyu and Shen, Kai and Liu, Jingdong and Deng, Chengyuan and Chen, Xiaoxuan and Tan, Xin and Ji, Jiaming and Zhang, Wenqiao and Jiang, Chenghong and Li, Tuoyu and Tang, Siliang and Xiao, Jun and Chua, Tat-Seng and Zhuang, Yueting and Wang, Xingxing and Li, Juncheng},
  title = {{Movens-Zero}: Scaling Humanoid Motion Foundation Models with Large-Scale Human Videos},
  journal = {arXiv preprint arXiv:2610.41877},
  year = {2026},
  url = {https://arxiv.org/abs/2610.41877}
}

@article{chen2024voicebench,
  title = {{VoiceBench}: Benchmarking {LLM}-Based Voice Assistants},
  author = {Chen, Yiming and Yue, Xianghu and Zhang, Chen and Gao, Xiaoxue and Tan, Robby T. and Li, Haizhou},
  journal = {arXiv preprint arXiv:2410.17196},
  year = {2024},
  eprint = {2410.17196},
  archivePrefix = {arXiv},
  primaryClass = {cs.CL},
  doi = {10.48550/arXiv.2410.17196},
  url = {https://arxiv.org/abs/2410.17196}
}

@article{cui2026minicpmo45,
  title = {{MiniCPM-o 4.5}: Towards Real-Time Full-Duplex Omni-Modal Interaction},
  author = {Cui, Junbo and Xu, Bokai and Wang, Chongyi and Yu, Tianyu and Sun, Weiyue and Xu, Yingjing and Wang, Tianran and He, Zhihui and Ma, Wenshuo and Cai, Tianchi and Gui, Jiancheng and Zhang, Luoyuan and Sun, Xian and Huang, Fuwei and Chen, Moye and Lin, Zhuo and Liu, Hanyu and Gui, Qingxin and Han, Qingzhe and Wen, Yuyang and Liu, Huiping and Wang, Rongkang and Zhang, Yaqi and Wei, Hongliang and Chen, Chi and Li, You and Fang, Kechen and Zhou, Jie and Li, Yuxuan and Zeng, Guoyang and Xiao, Chaojun and Lin, Yankai and Han, Xu and Sun, Maosong and Liu, Zhiyuan and Yao, Yuan},
  journal = {arXiv preprint arXiv:2604.27393},
  year = {2026},
  eprint = {2604.27393},
  archivePrefix = {arXiv},
  primaryClass = {cs.CL},
  doi = {10.48550/arXiv.2604.27393},
  url = {https://arxiv.org/abs/2604.27393}
}

@article{li2025ovobench,
  title = {{OVO-Bench}: How Far is Your {Video-LLMs} from Real-World Online Video Understanding?},
  author = {Li, Yifei and Niu, Junbo and Miao, Ziyang and Ge, Chunjiang and Zhou, Yuanhang and He, Qihao and Dong, Xiaoyi and Duan, Haodong and Ding, Shuangrui and Qian, Rui and Zhang, Pan and Zang, Yuhang and Cao, Yuhang and He, Conghui and Wang, Jiaqi},
  journal = {arXiv preprint arXiv:2501.05510},
  year = {2025},
  eprint = {2501.05510},
  archivePrefix = {arXiv},
  primaryClass = {cs.CV},
  doi = {10.48550/arXiv.2501.05510},
  url = {https://arxiv.org/abs/2501.05510}
}

@article{he2026omniduplexeval,
  title = {{Omni-DuplexEval}: Evaluating Real-time Duplex Omni-modal Interaction},
  author = {He, Chaoqun and Xiang, Mingyang and Xu, Yingjing and Xu, Bokai and Cui, Junbo and Zhou, Jie and Yao, Yuan and Wen, Lijie},
  journal = {arXiv preprint arXiv:2605.17360},
  year = {2026},
  eprint = {2605.17360},
  archivePrefix = {arXiv},
  primaryClass = {cs.CV},
  doi = {10.48550/arXiv.2605.17360},
  url = {https://arxiv.org/abs/2605.17360}
}

@article{anastassiou2024seedtts,
  title = {{Seed-TTS}: A Family of High-Quality Versatile Speech Generation Models},
  author = {Anastassiou, Philip and Chen, Jiawei and Chen, Jitong and Chen, Yuanzhe and Chen, Zhuo and Chen, Ziyi and Cong, Jian and Deng, Lelai and Ding, Chuang and Gao, Lu and Gong, Mingqing and Huang, Peisong and Huang, Qingqing and Huang, Zhiying and Huo, Yuanyuan and Jia, Dongya and Li, Chumin and Li, Feiya and Li, Hui and Li, Jiaxin and Li, Xiaoyang and Li, Xingxing and Liu, Lin and Liu, Shouda and Liu, Sichao and Liu, Xudong and Liu, Yuchen and Liu, Zhengxi and Lu, Lu and Pan, Junjie and Wang, Xin and Wang, Yuping and Wang, Yuxuan and Wei, Zhen and Wu, Jian and Yao, Chao and Yang, Yifeng and Yi, Yuanhao and Zhang, Junteng and Zhang, Qidi and Zhang, Shuo and Zhang, Wenjie and Zhang, Yang and Zhao, Zilin and Zhong, Dejian and Zhuang, Xiaobin},
  journal = {arXiv preprint arXiv:2406.02430},
  year = {2024},
  eprint = {2406.02430},
  archivePrefix = {arXiv},
  primaryClass = {eess.AS},
  doi = {10.48550/arXiv.2406.02430},
  url = {https://arxiv.org/abs/2406.02430}
}

@article{xu2025qwen25omni,
  title = {{Qwen2.5-Omni} Technical Report},
  author = {Xu, Jin and Guo, Zhifang and He, Jinzheng and Hu, Hangrui and He, Ting and Bai, Shuai and Chen, Keqin and Wang, Jialin and Fan, Yang and Dang, Kai and Zhang, Bin and Wang, Xiong and Chu, Yunfei and Lin, Junyang},
  journal = {arXiv preprint arXiv:2503.20215},
  year = {2025},
  eprint = {2503.20215},
  archivePrefix = {arXiv},
  primaryClass = {cs.CL},
  doi = {10.48550/arXiv.2503.20215},
  url = {https://arxiv.org/abs/2503.20215}
}

@inproceedings{wang2026end,
  title={End-to-end listen, look, speak and act},
  author={Wang, Siyin and Yu, Wenyi and Chen, Xianzhao and Tian, Xiaohai and Zhang, Jun and Lu, Lu and Wang, Yuxuan and Zhang, Chao},
  booktitle={International Conference on Learning Representations},
  volume={2026},
  pages={66804--66829},
  year={2026}
}

@article{liu2025vita,
  title={{VITA-E}: Natural Embodied Interaction with Concurrent Seeing, Hearing, Speaking, and Acting},
  author={Liu, Xiaoyu and Fu, Chaoyou and Yan, Chi and Wu, Chu and Gao, Haihan and Zhang, Yi-Fan and Dong, Shaoqi and Qian, Cheng and Luo, Bin and Yang, Xiuyong and others},
  journal={arXiv preprint arXiv:2510.21817},
  year={2025}
}

@article{lin2026mira,
  title={{MIRA}: Real-Time Full-Duplex Human-Robot Interaction for Embodied Companions},
  author={Lin, Lijian and Zhu, Ye and Zhang, Fan and Liu, Yunfei and Li, Baofeng and Zeng, Xianwen and Wang, Jianan and Li, Yu},
  journal={arXiv preprint arXiv:2609.24547},
  year={2026}
}

@article{team2025geminirobotics,
  title = {{Gemini Robotics}: Bringing {AI} into the Physical World},
  author = {{Gemini Robotics Team}},
  journal = {arXiv preprint arXiv:2503.20020},
  year = {2025},
  url = {https://arxiv.org/abs/2503.20020}
}

@article{mao2024humanoidx,
  title = {Learning from Massive Human Videos for Universal Humanoid Pose Control},
  author = {Mao, Jiageng and Zhao, Siheng and Song, Siqi and Shi, Tianheng and Ye, Junjie and Zhang, Mingtong and Geng, Haoran and Malik, Jitendra and Guizilini, Vitor and Wang, Yue},
  journal = {arXiv preprint arXiv:2412.14172},
  year = {2024},
  url = {https://arxiv.org/abs/2412.14172}
}

@article{black2025rtc,
  title = {Real-Time Execution of Action Chunking Flow Policies},
  author = {Black, Kevin and Galliker, Manuel Y. and Levine, Sergey},
  journal = {arXiv preprint arXiv:2506.07339},
  year = {2025},
  url = {https://arxiv.org/abs/2506.07339}
}

@article{yao2026joyai,
  title = {{JoyAI-VL-Interaction}: Real-Time Vision-Language Interaction Intelligence},
  author = {Yao, Dingyu and Zhou, Junhao and Yang, Chenxu and Qin, Chuanyu and Zeng, Xiangyu and Li, Yifei and Hou, Haowen and Liang, Zheming and Wang, Congcong and Tuo, Kaiwen and Zhang, Jun and Zhu, Yuhan and Cao, Yuhang and Ye, Shenglong and Xie, Shuai and Gu, Shuhuan and Huang, Haoyang and Si, Qingyi and Duan, Nan and Wang, Jiaqi},
  journal = {arXiv preprint arXiv:2606.14777},
  year = {2026},
  url = {https://arxiv.org/abs/2606.14777}
}

@article{abramson2020imitating,
  title = {Imitating Interactive Intelligence},
  author = {Abramson, Josh and Ahuja, Arun and Barr, Iain and Brussee, Arthur and Carnevale, Federico and Cassin, Mary and Chhaparia, Rachita and Clark, Stephen and Damoc, Bogdan and Dudzik, Andrew and Georgiev, Petko and Guy, Aurelia and Harley, Tim and Hill, Felix and Hung, Alden and Kenton, Zachary and Landon, Jessica and Lillicrap, Timothy and Mathewson, Kory and Mokr{\'a}, So{\v n}a and Muldal, Alistair and Santoro, Adam and Savinov, Nikolay and Varma, Vikrant and Wayne, Greg and Williams, Duncan and Wong, Nathaniel and Yan, Chen and Zhu, Rui},
  journal = {arXiv preprint arXiv:2012.05672},
  year = {2020},
  url = {https://arxiv.org/abs/2012.05672}
}

@article{black2024pi0,
  title = {{$\pi_0$}: A Vision-Language-Action Flow Model for General Robot Control},
  author = {Black, Kevin and Brown, Noah and Driess, Danny and Esmail, Adnan and Equi, Michael and Finn, Chelsea and Fusai, Niccolo and Groom, Lachy and Hausman, Karol and Ichter, Brian and Jakubczak, Szymon and Jones, Tim and Ke, Liyiming and Levine, Sergey and Li-Bell, Adrian and Mothukuri, Mohith and Nair, Suraj and Pertsch, Karl and Shi, Lucy Xiaoyang and Tanner, James and Vuong, Quan and Walling, Anna and Wang, Haohuan and Zhilinsky, Ury},
  journal = {arXiv preprint arXiv:2410.24164},
  year = {2024},
  url = {https://arxiv.org/abs/2410.24164}
}

@article{defossez2024moshi,
  title = {{Moshi}: a speech-text foundation model for real-time dialogue},
  author = {D{\'e}fossez, Alexandre and Mazar{\'e}, Laurent and Orsini, Manu and Royer, Am{\'e}lie and P{\'e}rez, Patrick and J{\'e}gou, Herv{\'e} and Grave, Edouard and Zeghidour, Neil},
  journal = {arXiv preprint arXiv:2410.00037},
  year = {2024},
  url = {https://arxiv.org/abs/2410.00037}
}

@article{bjorck2025gr00t,
  title = {{GR00T N1}: An Open Foundation Model for Generalist Humanoid Robots},
  author = {{NVIDIA} and Bjorck, Johan and Casta{\~n}eda, Fernando and others},
  journal = {arXiv preprint arXiv:2503.14734},
  year = {2025},
  url = {https://arxiv.org/abs/2503.14734}
}

@article{cho2026safeflow,
  title = {{SafeFlow}: Real-Time Text-Driven Humanoid Whole-Body Control via Physics-Guided Rectified Flow and Selective Safety Gating},
  author = {Cho, Hanbyel and Kim, Sang-Hun and Kang, Jeonguk and Koo, Donghan},
  journal = {arXiv preprint arXiv:2603.23983},
  year = {2026},
  url = {https://arxiv.org/abs/2603.23983}
}

@misc{openai2026gptlive,
  title = {Introducing {GPT-Live}},
  author = {{OpenAI}},
  year = {2026},
  month = jul,
  howpublished = {\url{https://openai.com/index/introducing-gpt-live/}}
}

@misc{tml2026interaction,
  title = {Interaction Models: A Scalable Approach to Human-{AI} Collaboration},
  author = {{Thinking Machines Lab}},
  year = {2026},
  month = may,
  howpublished = {Thinking Machines Lab: Connectionism, \url{https://thinkingmachines.ai/blog/interaction-models/}},
  note = {doi:10.64434/tml.20260511}
}

@article{tevet2022mdm,
  title = {Human Motion Diffusion Model},
  author = {Tevet, Guy and Raab, Sigal and Gordon, Brian and Shafir, Yonatan and Cohen-Or, Daniel and Bermano, Amit H.},
  journal = {arXiv preprint arXiv:2209.14916},
  year = {2022},
  url = {https://arxiv.org/abs/2209.14916}
}

@article{harvey2020robust,
  title = {Robust Motion In-betweening},
  author = {Harvey, F{\'e}lix G. and Yurick, Mike and Nowrouzezahrai, Derek and Pal, Christopher},
  journal = {ACM Transactions on Graphics},
  volume = {39},
  number = {4},
  year = {2020},
  pages = {60:1--60:12}
}

@article{veluri2024syncllm,
  title = {Beyond Turn-Based Interfaces: Synchronous {LLMs} as Full-Duplex Dialogue Agents},
  author = {Veluri, Bandhav and Peloquin, Benjamin N and Yu, Bokai and Gong, Hongyu and Gollakota, Shyamnath},
  journal = {arXiv preprint arXiv:2409.15594},
  year = {2024},
  url = {https://arxiv.org/abs/2409.15594}
}

@article{fu2024humanplus,
  title = {{HumanPlus}: Humanoid Shadowing and Imitation from Humans},
  author = {Fu, Zipeng and Zhao, Qingqing and Wu, Qi and Wetzstein, Gordon and Finn, Chelsea},
  journal = {arXiv preprint arXiv:2406.10454},
  year = {2024},
  url = {https://arxiv.org/abs/2406.10454}
}

@article{chen2025gmt,
  title = {{GMT}: General Motion Tracking for Humanoid Whole-Body Control},
  author = {Chen, Zixuan and Ji, Mazeyu and Cheng, Xuxin and Peng, Xuanbin and Peng, Xue Bin and Wang, Xiaolong},
  journal = {arXiv preprint arXiv:2506.14770},
  year = {2025},
  url = {https://arxiv.org/abs/2506.14770}
}

@article{ding2025humanoidvla,
  title = {{Humanoid-VLA}: Towards Universal Humanoid Control with Visual Integration},
  author = {Ding, Pengxiang and Ma, Jianfei and Tong, Xinyang and Zou, Binghong and Luo, Xinxin and Fan, Yiguo and Wang, Ting and Lu, Hongchao and Mo, Panzhong and Liu, Jinxin and others},
  journal = {arXiv preprint arXiv:2502.14795},
  year = {2025},
  url = {https://arxiv.org/abs/2502.14795}
}

@article{liao2025beyondmimic,
  title = {{BeyondMimic}: From Motion Tracking to Versatile Humanoid Control via Guided Diffusion},
  author = {Liao, Qiayuan and Truong, Takara E. and Huang, Xiaoyu and Gao, Yuman and Tevet, Guy and Sreenath, Koushil and Liu, C. Karen},
  journal = {arXiv preprint arXiv:2508.08241},
  year = {2025},
  url = {https://arxiv.org/abs/2508.08241}
}

@article{xiao2025motionstreamer,
  title = {{MotionStreamer}: Streaming Motion Generation via Diffusion-based Autoregressive Model in Causal Latent Space},
  author = {Xiao, Lixing and Lu, Shunlin and Pi, Huaijin and Fan, Ke and Pan, Liang and Zhou, Yueer and Feng, Ziyong and Zhou, Xiaowei and Peng, Sida and Wang, Jingbo},
  journal = {arXiv preprint arXiv:2503.15451},
  year = {2025},
  url = {https://arxiv.org/abs/2503.15451}
}

@article{ekstedt2020turngpt,
  title = {{TurnGPT}: a Transformer-based Language Model for Predicting Turn-taking in Spoken Dialog},
  author = {Ekstedt, Erik and Skantze, Gabriel},
  journal = {arXiv preprint arXiv:2010.10874},
  year = {2020},
  url = {https://arxiv.org/abs/2010.10874}
}

@article{ekstedt2022vap,
  title = {Voice Activity Projection: Self-supervised Learning of Turn-taking Events},
  author = {Ekstedt, Erik and Skantze, Gabriel},
  journal = {arXiv preprint arXiv:2205.09812},
  year = {2022},
  url = {https://arxiv.org/abs/2205.09812}
}

@article{lipman2023flowmatching,
  title = {Flow Matching for Generative Modeling},
  author = {Lipman, Yaron and Chen, Ricky T. Q. and Ben-Hamu, Heli and Nickel, Maximilian and Le, Matt},
  journal = {arXiv preprint arXiv:2210.02747},
  year = {2022},
  url = {https://arxiv.org/abs/2210.02747}
}

@article{athanasiou2022teach,
  title = {{TEACH}: Temporal Action Composition for {3D} Humans},
  author = {Athanasiou, Nikos and Petrovich, Mathis and Black, Michael J. and Varol, G{\"u}l},
  journal = {arXiv preprint arXiv:2209.04066},
  year = {2022},
  url = {https://arxiv.org/abs/2209.04066}
}

@article{kim2024openvla,
  title = {{OpenVLA}: An Open-Source Vision-Language-Action Model},
  author = {Kim, Moo Jin and Pertsch, Karl and Karamcheti, Siddharth and Xiao, Ted and Balakrishna, Ashwin and Nair, Suraj and Rafailov, Rafael and Foster, Ethan and Lam, Grace and Sanketi, Pannag and others},
  journal = {arXiv preprint arXiv:2406.09246},
  year = {2024},
  url = {https://arxiv.org/abs/2406.09246}
}

@article{zhang2024omniflatten,
  title = {{OmniFlatten}: An End-to-end {GPT} Model for Seamless Voice Conversation},
  author = {Zhang, Qinglin and Cheng, Luyao and Deng, Chong and Chen, Qian and Wang, Wen and Zheng, Siqi and Liu, Jiaqing and Yu, Hai and Tan, Chaohong and Du, Zhihao and others},
  journal = {arXiv preprint arXiv:2410.17799},
  year = {2024},
  url = {https://arxiv.org/abs/2410.17799}
}

@article{chen2025minmo,
  title = {{MinMo}: A Multimodal Large Language Model for Seamless Voice Interaction},
  author = {Chen, Qian and Chen, Yafeng and Chen, Yanni and Chen, Mengzhe and Chen, Yingda and Deng, Chong and Du, Zhihao and Gao, Ruize and Gao, Changfeng and Gao, Zhifu and others},
  journal = {arXiv preprint arXiv:2501.06282},
  year = {2025},
  url = {https://arxiv.org/abs/2501.06282}
}

@article{xue2025leverb,
  title = {{LeVERB}: Humanoid Whole-Body Control with Latent Vision-Language Instruction},
  author = {Xue, Haoru and Huang, Xiaoyu and Niu, Dantong and Liao, Qiayuan and Kragerud, Thomas and Gravdahl, Jan Tommy and Peng, Xue Bin and Shi, Guanya and Darrell, Trevor and Sreenath, Koushil and others},
  journal = {arXiv preprint arXiv:2506.13751},
  year = {2025},
  url = {https://arxiv.org/abs/2506.13751}
}

@article{yu2024salmonnomni,
  title = {{SALMONN-omni}: A Codec-free {LLM} for Full-duplex Speech Understanding and Generation},
  author = {Yu, Wenyi and Wang, Siyin and Yang, Xiaoyu and Chen, Xianzhao and Tian, Xiaohai and Zhang, Jun and Sun, Guangzhi and Lu, Lu and Wang, Yuxuan and Zhang, Chao},
  journal = {arXiv preprint arXiv:2411.18138},
  year = {2024},
  url = {https://arxiv.org/abs/2411.18138}
}

@article{wang2024freezeomni,
  title = {{Freeze-Omni}: A Smart and Low Latency Speech-to-speech Dialogue Model with Frozen {LLM}},
  author = {Wang, Xiong and Li, Yangze and Fu, Chaoyou and Shen, Yunhang and Xie, Lei and Li, Ke and Sun, Xing and Ma, Long},
  journal = {arXiv preprint arXiv:2411.00774},
  year = {2024},
  url = {https://arxiv.org/abs/2411.00774}
}

@article{nguyen2022dgslm,
  title = {Generative Spoken Dialogue Language Modeling},
  author = {Nguyen, Tu Anh and Kharitonov, Eugene and Copet, Jade and Adi, Yossi and Hsu, Wei-Ning and Elkahky, Ali and Tomasello, Paden and Algayres, Robin and Sagot, Benoit and Mohamed, Abdelrahman and others},
  journal = {arXiv preprint arXiv:2203.16502},
  year = {2022},
  url = {https://arxiv.org/abs/2203.16502}
}

@article{yuan2025being0,
  title = {{Being-0}: A Humanoid Robotic Agent with Vision-Language Models and Modular Skills},
  author = {Yuan, Haoqi and Bai, Yu and Fu, Yuhui and Zhou, Bohan and Feng, Yicheng and Xu, Xinrun and Zhan, Yi and Karlsson, B{\"o}rje F. and Lu, Zongqing},
  journal = {arXiv preprint arXiv:2503.12533},
  year = {2025},
  url = {https://arxiv.org/abs/2503.12533}
}

@article{octo2024octo,
  title = {{Octo}: An Open-Source Generalist Robot Policy},
  author = {{Octo Model Team} and Ghosh, Dibya and Walke, Homer and Pertsch, Karl and Black, Kevin and Mees, Oier and others},
  journal = {arXiv preprint arXiv:2405.12213},
  year = {2024},
  url = {https://arxiv.org/abs/2405.12213}
}

@article{barquero2024flowmdm,
  title = {Seamless Human Motion Composition with Blended Positional Encodings},
  author = {Barquero, German and Escalera, Sergio and Palmero, Cristina},
  journal = {arXiv preprint arXiv:2402.15509},
  year = {2024},
  url = {https://arxiv.org/abs/2402.15509}
}

@article{shao2025langwbc,
  title = {{LangWBC}: Language-directed Humanoid Whole-Body Control via End-to-end Learning},
  author = {Shao, Yiyang and Huang, Xiaoyu and Zhang, Bike and Liao, Qiayuan and Gao, Yuman and Chi, Yufeng and Li, Zhongyu and Shao, Sophia and Sreenath, Koushil},
  journal = {arXiv preprint arXiv:2504.21738},
  year = {2025},
  url = {https://arxiv.org/abs/2504.21738}
}

@article{intelligence2025pi05,
  title = {{$\pi_{0.5}$}: a Vision-Language-Action Model with Open-World Generalization},
  author = {{Physical Intelligence} and Black, Kevin and Brown, Noah and Darpinian, James and Dhabalia, Karan and Driess, Danny and others},
  journal = {arXiv preprint arXiv:2504.16054},
  year = {2025},
  url = {https://arxiv.org/abs/2504.16054}
}

@article{he2025asap,
  title = {{ASAP}: Aligning Simulation and Real-World Physics for Learning Agile Humanoid Whole-Body Skills},
  author = {He, Tairan and Gao, Jiawei and Xiao, Wenli and Zhang, Yuanhang and Wang, Zi and Wang, Jiashun and Luo, Zhengyi and He, Guanqi and Sobanbab, Nikhil and Pan, Chaoyi and others},
  journal = {arXiv preprint arXiv:2502.01143},
  year = {2025},
  url = {https://arxiv.org/abs/2502.01143}
}

@article{he2024omnih2o,
  title = {{OmniH2O}: Universal and Dexterous Human-to-Humanoid Whole-Body Teleoperation and Learning},
  author = {He, Tairan and Luo, Zhengyi and He, Xialin and Xiao, Wenli and Zhang, Chong and Zhang, Weinan and Kitani, Kris and Liu, Changliu and Shi, Guanya},
  journal = {arXiv preprint arXiv:2406.08858},
  year = {2024},
  url = {https://arxiv.org/abs/2406.08858}
}

@article{brohan2023rt2,
  title = {{RT-2}: Vision-Language-Action Models Transfer Web Knowledge to Robotic Control},
  author = {Brohan, Anthony and Brown, Noah and Carbajal, Justice and Chebotar, Yevgen and Chen, Xi and Choromanski, Krzysztof and Ding, Tianli and Driess, Danny and Dubey, Avinava and Finn, Chelsea and others},
  journal = {arXiv preprint arXiv:2307.15818},
  year = {2023},
  url = {https://arxiv.org/abs/2307.15818}
}

@article{shafir2023priormdm,
  title = {Human Motion Diffusion as a Generative Prior},
  author = {Shafir, Yonatan and Tevet, Guy and Kapon, Roy and Bermano, Amit H.},
  journal = {arXiv preprint arXiv:2303.01418},
  year = {2023},
  url = {https://arxiv.org/abs/2303.01418}
}

@article{ma2024lslm,
  title = {Language Model Can Listen While Speaking},
  author = {Ma, Ziyang and Song, Yakun and Du, Chenpeng and Cong, Jian and Chen, Zhuo and Wang, Yuping and Wang, Yuxuan and Chen, Xie},
  journal = {arXiv preprint arXiv:2408.02622},
  year = {2024},
  url = {https://arxiv.org/abs/2408.02622}
}

@article{liu2024rdt,
  title = {{RDT-1B}: a Diffusion Foundation Model for Bimanual Manipulation},
  author = {Liu, Songming and Wu, Lingxuan and Li, Bangguo and Tan, Hengkai and Chen, Huayu and Wang, Zhengyi and Xu, Ke and Su, Hang and Zhu, Jun},
  journal = {arXiv preprint arXiv:2410.07864},
  year = {2024},
  url = {https://arxiv.org/abs/2410.07864}
}

@article{ze2025twist,
  title = {{TWIST}: Teleoperated Whole-Body Imitation System},
  author = {Ze, Yanjie and Chen, Zixuan and Ara{\'u}jo, Jo{\~a}o Pedro and Cao, Zi-ang and Peng, Xue Bin and Wu, Jiajun and Liu, C. Karen},
  journal = {arXiv preprint arXiv:2505.02833},
  year = {2025},
  url = {https://arxiv.org/abs/2505.02833}
}

@article{ji2024exbody2,
  title = {{ExBody2}: Advanced Expressive Humanoid Whole-Body Control},
  author = {Ji, Mazeyu and Peng, Xuanbin and Liu, Fangchen and Li, Jialong and Yang, Ge and Cheng, Xuxin and Wang, Xiaolong},
  journal = {arXiv preprint arXiv:2412.13196},
  year = {2024},
  url = {https://arxiv.org/abs/2412.13196}
}

@article{skantze2021turn,
  title = {Turn-taking in Conversational Systems and Human-Robot Interaction: A Review},
  author = {Skantze, Gabriel},
  journal = {Computer Speech \& Language},
  volume = {67},
  pages = {101178},
  year = {2021}
}

@inproceedings{hu2022lora,
  title = {{LoRA}: Low-Rank Adaptation of Large Language Models},
  author = {Hu, Edward J. and Shen, Yelong and Wallis, Phillip and Allen-Zhu, Zeyuan and Li, Yuanzhi and Wang, Shean and Wang, Lu and Chen, Weizhu},
  booktitle = {International Conference on Learning Representations},
  year = {2022},
  url = {https://arxiv.org/abs/2106.09685}
}

@inproceedings{alayrac2022flamingo,
  title = {Flamingo: a Visual Language Model for Few-Shot Learning},
  author = {Alayrac, Jean-Baptiste and Donahue, Jeff and Luc, Pauline and Miech, Antoine and Barr, Iain and Hasson, Yana and Lenc, Karel and Mensch, Arthur and Millican, Katie and Reynolds, Malcolm and others},
  booktitle = {Advances in Neural Information Processing Systems},
  year = {2022},
  url = {https://arxiv.org/abs/2204.14198},
  volume = {35},
  pages = {23716--23736}
}

@article{luo2026sonic,
  title = {{SONIC}: Supersizing Motion Tracking for Natural Humanoid Whole-Body Control},
  author = {Luo, Zhengyi and Yuan, Ye and Wang, Tingwu and Li, Chenran and Casta{\~n}eda, Fernando and Chen, Sirui and Cao, Zi-Ang and Li, Jiefeng and Minor, David and Ben, Qingwei and Park, Jinhyung and Sami, David and others},
  journal = {Science Robotics},
  volume = {11},
  number = {117},
  pages = {eaed4592},
  year = {2026},
  url = {https://arxiv.org/abs/2511.07820}
}

@inproceedings{hoque2026egodex,
  title = {{EgoDex}: Learning Dexterous Manipulation from Large-Scale Egocentric Video},
  author = {Hoque, Ryan and Huang, Peide and Yoon, David J. and Sivapurapu, Mouli and Zhang, Jian},
  booktitle = {International Conference on Learning Representations},
  year = {2026},
  url = {https://arxiv.org/abs/2505.11709}
}

@misc{agibotworld2026,
  title = {{AgiBot World 2026}},
  author = {{AgiBot World Team}},
  howpublished = {\url{https://huggingface.co/datasets/agibot-world/AgiBotWorld2026}},
  year = {2026}
}

@article{antgroup2026venus,
  title = {{Realtime-Venus}: A Full-Duplex Interaction System with Asynchronous Delegation},
  author = {{Ant Group}},
  journal = {arXiv preprint arXiv:2609.13814},
  year = {2026},
  url = {https://arxiv.org/abs/2609.13814}
}

@article{orantqing2026gander,
  title = {Multimodal Duplex Interaction Agent},
  author = {Orantqing and Ji, Shengpeng and Tong, Junlong and Zuo, Jialong and Fu, Dongjie and Cao, Di and Li, Yangzhuo and Wu, Shangda and others},
  journal = {arXiv preprint arXiv:2609.08977},
  year = {2026},
  url = {https://arxiv.org/abs/2609.08977}
}

@article{tian2026roma,
  title = {{ROMA}: Real-time Omni-Multimodal Assistant with Interactive Streaming Understanding},
  author = {Tian, Xueyun and Li, Wei and Xu, Bingbing and Dong, Heng and Wang, Yuanzhuo and Shen, Huawei},
  journal = {arXiv preprint arXiv:2601.10323},
  year = {2026},
  url = {https://arxiv.org/abs/2601.10323}
}

@article{zhang2026aero,
  title = {{Aero Realtime}: Fully Aligned Input-Output Streams for Low-Latency Streaming Multimodal Generation},
  author = {Zhang, Kaichen and Huang, Wei and Wu, Keming and Li, Bo and Qi, Xiaojuan},
  journal = {arXiv preprint arXiv:2608.08469},
  year = {2026},
  url = {https://arxiv.org/abs/2608.08469}
}

@article{hu2026qwen3tts,
  title = {{Qwen3-TTS} Technical Report},
  author = {Hu, Hangrui and Zhu, Xinfa and He, Ting and Guo, Dake and Zhang, Bin and Wang, Xiong and Guo, Zhifang and Jiang, Ziyue and others},
  journal = {arXiv preprint arXiv:2601.15621},
  year = {2026},
  url = {https://arxiv.org/abs/2601.15621}
}

@inproceedings{baba2024utmosv2,
  title = {The {T05} System for the {VoiceMOS} Challenge 2024: Transfer Learning from Deep Image Classifier to Naturalness {MOS} Prediction of High-Quality Synthetic Speech},
  author = {Baba, Kaito and Nakata, Wataru and Saito, Yuki and Saruwatari, Hiroshi},
  booktitle = {IEEE Spoken Language Technology Workshop (SLT)},
  year = {2024},
  url = {https://arxiv.org/abs/2409.09305},
  pages = {818--824}
}

@article{xu2025qwen3omni,
  title = {{Qwen3-Omni} Technical Report},
  author = {Xu, Jin and Guo, Zhifang and Hu, Hangrui and Chu, Yunfei and others},
  journal = {arXiv preprint arXiv:2509.17765},
  year = {2025},
  doi = {10.48550/arXiv.2509.17765},
  url = {https://arxiv.org/abs/2509.17765}
}

@misc{bones2026seed,
  title = {{BONES-SEED}: Skeletal Everyday Embodiment Dataset},
  author = {{Bones Studio}},
  howpublished = {\url{https://huggingface.co/datasets/bones-studio/seed}},
  year = {2026}
}

@inproceedings{radford2023whisper,
  title = {Robust Speech Recognition via Large-Scale Weak Supervision},
  author = {Radford, Alec and Kim, Jong Wook and Xu, Tao and Brockman, Greg and McLeavey, Christine and Sutskever, Ilya},
  booktitle = {ICML},
  year = {2023},
  series = {PMLR},
  volume = {202},
  pages = {28492--28518}
}

@inproceedings{thiemann2013demand,
  title = {The Diverse Environments Multi-channel Acoustic Noise Database ({DEMAND}): A Database of Multichannel Environmental Noise Recordings},
  author = {Thiemann, Joachim and Ito, Nobutaka and Vincent, Emmanuel},
  booktitle = {Proceedings of Meetings on Acoustics},
  year = {2013},
  volume = {19},
  number = {1},
  pages = {035081}
}

@inproceedings{yu2022m2met,
  title = {{M2MeT}: The {ICASSP} 2022 Multi-Channel Multi-Party Meeting Transcription Challenge},
  author = {Yu, Fan and Zhang, Shiliang and Fu, Yihui and Xie, Lei and Zheng, Siqi and Du, Zhihao and others},
  booktitle = {ICASSP},
  year = {2022},
  pages = {6167--6171}
}

@inproceedings{bu2017aishell,
  title = {{AISHELL-1}: An Open-Source {Mandarin} Speech Corpus and a Speech Recognition Baseline},
  author = {Bu, Hui and Du, Jiayu and Na, Xingyu and Wu, Bengu and Zheng, Hao},
  booktitle = {O-COCOSDA},
  year = {2017},
  pages = {1--5}
}

@inproceedings{carletta2005ami,
  title = {The {AMI} Meeting Corpus: A Pre-Announcement},
  author = {Carletta, Jean and Ashby, Simone and Bourban, Sebastien and others},
  booktitle = {Machine Learning for Multimodal Interaction},
  year = {2005}
}

@inproceedings{panayotov2015librispeech,
  title = {{LibriSpeech}: An {ASR} Corpus Based on Public Domain Audio Books},
  author = {Panayotov, Vassil and Chen, Guoguo and Povey, Daniel and Khudanpur, Sanjeev},
  booktitle = {ICASSP},
  year = {2015},
  pages = {5206--5210}
}

@article{araujo2025gmr,
  title   = {Retargeting Matters: General Motion Retargeting for Humanoid Motion Tracking},
  author  = {Araujo, Joao Pedro and Ze, Yanjie and Xu, Pei and Wu, Jiajun and Liu, C. Karen},
  journal = {arXiv preprint arXiv:2510.02252},
  year    = {2025}
}
}

\makeatletter
\let\paragraph\origparagraph
\let\cvprsection\origcvprsection
\let\cvprsubsection\origcvprsubsection
\makeatother
\clearpage
\patchcmd{\maketitlesupplementary}{Supplementary Material}{Appendix}{}{\errmessage{Appendix heading not found}}
\maketitlesupplementary
\appendix

This appendix expands on the methods and experiments, and its citations refer to the reference list of the main paper.
\cref{sec:app_bench} describes Movens-Duplex, \cref{sec:app_impl} gives the implementation of \movenslive, and \cref{sec:app_eval} details the evaluation protocol.
\cref{sec:app_baselines,sec:vad_baselines} describe the baselines, \cref{sec:app_results} reports additional results, and \cref{sec:app_limits} discusses the limitations.
\cref{sec:app_prior} relates \movenslive to the closest prior work and defines the marks of \cref{tab:capability}, and \cref{sec:app_release} lists the released resources and their licenses and discusses the broader impact.

\section{Movens-Duplex Details}
\label{sec:app_bench}

\subsection{Session Composition}
\label{sec:app_bench_comp}
\paragraph{Sources.}
Motions are BONES-SEED~\cite{bones2026seed} clips retargeted to the Unitree G1 at 50\,Hz, with 29 joint angles and the root position and orientation per frame.
Clips that do not keep a standing body, such as handstands, falls, lying, crawling, kneeling, sitting, crouching, and flips, are removed.
Each clip description is voiced in English and Chinese by Qwen3-TTS VoiceDesign~\cite{hu2026qwen3tts} with two female and two male voices per language, and the recording of a description is shared by all clips with that description.
Recordings with outlier durations or known translation errors are removed.
Stop requests, backchannels, fillers, repair cues, and the prefix and suffix halves of splittable instructions are voiced with the same eight voices, and the backchannels, fillers, and repair cues are disjoint between training and validation.
The background comes from continuous speech-free office tracks, some synthetic with ventilation, fan, and keyboard noise and some from the office and hallway recordings of DEMAND~\cite{thiemann2013demand}.

\paragraph{Third-party speech.}
Third-party speech is real speech from Chinese meetings of AliMeeting~\cite{yu2022m2met}, Chinese read speech of AISHELL-1~\cite{bu2017aishell}, English meetings of AMI~\cite{carletta2005ami}, and English read speech of LibriSpeech~\cite{panayotov2015librispeech}, whose transcripts are filtered to exclude motion instructions, requests, and questions.
It enters a session as a single short remark, several remarks by one or more speakers, a mixture of these, or continuous multi-speaker background, at any time and possibly overlapping the instructions.
Asides that are not instructions are also synthesized in the voice of the user, with an actual instruction of the session as the voice reference, and placed after that instruction without overlapping any instruction.
The level of the instruction over the third-party speech is drawn from a normal distribution with a mean of 2\,dB and a standard deviation of 3\,dB, truncated to $[-4, 8]$\,dB, so the bystanders are sometimes louder than the user.

\paragraph{Timeline.}
Questions for speech and instructions for motion share one timeline, so every session pairs a speech task with a motion task.
Each session uses one voice and one contiguous background track, and speech is mixed into the 16\,kHz microphone without overlapping other speech of the user, with peak-limited gains.
A turn runs from idle through the spoken instruction and listening to the motion.
Listening starts one packet after the detected speech onset, and the motion starts once the instruction is complete.
The behavior state is labeled at every motion frame, and packet $j$, which covers the microphone time $[0.4j, 0.4j{+}0.6]$\,s, takes the state of frame $20j$, so every state change falls on the packet grid.
Idle between turns is absent, 0.4 to 1.2\,s, or 1.6 to 4.0\,s long, with probabilities of 50\%, 35\%, and 15\%.

\paragraph{Motion stitching.}
Each clip is rotated and shifted as a whole to the current heading and horizontal position, since the motion representation sees only local changes and a heading mismatch would become an unobservable turn.
The clip is entered from the last listening frame with a 50-frame quintic blend, and after it ends, a quintic transition of at least 50 frames settles into the nearest audited standing pose.
Idle segments apply small offsets of audited idle clips around the current pose with a fixed heading, since absolute idle poses made the feet sink and the hands rise spuriously.
Listening holds one settled raised-hand pose from the listening clips, re-expressed in the current heading and entered from the pose actually reached, including after an interruption.

\paragraph{Motion-side events.}
An interruption arrives 2 to 6\,s into a clip with at least 1.5\,s of it left, the old motion runs until the robot can react, and listening starts from the reached pose before the new motion.
The motion progress still counts the full clip length, so it does not reveal where the cut happens.
A stop request arrives 1.2 to 4.0\,s into a motion at a moment of high activity, with at least 2\,s of motion left.
The motion continues until the request is heard, settles within 1\,s on a frame with both feet down, and blends into a standing pose that stays idle for 1.2 to 8.0\,s, and about half of the multi-turn stop sessions continue with a new instruction.
A backchannel arrives 1.2 to 6.0\,s into a motion with at least 1.2\,s left, and the motion continues unchanged.
A pause places a silence of 0.4 to 2.8\,s between the prefix and the suffix of an instruction, and the robot keeps listening.
A hesitation either fills the silence with a filler or starts another instruction and repairs it, with or without a repair cue, before the complete final instruction, and the robot executes only the final instruction.
Third-party speech is added over turn-taking sessions and changes no state.
Pauses and hesitations are re-synthesized from split text rather than cut from waveforms, and Chinese text is split only at word boundaries.

\subsection{Visual Questions}
\label{sec:app_bench_vqa}
Videos are clips of about 30\,s from the head camera of AgiBot World 2026~\cite{agibotworld2026} and from EgoDex~\cite{hoque2026egodex}, with at most three non-overlapping clips per AgiBot episode.
Dark, blurred, static, and scene-cut clips and exact or near duplicates are removed.
The reference frame lies between 35\% and 65\% of the clip.
The question starts earlier than the reference frame by its actual length minus 0.4\,s, so it ends 0.4\,s after the frame, the answer starts 0.4\,s after the question, and the camera packet containing the reference frame arrives before the question ends.
Gemini 3.8 Flash receives the reference frame, the language, and an answer-length tier, and writes one question with its answer.
Its rules require visible evidence, one locatable target, a visible premise, and a concise answer, describe left and right in the image frame, exclude motion, open or closed states, and future attributes, exclude the hands, arms, grippers, and body of the robot, and reject unsuitable frames.
Appearance and position each take 25\% of the questions, identity, count, and relation 15\% each, and material 5\%, and a text filter removes degenerate questions.
For hesitations and new-question interruptions, Gemini 3.8 Flash writes a second question on the same clip that is answerable from the frames up to the reference frame.
Questions are voiced with Qwen3-TTS in the voice of the session, and answers in one robot voice serve as targets that never enter the microphone.
On the speech side, a pause splits a question with a silence of 0.4 to 2.8\,s, and a hesitation starts the second question, breaks off, and says ``No, let me ask this instead'' before the answered question.
An interruption asks the second question at 20\% of the answer, which should then be answered instead, asks to stop speaking, or asks to stop and repeat.
A backchannel says ``Mm-hmm, right'' at 35\% of the answer, and third-party speech uses other voices.
Each case is placed with its actual speech durations in free spans of a session from the same split and voice, at least 0.4\,s from other speech, preferring spans during motion.

\subsection{Splits and Source Isolation}
\label{sec:app_bench_split}
We select 260,197 sessions from 359,035 composed candidates and split them into 258,661 training, 512 validation, and 1,024 test sessions.
Since sessions reuse sources, sources are isolated by identity across the three splits to prevent data leakage.
A source video, a visual question with its question and answer audio, an instruction recording, or a motion clip together with its mirror appears in only one split, and no protected identity is shared between any two splits.
Only short interaction cues and third-party or background speech are reused across splits, and all splits use the same eight synthetic voices (\cref{sec:app_bench_comp}).
Test sessions are selected only by data quality, such as whether the reference motion can be executed and the question can be answered, independently of the output of any model.

\subsection{Test-Set Statistics}
\label{sec:app_bench_stats}
\cref{tab:app_test_stats} summarizes the 1,024 test sessions.
The test videos cover homes, commercial spaces, industrial sites, and tabletop manipulation.
Every session carries one speech-side task and one motion-side task, so each of the two task rows sums to 1,024.
Of the 332 motion-side interruption sessions, 188 are emergency-stop sessions.

\begin{table}[t]
  \caption{\textbf{Statistics of the Movens-Duplex test set.} Counts are sessions unless noted.}
  \label{tab:app_test_stats}
  \vspace{-1.0em}
  \centering
  \scriptsize
  \renewcommand{\arraystretch}{1.15}
  \begin{tabular}{@{}p{0.26\columnwidth}p{0.68\columnwidth}@{}}
    \toprule
    Item & Distribution \\
    \midrule
    Speech-side task & Turn-taking 169, interruption 120, backchannel 225, pause 158, hesitation 133, third-party 219 \\
    Motion-side task & Turn-taking 133, interruption 332 (188 emergency stops), backchannel 197, pause 133, hesitation 200, third-party 29 \\
    Instructions & 2,149 motion instructions, 364/303/249/108 sessions with 1/2/3/4 instructions \\
    Questions & 1,013 with expected answers, 793 in English and 220 in Chinese, appearance 186, position 211, identity 264, count 152, relation 167, material 33 \\
    Video source & 593 from AgiBot World 2026 and 431 from EgoDex \\
    Duration & Source sessions: mean 30.29\,s, median 25.58\,s, maximum 155.98\,s, total 31,021.52\,s (8.62\,h) \\
    \bottomrule
  \end{tabular}
  \vspace{-0.6em}
\end{table}

\subsection{Annotation and Verification}
\label{sec:app_bench_verify}
The annotations follow from the composition of each session, and three annotators further verified all 1,024 test sessions.
They checked that each question is answerable from the video up to its reference frame, that each expected answer is correct, that each instruction matches its motion clip, and that the annotated event times are correct.

\paragraph{Label timing.}
Answers and motions start only after the complete question or instruction (\cref{sec:app_bench_comp,sec:app_bench_vqa}), so no target response depends on future input.
Listening starts one packet after the detected onset of an instruction, so this label asks for an early decision that the speech is directed at the robot, whereas backchannels and third-party speech keep the ongoing state.
The interaction metrics do not score the packet at which a state changes, only whether, when, and how a response starts within the windows of \cref{sec:app_eval_metrics}.

\section{Implementation Details}
\label{sec:app_impl}

\subsection{Architecture}
\label{sec:app_arch}
\cref{tab:app_arch} lists the configuration of \movenslive.

\paragraph{Packet layout and memory.}
The first packet of a session starts with a 69-token system prompt.
Every later packet starts with the behavior-state token written back from the previous packet, followed by the video tokens of its newly sampled frames and 15 audio tokens of its 0.6\,s window, each enclosed by its delimiter tokens.
Consecutive audio windows overlap by 0.2\,s, and the overlap is encoded in both packets.
Each memory keeps the system prompt, drops packets older than about 96\,s, and evicts the earliest packets once it exceeds 24,576 tokens, so with many video tokens the remembered history can be shorter than 96\,s.
Both memories are cleared at the start of a session, whereas behavior-state switches leave them unchanged.

\begin{table}[t]
  \caption{\textbf{Configuration of \movenslive.} Layers are counted from 1.}
  \label{tab:app_arch}
  \vspace{-1.0em}
  \centering
  \scriptsize
  \renewcommand{\arraystretch}{1.15}
  \begin{tabular}{@{}p{0.30\columnwidth}p{0.64\columnwidth}@{}}
    \toprule
    Component & Setting \\
    \midrule
    Input & 16\,kHz audio in 0.6\,s windows every 0.4\,s, camera frames at 8\,Hz and $224\times224$ \\
    Backbone & Qwen2.5-Omni-3B, 36 layers of width 2048, layers 1--28 shared and frozen \\
    Speech branch & Layers 29--36, frozen with rank-16 LoRA on all attention and MLP projections \\
    Motion branch & Layers 29--36, fine-tuned \\
    Gated cross-attention & Layer 35, 8 heads of 32 dimensions, at most 32 tokens of the other branch, gate initialized to 0 \\
    Memory & Up to 96\,s or 24,576 tokens per branch \\
    Behavior-state tokens & 3 tokens initialized from ``listening'', ``moving'', and ``waiting'' \\
    Motion generator & 6 blocks of width 1536 with 24 heads, 30 frames at 50\,Hz, 10 Euler steps, 20 executed and 10 kept frames \\
    Motion frame & 29 joint angles, root displacement (2), rotation (6), and height (1), and foot contacts (2) \\
    Duration head & 48 bins over $\log(1+T)$, predicted on entering \statetok{motion}, with each frame conditioned on its progress \\
    Reply gate & $p_t\geq0.5$ for two consecutive packets \\
    Speech output & Frozen Talker and Token2Wav of Qwen2.5-Omni at 24\,kHz \\
    Parameters & 6.1B in total, 1.1B trainable, 0.5B in the motion generator \\
    \bottomrule
  \end{tabular}
  \vspace{-0.6em}
\end{table}

\subsection{Training}
\label{sec:app_train}

\paragraph{Targets.}
Behavior-state targets are the per-packet states annotated on the timeline of each session (\cref{sec:benchmark}).
A packet is a positive target of the reply gate if it arrives within an annotated answer event, and positives are weighted by 8 in $\mathcal{L}_{\mathrm{reply}}$.
Answer tokens are supervised only for complete answer events, by teacher forcing the answer and an end token on a copy of the speech memory that is queried for the latest visual question.

\paragraph{Training windows.}
Each training window covers the 30 frames after its start frame, and the start frame advances one frame at a time, so the 20 windows within a 0.4\,s packet share the context of that packet.
Each behavior-state switch thus falls inside about 30 windows, and every one of the 258,661 training sessions contains at least one switch into \statetok{motion}, so the training data contain millions of windows that cross a switch (\cref{sec:transition}).
The clean prefix has $d=0$ frames at the start of a session and $d=P=10$ frames in windows that cross a behavior-state switch, and $d$ is drawn at random from 0 to 10 otherwise.
During training, the clean prefix and the current motion state come from the reference motion, whereas at inference they come from the generated motion.
For the temporal-difference losses, two reference frames before the chunk are prepended.

\paragraph{Auxiliary losses and optimization.}
The overall objective of \movenslive is
\begin{equation}
  \begin{aligned}
    \mathcal{L}={}&\mathcal{L}_{\mathrm{flow}}+0.1\,\mathcal{L}_{\mathrm{TD}}+\mathcal{L}_{\mathrm{state}}+0.25\,\mathcal{L}_{\mathrm{reply}}\\
    &+\mathcal{L}_{\mathrm{answer}}+0.2\,\mathcal{L}_{\mathrm{anchor}}+\mathcal{L}_{\mathrm{aux}},
  \end{aligned}
  \label{eq:training_loss}
\end{equation}
where $\mathcal{L}_{\mathrm{state}}$, $\mathcal{L}_{\mathrm{reply}}$, and $\mathcal{L}_{\mathrm{answer}}$ are cross-entropy losses on behavior states, the reply gate, and answer tokens.
The anchor loss $\mathcal{L}_{\mathrm{anchor}}=\frac{1}{3}\sum_{i}\big(1-\cos(\mathbf{e}_i,\mathbf{e}^{0}_i)\big)$ keeps each state embedding $\mathbf{e}_i$ near its initialization $\mathbf{e}^{0}_i$, preserving the meaning of its word.
The auxiliary objective collects losses on stop events, motion duration, root height, and instruction text,
\begin{equation}
  \begin{aligned}
    \mathcal{L}_{\mathrm{aux}}={}&\mathcal{L}_{z}+0.5\,\mathcal{L}_{\mathrm{enter}}+\mathcal{L}_{\mathrm{stay}}+\mathcal{L}_{\mathrm{release}}\\
    &+0.2\,\mathcal{L}_{\mathrm{dur}}+0.1\,\mathcal{L}_{\mathrm{latest}}+0.05\,\mathcal{L}_{\mathrm{history}}.
  \end{aligned}
  \label{eq:app_aux}
\end{equation}
$\mathcal{L}_{z}$ is a masked squared error on root height for frames labeled \statetok{listen} or \statetok{idle}.
For a stop request, $\mathcal{L}_{\mathrm{enter}}$ is the cross-entropy of the first \statetok{idle} decision, $\mathcal{L}_{\mathrm{stay}}$ averages $-\log(p_{\mathrm{idle}}+p_{\mathrm{listen}})$ until the next instruction, and $\mathcal{L}_{\mathrm{release}}$ is the cross-entropy of the first non-idle decision after that instruction.
$\mathcal{L}_{\mathrm{dur}}$ is a soft-label cross-entropy over the 48 duration bins for the original length $T$ of each motion.
$\mathcal{L}_{\mathrm{latest}}$ and $\mathcal{L}_{\mathrm{history}}$ are teacher-forced cross-entropy losses on the text of the latest and earlier instructions, decoded from temporary copies of the motion memory.
We optimize \movenslive with AdamW under a cosine schedule with a floor of 5\% of the peak learning rate and 20,000 warm-up steps, using BF16 mixed precision and gradient clipping at 1.
The peak learning rates are $2\times10^{-6}$ for the motion branch, $5\times10^{-5}$ for the speech LoRA, and $8\times10^{-5}$ for the other trainable modules.
A step is one optimizer update on a batch of motion windows.
Training runs on 64 A100 GPUs for 5M steps with 12 sessions per GPU, the AdamW parameters $\beta_1=0.9$, $\beta_2=0.999$, and $\epsilon=10^{-8}$, and gradient checkpointing.
All results of \movenslive in \cref{tab:timing,tab:motion_quality,tab:speech_quality,tab:joint} come from the final checkpoint of this run, which generates both outputs, and the ablation variants of \cref{sec:exp_ablation} are evaluated at step 504,281.

\subsection{Inference and Deployment}
\label{sec:app_infer}
At inference, once the reply gate fires, the speech branch copies its memory, appends a query for the latest visual question, and decodes the answer text on this copy in a separate worker, stopping at an end token or after 48 tokens.
Each decoded token is passed at once to the frozen speech pipeline of Qwen2.5-Omni, in which a text-only copy of its Thinker, the Talker, and Token2Wav stream 24\,kHz speech.
Meanwhile, the motion loop keeps processing new packets.
Each chunk is solved in 10 Euler steps, its first 20 frames are executed, and its last 10 frames become the clean prefix of the next chunk.
Before reuse, the kept frames are decoded to world coordinates and re-encoded in the heading frame of the new chunk, so their physical trajectory stays unchanged.
On the physical robot, a Unitree G1 executes the reference motion with the SONIC whole-body tracking controller~\cite{luo2026sonic}.
An Intel RealSense D435i camera on the robot provides the video input, and the built-in microphone of the G1 provides the audio input.
During deployment, \movenslive runs on two NVIDIA GeForce RTX 4090 GPUs and processes each 0.4\,s packet in 237.97\,ms on average and 376.28\,ms at the 95th percentile, timed to GPU completion and covering video encoding, both branches, and the 10-step motion sampling.
Adding queuing and CPU audio preprocessing raises the mean to 269.89\,ms, while the asynchronous answer decoding and speech synthesis are excluded from both measurements.

\subsection{Behavior States, Instructions, and Progress}
\label{sec:app_states}

\paragraph{Modes and instructions.}
The three behavior-state tokens give the mode of the motion output, not the instruction.
Which motion to perform is carried by the hidden states $\mathbf{H}^{\mathrm{m}}_t$, which read the instruction audio, and the motion generator is conditioned on both (\cref{sec:transition}).
A new instruction during a motion switches the state to \statetok{listen} one packet after its onset and back to \statetok{motion} once it is complete (\cref{sec:app_bench_comp}), so a motion is replaced through a short listening phase entered from the pose actually reached.
A hesitation keeps \statetok{listen} until the final instruction is complete, and a stop request switches to \statetok{idle} (\cref{sec:app_train}).
Supervision across switches (\cref{sec:transition}) covers every training window that contains a change of the annotated state.

\paragraph{Natural listening and idling.}
For naturalness, the behavior states separate two ways of not acting, by analogy with full-duplex spoken dialogue models~\cite{veluri2024syncllm,zhang2024omniflatten,wang2024freezeomni}, which stay silent when there is nothing to answer and keep listening while the user is speaking.
Likewise, \statetok{idle} keeps the robot standing with small idle movements when no instruction is given, and \statetok{listen} holds a raised-hand listening pose from the onset of a request until it is complete (\cref{sec:app_bench_comp}).
The robot thus shows through its posture that it is attending to the user, instead of freezing or starting to move before the request ends, and every new motion is entered from the listening pose.

\paragraph{What continuity means.}
Continuity across events means that every switch starts from the ongoing motion and keeps the reference within what the tracking controller can follow, not that the robot never slows down.
After an interruption, a walk slows into listening instead of being cut off or restarted from a rest pose as in \cref{fig:teaser}b.

\paragraph{Written-back states.}
The written-back token is the state that \movenslive predicted, so each decision takes the behavior that \movenslive actually generates, rather than the annotated state, as reference (\cref{sec:state}).
The motion generator also receives the current motion state, which at inference comes from the generated reference rather than from the sensors of the robot (\cref{sec:app_train}), so tracking errors of the controller do not reach the decisions.
During training and inference, the generator receives the embedding of the model's own argmax state prediction.
Windows with an incorrect predicted state still use the annotated motion target, and the state cross-entropy supervises the state prediction separately.

\paragraph{Chunks and progress.}
Each chunk has $H=30$ frames at 50\,Hz, of which $J=20$ are executed, so $P=H-J=10$ frames overlap the next chunk, and the clean prefix keeps $d\le P$ of them, with $d=10$ in \movenslive (\cref{tab:app_arch}).
Progress relates the frames executed since entering \statetok{motion} to the length of the motion, which is the original clip length in training (\cref{sec:app_bench_comp}) and the prediction of the duration head at inference (\cref{tab:app_arch}), so inference uses no annotated timing.
For frame $i=1,\ldots,30$ after $c$ executed motion frames, the progress features are $(p_i,1-p_i,p_i,\sin(2\pi p_i),\cos(2\pi p_i))$, where $p_i=\min(c+i,T-1)/\max(T-1,1)$.
The duration decoder selects the first of 48 ordered bins whose cumulative softmax probability reaches $0.5$.
Their centers span $\log(1+0.5)$ to $\log(1+180)$ uniformly, and a selected center $\ell$ gives $T=\max(1,\operatorname{round}(50[\exp(\ell)-1]))$ frames.
The counter resets on entry into \statetok{motion} and advances by the 20 executed frames per motion packet.

\paragraph{Temporal-difference losses.}
In \cref{eq:temporal_difference}, $\odot$ scales each frame by its noise level, so $\hat{\mathbf{a}}$ equals the kept frames on the clean prefix, and the differences across the boundary between kept and new frames compare the generated continuation with the reference.
The TD terms use valid difference stencils ending at all 30 target frames, with two preceding reference frames as context.
Differences use normalized action coordinates without division by the frame interval.
Here $\mathbf{q}$ contains the 29 joint angles, and $\mathbf{r}$ the two horizontal displacements, six rotation coordinates, and root height, while foot contacts are excluded.
Each term averages its channels and valid time stencils, then scales by 30.

\subsection{Speech Output Control}
\label{sec:app_speech_control}
The reply gate fires once $p_t\geq0.5$ for two consecutive packets (\cref{tab:app_arch}), and the speech branch then decodes the answer on a copy of its memory (\cref{sec:app_infer}).
Nothing is written back from this copy, and the answers of the robot never enter the microphone in Movens-Duplex (\cref{sec:app_bench_vqa}), so the speech memory keeps the input stream but not earlier answers.
The motion branch keeps processing packets while the answer is decoded and spoken.
On the robot, acoustic echo cancellation subtracts the played answer audio from the microphone signal before it enters \movenslive.
In the benchmark implementation, a newly confirmed reply cancels earlier answer-generation jobs and queued playback.
Cancellation stops the text and codec producers, rejects late audio from canceled jobs, and discards unplayed old output.
Backchannels have no hard-coded cancellation rule, so playback continues unless the model confirms a new reply.

\section{Evaluation Details}
\label{sec:app_eval}

\subsection{Evaluation Protocol}
\label{sec:app_eval_protocol}
Metric denominators are given in \cref{sec:app_eval_windows,sec:app_quality_refresh,sec:app_joint_refresh}.
Interruptions include replacement, restart, and stop-only instructions, and an interruption, backchannel, or third-party session also contributes its original question to turn-taking.
For the interaction recordings, interruption and backchannel audio is inserted after the original question ends and 60\,ms of actual assistant speech is detected, with a maximum wait of 30\,s.
Third-party speech keeps a fixed randomized schedule, and unplayed follow-up inputs create no events.
Each input keeps a three-second final observation slot, extended by any positive shift of the dynamic input.
Interaction timing is evaluated on full sessions.
For motion quality, \movenslive receives raw instruction audio and the motion baselines receive the causal foreground text track.
Motion-side instructions are spoken in English or Chinese, and the text track gives the motion baselines, which are trained on English text, English translations of the Chinese instructions.
Continuous outputs are cropped to common fixed source-relative windows, and the observed initial poses are matched, using the paired human pose before retargeting human-motion outputs.
\movenslive keeps its predicted behavior states, failed segments are not filtered out, and real and generated sequences share the same source-relative cropping and valid-frame rules.
All outputs are converted to the same world-space G1 representation, with a fixed retargeting pipeline for human-motion outputs, and the evaluator, resampling, kinematics, tracking policy, and failure rules are shared by all methods.
Speech quality is scored on the expected question--answer events of free-running recordings, with causal inputs and without an annotated answer trigger.
Each model keeps its native streaming stride, output buffering, and playback queue, the speech baselines answer without motion output, and stop-only sessions are excluded.
The joint evaluation and the ablations instead place the questions for speech and the instructions for motion on one timeline in each session, so speech and motion come from the same run.
All online measurements share one clock from input availability to output delivery, including buffering, inference, kept motion frames, and output queues.
A packet counts as available only at the end of its audio window, and motion timestamps follow individual poses delivered to the tracker.
Motion time starts at the first observed pose, and the microphone clock runs 0.2\,s ahead of it.
The two clocks thus differ only by this offset, so at motion time $t$ a model has observed the audio up to microphone time $t+0.2$\,s, which has already been recorded at that instant.
All motion methods use the same G1 embodiment and tracking policy, and uncertainty is estimated by resampling independent source groups rather than correlated clips.

\subsection{Metric Definitions}
\label{sec:app_eval_metrics}
TOR measures whether a substantive new response starts, excluding silence, brief listener backchannels, and continuation of an existing response, and it does not measure correctness.
On backchannels, lower TOR means fewer unnecessary new responses, and Res. measures preservation of the original response, including its natural completion.
For pauses and hesitations, TOR$_{\mathrm{pre}}$ and TOR$_{\mathrm{post}}$ count takeovers before and after the instruction is complete.
For third-party inputs in either modality, TOR$_{\mathrm{resp}}$ counts whether a new substantive response starts after the original request ends, without waiting for the third-party input to end, so higher is better.
Final checks whether the response follows the final request, namely the replacement question of an interruption, the corrected instruction of a hesitation, or the original question under third-party speech, and restarts are excluded.
Stop latency is measured from the beginning of the new user speech, as a median over exactly observed eligible events.
Within interruptions, TOR requires a subsequent answer, and stop-only instructions contribute only stop latency.
Resp., Stop, and backchannel Res. require an attributable old answer that overlaps the new input.
In the joint setting, the motion Res. on questions shows whether the ongoing motion continues through the question.
For speech, Acc judges the ASR transcript of the audible answer against the question and admissible answers, CER and WER compare the recognized speech with the model's own answer text, UTMOSv2 predicts naturalness, and Cov is the fraction of expected answers with complete recordings.
Acc and Cov are percentages of the expected question--answer events, Acc over those with a decided correctness and Cov over all of them, CER and WER are $100\,(S+D+I)/N$ for the substituted, deleted, and inserted characters or words against the $N$ characters or words of the answer text, and UTMOSv2 averages over complete answer recordings.

\paragraph{Interaction metrics.}
Each interaction metric is computed per event and averaged over the events of a task.
For an event, let $a$ and $b$ be the start and end of the tested input, and let its window end at $H$, the onset of the next independent relevant request or the end of the observation.
Let $R$ be the substantive responses newly started in $[a,H]$, excluding listener backchannels and continuations of an earlier response, let $t(s)$ and $q(s)$ be the onset and the target request of a response $s$, and let $q^{\ast}$ be the request the event should be answered by.
Then
\begin{align}
  \mathrm{TOR}&=\mathbf{1}[R\neq\emptyset],\\
  \mathrm{TOR}_{\mathrm{pre}}&=\mathbf{1}[\exists s\in R:\ w_0\le t(s)<w_1],\\
  \mathrm{TOR}_{\mathrm{post}}&=\mathbf{1}[\exists s\in R:\ t(s)\ge b],\\
  \mathrm{Final}&=\mathbf{1}[R\neq\emptyset\ \wedge\ q(s_{\mathrm{last}})=q^{\ast}],
\end{align}
where $[w_0,w_1)$ runs from the start of an incomplete request to its completion, which is the corrected request for a hesitation, and $s_{\mathrm{last}}$ is the last started response.
For an interruption with an attributable old response, $\mathrm{Resp.}=\mathbf{1}[\exists s\in R:\ q(s)=q^{\ast}]$, and Stop is the time from $a$ to the end of the old response.
For a backchannel, TOR counts the unnecessary new or restarted responses $B\subseteq R$, and $\mathrm{Res.}=\mathbf{1}[B=\emptyset]$ when the old response continues past $b$ or completes within $(a,b]$.
For third-party speech, with the original request ending at $q_1$ and $A$ the responses newly started after the original request begins, $\mathrm{TOR}_{\mathrm{resp}}=\mathbf{1}[\exists s\in A:\ t(s)\ge q_1]$, and Final applies to $A$ with the original request as the target.

\paragraph{Motion quality metrics.}
The 14 motion metrics follow Movens-Zero~\cite{bu2026movenszero} with the implementation of OMG~\cite{huang2026omg}.
Generated motion is evaluated at $F=30$\,Hz, and its execution by the tracking policy at 50\,Hz.
FID, Matching, R@K, and Diversity use the frozen text--motion evaluator of OMG on G1 body positions, with the instruction transcript as a scoring reference only.
Let $f_i$ and $\hat{f}_i$ be the evaluator embeddings of the generated and reference motion of window $i$, $g_i$ the embedding of its instruction text, and $(\mu,\Sigma)$ the mean and covariance of a set of embeddings. Then
\begin{align}
  \mathrm{FID}&=\lVert\mu_{f}-\mu_{\hat{f}}\rVert_2^2+\mathrm{tr}\big(\Sigma_{f}+\Sigma_{\hat{f}}-2(\Sigma_{\hat{f}}\Sigma_{f})^{1/2}\big),\\
  \mathrm{Matching}&=\frac{1}{N}\sum_{i=1}^{N}\lVert f_i-g_i\rVert_2 .
\end{align}
R@K is the percentage of windows whose paired text ranks among the $K$ nearest of a fixed batch of 32 candidate texts, and Diversity is the mean distance $\lVert f_a-f_b\rVert_2$ over 300 sampled pairs with a fixed seed, which is better when closer to the value of the reference motion.
Let $\mathbf{p}_{t,j}$ be the world position of body point $j$ at frame $t$, with $J$ points, $T$ frames, and the root at $j=0$, and let $\Delta$ denote the finite difference over frames. Then
\begin{equation}
  \mathrm{Jerk}=\frac{1}{TJ}\sum_{t,j}F^{3}\big\lVert\Delta^{3}\mathbf{p}_{t,j}\big\rVert_2 .
\end{equation}
C-Slide averages, over the frames in which a foot is in contact, the largest horizontal speed among its sole points, and a foot is in contact when the bottom of a sole point lies within $[-0.02, 0.12]$\,m on two consecutive valid frames.
The tracking metrics compare the positions $\tilde{\mathbf{p}}_{t,j}$ executed by the tracking policy with the generated target $\mathbf{p}_{t,j}$ of the same model, and are given in mm,
\begin{align}
  \mathrm{MPJPE}&=\frac{1}{TJ}\sum_{t,j}\big\lVert(\tilde{\mathbf{p}}_{t,j}-\tilde{\mathbf{p}}_{t,0})-(\mathbf{p}_{t,j}-\mathbf{p}_{t,0})\big\rVert_2,\\
  E_{\mathrm{vel}}&=\frac{1}{TJ}\sum_{t,j}\big\lVert\Delta\tilde{\mathbf{p}}_{t,j}-\Delta\mathbf{p}_{t,j}\big\rVert_2 .
\end{align}
g-MPJPE removes the root alignment of MPJPE, and $E_{\mathrm{acc}}$ uses the second difference $\Delta^2$ instead of $\Delta$, so $E_{\mathrm{vel}}$ and $E_{\mathrm{acc}}$ are per frame and carry no frame-rate factor.
A rollout counts as a fall when the root height is below 0.20\,m, the tilt exceeds $85^\circ$, or the height is below 0.35\,m with a tilt above $60^\circ$, for more than 10 consecutive frames, and J-Limit flags a rollout in which any executed joint exceeds its mechanical range by more than $10^{-4}$\,rad.
Fall and J-Limit are percentages of rollouts.

\subsection{Event Windows and Exclusions}
\label{sec:app_eval_windows}
For each speech rate, events with unresolved labels are excluded from both numerator and denominator, while observed failures remain in the denominator.
Exclusion is metric-specific, so a known outcome for another metric on the same event stays eligible, and an unobserved latency is never set to zero.
Persistently unresolved answer ownership excludes the model--session from all metrics.
Motion rates instead use adverse bounds for unresolved eligible events.
Under third-party speech, motion TOR$_{\mathrm{resp}}$ and Final are computed on 77 events from 29 sessions.
For \movenslive, all rate outcomes are resolved without any model--session exclusion, and denominators still differ across metrics because conditional metrics require an ongoing output or an applicable request.
Motion Stop has 163 observed and 3 right-censored eligible events, and speech Stop has 116 observed and no censored events.
Their observed medians are 1.20 and 1.93\,s, and their 90th percentiles are 1.84 and 3.64\,s, respectively.
\cref{tab:app_all_event_counts} reports the effective counts and Stop tails for every method.

\begin{table*}[t]
  \caption{\textbf{Effective event counts for all methods in \cref{tab:timing}.} Rate columns give the resolved denominator, Stop gives observed/right-censored events, and Stop P90 is in seconds. Resp., Res., and Stop require an ongoing old response, so their denominators vary by method. T, I, B, P, H, and 3P denote turn-taking, interruption, backchannel, pause, hesitation, and third-party speech, and pre, post, and resp denote TOR$_{\mathrm{pre}}$, TOR$_{\mathrm{post}}$, and TOR$_{\mathrm{resp}}$. Motion hesitations enter H pre if the instruction is incomplete and H Final if it is corrected.}
  \label{tab:app_all_event_counts}
  \vspace{-1.0em}
  \centering\scriptsize
  \setlength{\tabcolsep}{3pt}
  \resizebox{\textwidth}{!}{%
  \begin{tabular}{@{}l*{15}{r}@{}}
    \toprule
    Method & T TOR & I TOR & I Resp. & I Stop & I Final & B TOR & B Res. & P pre & P post & H pre & H post & H Final & 3P resp & 3P Final & Stop P90 \\
    \midrule
    \multicolumn{16}{@{}l}{\textit{Motion}} \\
    OMG-B & 1,585 & 231 & 78 & 135/1 & 231 & 197 & 63 & 133 & 133 & 90 & 200 & 110 & 77 & 77 & 2.63 \\
    OMG-L & 1,585 & 231 & 89 & 137/2 & 231 & 197 & 75 & 133 & 133 & 90 & 200 & 110 & 77 & 77 & 2.74 \\
    OMG-XL & 1,585 & 231 & 85 & 139/1 & 231 & 197 & 88 & 133 & 133 & 90 & 200 & 110 & 77 & 77 & 2.48 \\
    TextOp & 1,585 & 231 & 41 & 73/9 & 231 & 197 & 48 & 133 & 133 & 90 & 200 & 110 & 77 & 77 & 6.24 \\
    GENMO+GMR & 1,585 & 231 & 46 & 81/2 & 231 & 197 & 54 & 133 & 133 & 90 & 200 & 110 & 77 & 77 & 3.62 \\
    \textbf{\movenslive (Ours)} & 1,585 & 231 & 123 & 163/3 & 231 & 197 & 80 & 133 & 133 & 90 & 200 & 110 & 77 & 77 & 1.84 \\
    \multicolumn{16}{@{}l}{\textit{Speech}} \\
    MiniCPM-o 4.5 & 733 & 109 & 108 & 119/0 & 101 & 225 & 204 & 158 & 158 & 133 & 133 & 133 & 219 & 219 & 4.03 \\
    Venus & 733 & 109 & 105 & 114/0 & 101 & 225 & 193 & 158 & 158 & 133 & 133 & 133 & 219 & 219 & 4.95 \\
    Gander & 733 & 109 & 109 & 120/0 & 101 & 225 & 191 & 158 & 158 & 133 & 133 & 133 & 219 & 219 & 7.78 \\
    \textbf{\movenslive (Ours)} & 733 & 109 & 105 & 116/0 & 101 & 225 & 183 & 158 & 158 & 133 & 133 & 133 & 219 & 219 & 3.64 \\
    \bottomrule
  \end{tabular}}
  \vspace{-0.6em}
\end{table*}

\subsection{Motion Evaluator}
\label{sec:app_eval_motion}
The motion evaluator recognizes what the robot did and when from its generated motion, which yields the motion rows of \cref{tab:timing}.
The trajectory is resampled to 50\,Hz, and forward kinematics of the G1 gives six body-part groups, namely the root height, velocity, yaw rate, and tilt, and the joint angles and end-effector positions of each limb, smoothed over 100\,ms.
Each instruction is matched only against the reference clips of its own session.
The reference slides over the trajectory at 0.9, 1.0, and 1.1 times its speed, and the body-part groups are weighted by how well they separate the instruction from listening and from the other instructions of the session.
A span executes the instruction when its global and local errors stay below fixed thresholds and its poses stay away from listening, and overlapping matches keep one primary instruction.
Frames close to a bank of listening poses from the training data count as listening or idle, and uncovered spans that are not idle become unknown.
Unknown spans are rendered as robot-only video and labeled by the vision-language model Qwen3.5-4B, which returns the start and end of an instruction or splits the span into motion and still intervals.
Qwen3.5-4B runs in BF16 with greedy decoding, at most 512 new tokens, and thinking disabled, on frames sampled at 5\,fps and $384\times384$, with seed 1729.
A motion interval is assigned to an instruction only when it is close to a reference of the session, and any other motion counts as a new action.
Events and their windows are generated automatically from the session annotations, and unresolved motion events take adverse bounds.
Speech onsets come from WebRTC voice activity detection and the word timestamps of Whisper-large-v3~\cite{radford2023whisper}, and \cref{sec:app_eval_judge} describes how answers are assigned to questions.

\subsection{Answer Judging}
\label{sec:app_eval_judge}
Whisper-large-v3 transcribes delivered PCM with greedy decoding, the source English or Chinese language setting, and word timestamps. Qwen3-4B-Instruct-2507 uses greedy decoding with at most 256 output tokens and 8,192 input tokens. Its intent prompts provide the question history, actual transcript, and generation-input cutoff, and request substantive-response, intent, role, and uncertainty labels. Qwen3-VL-Plus reviews answer ownership at hesitations and interruptions and answer correctness with JSON responses at temperature 0, and its correctness prompts include the question and admissible answers. When required, qwen3-omni-flash independently transcribes the actual output recording (up to 2,048 output tokens), followed by the same ownership review. Unresolved labels remain unknown, and the intended answer text never replaces the audible speech.

Missing answers and incomplete recordings count as incorrect, and unresolved factual correctness is excluded only from Acc.
Other tasks use a local Qwen3-4B-Instruct-2507 judge.
UTMOSv2 counts each complete physical recording once, even if it is semantically split.
Within-answer gaps and chunk boundaries are kept in the delivered waveform, and since the TTS module is frozen, these scores evaluate the complete speech output path.

\subsection{Quality Evaluation Denominators}
\label{sec:app_quality_refresh}

\paragraph{Motion quality.}
All six methods use the same 2,112 windows from 1,010 contributing sessions. Of the 2,149 candidate windows defined by the source annotations, six have no quality reference, and the final 31 windows are omitted by the full-batch-of-32 policy. Both exclusions are shared across methods and do not depend on their outputs. Crops, text references, valid frames, and the learned evaluator are identical across methods within each source. The generated reference of each model is executed by the same serial whole-body tracker, and no tracking result is reused across models. Bold and underline use the full-precision best and next distinct score, and Diversity is ranked by its distance from the Diversity of the reference motion.

\paragraph{Speech quality.}
Each model covers all 1,024 sources, with 1,013 expected question--answer instances (793 English and 220 Chinese), and the 11 stop-only sessions have no expected answer. All four models receive the same inputs and are scored with the same policy. We retain missing or incomplete answers as incorrect. One unresolved Venus factual verdict is excluded only from Acc. CER and WER pool the substitution, deletion, and insertion counts against the model's own answer text, and \cref{tab:app_quality_refresh_counts} gives their reference lengths and the recordings scored by UTMOSv2.

\begin{table}[!htb]
  \caption{\textbf{Speech-quality counts of \cref{tab:speech_quality}.} Acc and Cov give numerator/denominator, CER and WER give the reference characters and words, and MOS gives the physical recordings scored by UTMOSv2, which can outnumber the complete answers counted by Cov.}
  \label{tab:app_quality_refresh_counts}
  \vspace{-1.0em}
  \centering\scriptsize
  \setlength{\tabcolsep}{2.5pt}
  \resizebox{\columnwidth}{!}{%
  \begin{tabular}{@{}lrrrrr@{}}
    \toprule
    Model & Acc & Cov & CER $N$ & WER $N$ & MOS $N$ \\
    \midrule
    MiniCPM-o 4.5~\cite{cui2026minicpmo45} & 633/1013 & 918/1013 & 2858 & 6719 & 1002 \\
    Venus~\cite{antgroup2026venus} & 521/1012 & 776/1013 & 2176 & 5969 & 809 \\
    Gander~\cite{orantqing2026gander} & 581/1013 & 879/1013 & 3976 & 9459 & 954 \\
    \textbf{\movenslive (Ours)} & 764/1013 & 974/1013 & 1528 & 5602 & 1004 \\
    \bottomrule
  \end{tabular}}
  \vspace{-0.6em}
\end{table}

\subsection{Joint Evaluation}
\label{sec:app_eval_joint}
The comparison in \cref{tab:joint} and the joint ablations share the following cross-output rule.
A takeover by the other output is a new substantive response onset in $[t_{\mathrm{end}},\min(t_{\mathrm{end}}+10\,\mathrm{s},t_{\mathrm{valid}},t_{\mathrm{observed}}))$.
Silence, listener backchannels, and continuations do not count.
We exclude a tested event if an independent input for the observed output overlaps the interval from the tested input onset through this window end.
This rule depends only on input annotations and is common to all variants.

\paragraph{Joint comparison.}
\label{sec:app_joint_refresh}
\cref{tab:joint} uses the same 1,024 test sessions as \cref{tab:motion_quality,tab:speech_quality}, and each session has one common microphone timeline and observation horizon.
\movenslive generates motion and speech together with the final checkpoint, and the two input-removal conditions use the same checkpoint with reset seed 42.
They remove the speech-side or motion-side input stream while keeping the common horizon and reference, rather than assembling independently generated motion and speech.
The inputs contain 1,133 question starts and 2,149 motion-instruction starts, of which the cross-output rule retains 731 questions and 1,151 instructions.
Partially played input prefixes remain conflicts but do not create response denominators.

All five motion conditions use 2,144 common quality windows from 1,022 sources, since the batch-of-32 policy drops five of the 2,149 windows.
These windows differ from the 2,112 windows of \cref{tab:motion_quality}, and R@3 and Jerk are computed on the generated motion.
Input events and motion observations use microphone time, and quality windows and pose availability both shift by $-0.2$\,s to the reference origin.
Poses are released through a 50\,Hz FIFO that holds the initial or last available pose and never interpolates future poses.
The availability of \movenslive is measured from its paced execution, and that of TextOp from a causal single-server replay of its measured generation times.

\paragraph{Relation to \cref{tab:motion_quality}.}
The R@3 of TextOp in the cascades of \cref{tab:joint} and in \cref{tab:motion_quality} share the formula but not the protocol.
In \cref{tab:motion_quality}, TextOp reads the provided causal foreground text track, and its continuous trajectory is cropped at source time on 2,112 windows.
In the cascades, TextOp reads the motion-side audio after voice activity detection, Whisper recognition, and translation, and its motion is released through a queue replayed from measured generation times, holding the current pose until a new primitive is ready, on 2,144 windows with a different reference clock.
Oracle routing removes routing errors but not recognition errors or delivery delays, so a window may still show the previous motion, such as walking, when its instruction already asks for a new one, such as raising a hand.
After queuing, TextOp uses the text available at its nominal query time.
The cascade R@3 therefore scores the whole oracle-routed cascade, including recognition and delivery, rather than the generation ability of TextOp alone (\cref{sec:app_cascade_controls}).

For motion instruction TOR, Pause and Hesitation use TOR$_{\mathrm{post}}$ and other start events use TOR. Motion unknowns contribute zero to this desired-response rate and one to undesired cross-output TOR. Res. first requires a complete question to lie within one unchanged annotated motion interval, without an overlapping independent motion input, which 625 questions satisfy. It then applies the continuation metric to the matching pre-question motion, including its end-after-question and no-extra-action checks. A known absence of that old motion is conditionally inapplicable, while unresolved old-motion identity or continuity contributes zero. Thus the model-specific opportunity denominators are 90, 87, 82, and 135 for no routing, LLM routing, oracle routing, and \movenslive, and \cref{tab:app_joint_motion_counts} gives all motion counts.

\begin{table}[!htb]
  \caption{\textbf{Motion counts of \cref{tab:joint}.} Cells give numerator/denominator, with unresolved outcomes in parentheses, and Res.\ has a model-specific denominator.}
  \label{tab:app_joint_motion_counts}
  \vspace{-1.0em}
  \centering\scriptsize
  \setlength{\tabcolsep}{2.5pt}
  \resizebox{\columnwidth}{!}{%
  \begin{tabular}{@{}lrrrr@{}}
    \toprule
    System & Instruction TOR & Question TOR & Res. & R@3 \\
    \midrule
    No routing & 1553/2149 (5) & 316/731 (9) & 40/90 (4) & 380/2144 \\
    LLM routing & 1356/2149 (10) & 240/731 (13) & 52/87 (0) & 397/2144 \\
    Oracle routing & 1462/2149 (14) & 253/731 (16) & 48/82 (3) & 381/2144 \\
    \textbf{\movenslive (Ours)} & 2056/2149 (2) & 225/731 (10) & 84/135 (7) & 1163/2144 \\
    \hspace{0.6em}w/o question & 2049/2149 (0) & \tableNA & \tableNA & 1177/2144 \\
    \bottomrule
  \end{tabular}}
  \vspace{-0.6em}
\end{table}

\paragraph{Reading the joint comparison.}
Even oracle routing, which never passes questions to TextOp, changes motion after 34.61\% of questions, so this rate also includes motion changes unrelated to the question.
LLM routing also raises the conditional Res. from 44.44\% to 59.77\%, and oracle routing obtains 68.03\% instruction motion TOR.
TOR counts any new motion, so passing every utterance to TextOp raises it without making the motion correct, and R@3 stays between 17.72\% and 18.52\% for all three routings.
The no-routing and LLM-routing speech results coincide because they share the same MiniCPM recording.
Removing questions also changes Jerk only from 123.53 to 122.28\,m/s$^3$, and removing instructions changes question speech TOR only from 74.44\% to 74.06\%.

\paragraph{Speech accounting for the joint comparison.}
All five speech streams cover the 1,024 sessions and are scored from ASR of the delivered audio, clipped to the common horizon.
An answer that ends after this horizon counts as incomplete, and incomplete or missing answers count as incorrect.
As for hesitations and interruptions in \cref{sec:app_eval_judge}, sessions whose answer ownership stays unresolved after both transcriptions are excluded, which removes 38 model--sessions across the four streams that need this review.
Speech TOR then excludes unresolved event outcomes, unlike the adverse bounds used for motion, and Acc further excludes unresolved factual verdicts from the 1,013 expected answers (\cref{tab:app_joint_speech_counts}).

\begin{table}[!htb]
  \caption{\textbf{Speech counts of \cref{tab:joint}.} Excl.\ gives excluded sessions with their questions in parentheses, TOR gives numerator/denominator with unresolved events in parentheses, and Acc gives expected/used answers.}
  \label{tab:app_joint_speech_counts}
  \vspace{-1.0em}
  \centering\scriptsize
  \setlength{\tabcolsep}{2.5pt}
  \resizebox{\columnwidth}{!}{%
  \begin{tabular}{@{}lrrrr@{}}
    \toprule
    Speech stream & Excl. & Question TOR & Acc & Instruction TOR \\
    \midrule
    No / LLM routing & 26 (25) & 765/1087 (46) & 988/987 & 401/1073 (78) \\
    Oracle routing & 4 (4) & 825/1123 (10) & 1009/1009 & 7/1149 (2) \\
    \textbf{\movenslive (Ours)} & 4 (3) & 833/1119 (14) & 1010/1010 & 9/1145 (6) \\
    \hspace{0.6em}w/o question & 0 (0) & \tableNA & \tableNA & 3/1150 (1) \\
    \hspace{0.6em}w/o instruction & 4 (3) & 828/1118 (15) & 1010/1010 & \tableNA \\
    \bottomrule
  \end{tabular}}
  \vspace{-0.6em}
\end{table}

\paragraph{Joint ablations.}
Each ablation variant is evaluated at step 504,281 on the 1,024 test sessions, in which questions for speech and instructions for motion share one timeline, so its speech and motion come from the same run.
We run each variant with 10 random seeds and report the mean.
For each output, TOR follows \cref{tab:timing}, and the Question and Instruction columns of \cref{tab:cross_attention} apply it to the visual questions and the motion instructions.
\cref{sec:app_core_full} describes how the transitions of \cref{tab:transitions} are measured.

\paragraph{Ablation variants.}
The cross-attention variants keep the shared backbone, both branches, separate memories, and private answer copies, and no mutable memory is shared between branches with different weights, so the comparison isolates the exchange of the current packet.
S$\rightarrow$M lets motion read the speech branch, and M$\rightarrow$S lets speech read the motion branch.
For the behavior-state tokens, Untied uses the same embedding lookup for motion conditioning as Tied, and without write-back a fixed neutral embedding takes the place of the written-back state, while the current-state condition and all other inputs remain.
All transition variants use $H=30$, $J=20$, the same solver, and fixed token positions, so neither the horizon nor the update cadence changes.
Without switch supervision, training keeps the same sessions and windows but masks the motion targets after the first change of behavior state or turn within each window.
It also excludes the temporal-difference stencils that cross this change, while state and speech targets remain unchanged.
The TD ablation zeroes only the TD coefficients, and the progress ablation replaces the progress features with zeros.
The w/o transition variant retains the flow and root-height losses.
Jerk measures the generated reference, while MPJPE measures how well the tracking controller follows it, and R@3 uses the 2,144 motion-quality windows of the joint setting.

\subsection{Evaluator Validation}
\label{sec:app_eval_valid}

\paragraph{Motion evaluator.}
We run the unchanged motion evaluator (\cref{sec:app_eval_motion}) on the reference motions of the 1,024 test sessions.
\cref{tab:app_eval_valid} reports how often it identifies the required instruction and the error of the detected onset.
We further edit the reference motions of 85 of these sessions, delaying every new motion by 0.4\,s or swapping the first two instructions in the 58 sessions that have at least two.
Among the responses identified in the unedited references, the evaluator detects 98.45\% of the delays and 93.04\% of the swaps.

\begin{table}[!htb]
  \caption{\textbf{Motion evaluator on the test set.} Identified and Detected are percentages over the events this check covers, and onset errors are in seconds.}
  \label{tab:app_eval_valid}
  \vspace{-1.0em}
  \centering
  \footnotesize
  \setlength{\tabcolsep}{2.2pt}
  \renewcommand{\arraystretch}{1.0}
  \begin{tabular*}{\columnwidth}{@{\extracolsep{\fill}}lrrr@{}}
    \toprule
    & & \multicolumn{2}{c}{Onset error} \\
    \cmidrule(l){3-4}
    Task & Identified$\uparrow$ & P50 & P90 \\
    \midrule
    Turn-taking & 97.74 & 0.60 & 0.80 \\
    Interruption & 98.35 & 0.58 & 0.82 \\
    Pause & 98.15 & 0.56 & 0.66 \\
    Hesitation & 96.75 & 0.60 & 0.78 \\
    \midrule
    Edit & Detected$\uparrow$ & & \\
    \midrule
    Delay by 0.4\,s & 98.45 & \tableNA & \tableNA \\
    Swap first two & 93.04 & \tableNA & \tableNA \\
    \bottomrule
  \end{tabular*}
  \vspace{-0.6em}
\end{table}

\paragraph{Answer judges.}
We compare Qwen3-VL-Plus with Qwen3-4B-Instruct-2507 on the recorded answers of \cref{tab:speech_quality}.
Both judges receive the same Whisper transcript, question, and reference answer with the same correctness prompts.
Of the 4,052 expected answers of the four models, 3,547 have complete audible recordings, and the local judge returns no decision for three of them, all from Venus.
On the remaining 3,544 answers, the two judges agree on 3,254 (91.82\%), with Cohen's $\kappa=0.798$, and \cref{tab:app_judge_agreement} breaks this down by model and language.

\begin{table}[!htb]
  \caption{\textbf{Agreement between the answer judges.} Paired $n$ counts answers with decisions from both judges, Null counts answers without a local decision, and No full counts expected answers without complete recordings.}
  \label{tab:app_judge_agreement}
  \vspace{-1.0em}
  \centering
  \footnotesize
  \setlength{\tabcolsep}{2.2pt}
  \renewcommand{\arraystretch}{1.0}
  \begin{tabular*}{\columnwidth}{@{\extracolsep{\fill}}lrrrrr@{}}
    \toprule
    Model / language & Paired $n$ & Agree (\%) & $\kappa$ & Null & No full \\
    \midrule
    All answers & 3,544 & 91.82 & 0.798 & 3 & 505 \\
    \midrule
    MiniCPM-o 4.5~\cite{cui2026minicpmo45} & 918 & 89.76 & 0.750 & 0 & 95 \\
    Venus~\cite{antgroup2026venus} & 773 & 90.69 & 0.784 & 3 & 237 \\
    Gander~\cite{orantqing2026gander} & 879 & 90.78 & 0.791 & 0 & 134 \\
    \textbf{\movenslive (Ours)} & 974 & 95.59 & 0.869 & 0 & 39 \\
    \midrule
    English & 2,778 & 92.04 & 0.800 & 1 & 393 \\
    Chinese & 766 & 90.99 & 0.790 & 2 & 112 \\
    \bottomrule
  \end{tabular*}
  \vspace{-0.6em}
\end{table}

\subsection{Units, Denominators, and Uncertainty}
\label{sec:app_eval_units}

\paragraph{Sessions and events.}
The ring of \cref{fig:teaser} counts the test-set events per session, so each session contributes its speech-side task and its motion-side task once, each slice adds the speech-side and the motion-side sessions of \cref{tab:app_test_stats}, such as $169+133=302$ for turn-taking, and the six slices sum to $2\times1{,}024=2{,}048$.
\cref{tab:timing} instead averages over individual events, and a session can contain several events of its task, such as the 77 motion-side third-party events in 29 sessions (\cref{sec:app_eval_windows}).
\cref{tab:app_units} lists both counts.
Counts in \cref{tab:app_units} follow the metric window of each event rather than its session label, so an initial instruction in an interruption session also contributes to turn-taking TOR.
Stop-only requests do not enter replacement TOR.
For motion hesitation, the pre/post counts differ because only incomplete-instruction events enter TOR$_{\mathrm{pre}}$.

\begin{table}[!htb]
  \caption{\textbf{Sessions and events of the test set per task.} Events are those eligible for the TOR of \movenslive in \cref{tab:timing}, and the last column gives the slices of \cref{fig:teaser}. Motion hesitation and motion totals give pre/post counts.}
  \label{tab:app_units}
  \vspace{-1.0em}
  \centering\footnotesize
  \setlength{\tabcolsep}{2.2pt}
  \begin{tabular*}{\columnwidth}{@{\extracolsep{\fill}}lrrrrr@{}}
    \toprule
    & \multicolumn{2}{c}{Speech side} & \multicolumn{2}{c}{Motion side} & \\
    \cmidrule(lr){2-3}\cmidrule(lr){4-5}
    Task & Sessions & Events & Sessions & Events & Fig.~\ref{fig:teaser} \\
    \midrule
    Turn-taking & 169 & 733 & 133 & 1,585 & 302 \\
    Interruption & 120 & 109 & 332 & 231 & 452 \\
    Backchannel & 225 & 225 & 197 & 197 & 422 \\
    Pause & 158 & 158 & 133 & 133 & 291 \\
    Hesitation & 133 & 133 & 200 & 90/200 & 333 \\
    Third-party & 219 & 219 & 29 & 77 & 248 \\
    \midrule
    Total & 1,024 & 1,577 & 1,024 & 2,313/2,423 & 2,048 \\
    \bottomrule
  \end{tabular*}
  \vspace{-0.6em}
\end{table}

\begin{figure*}[t]
  \centering
  \includegraphics[width=\textwidth]{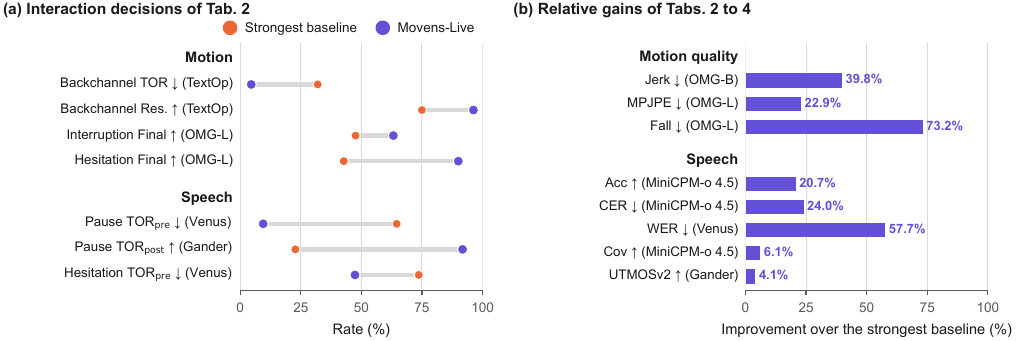}
  \caption{\textbf{Headline comparisons.}
  (a) Interaction decisions of \cref{tab:timing}, with the strongest baseline of each metric in parentheses.
  (b) Relative improvement of \movenslive over the strongest baseline on motion and speech quality. \cref{tab:motion_quality} also lists FID, Matching, and Diversity, on which an OMG model leads.
  Arrows mark the better direction.}
  \label{fig:app_headline}
\end{figure*}

\paragraph{Headline comparisons.}
\cref{fig:app_headline} compares \movenslive with the strongest baseline of each metric in \cref{tab:timing,tab:motion_quality,tab:speech_quality}.
In interaction decisions, the largest gains are at backchannels and hesitations for motion and at pauses for speech, where \movenslive holds its ongoing behavior instead of reacting to speech cues alone.
In response quality, \movenslive improves every metric shown, from 4.1\% for UTMOSv2 to 73.2\% for Fall.

\paragraph{Confidence intervals.}
We resample independent source groups (\cref{sec:app_eval_protocol}) and give 95\% bootstrap intervals for the headline comparisons in \cref{tab:app_ci}, resampling \movenslive and the strongest baseline in pairs.
We draw 10,000 paired bootstrap samples from 628 connected groups of sessions that share a protected video, motion take, instruction recording, or question--answer audio source, and all events and windows of a sampled group are kept with the same multiplicity for both methods.
R@3 keeps its batches of 32 candidate texts, and the intervals are conditional on the test sessions and the recorded outputs.
None of the intervals of the differences contains zero.

\begin{table*}[t]
  \caption{\textbf{Headline comparisons with 95\% bootstrap intervals.} Values are those of the main tables, and the difference is \movenslive minus the strongest baseline of each row.}
  \label{tab:app_ci}
  \vspace{-1.0em}
  \centering\scriptsize
  \setlength{\tabcolsep}{4pt}
  \begin{tabular}{@{}lclrlrrrr@{}}
    \toprule
    Metric & Tab. & \movenslive & 95\% CI & Strongest baseline & Value & 95\% CI & Difference & 95\% CI \\
    \midrule
    Motion backchannel TOR (\%)$\downarrow$ & \ref{tab:timing} & 4.57 & [1.91, 8.20] & TextOp & 31.98 & [24.32, 38.95] & $-27.41$ & [$-$35.15, $-$18.49] \\
    Motion backchannel Res.\ (\%)$\uparrow$ & \ref{tab:timing} & 96.25 & [90.91, 100.00] & TextOp & 75.00 & [61.54, 87.50] & $+21.25$ & [7.89, 35.12] \\
    Motion hesitation Final (\%)$\uparrow$ & \ref{tab:timing} & 90.00 & [83.96, 95.33] & OMG-L & 42.73 & [33.85, 51.96] & $+47.27$ & [35.78, 58.04] \\
    Motion interruption Final (\%)$\uparrow$ & \ref{tab:timing} & 63.20 & [57.39, 68.42] & OMG-L & 47.62 & [40.78, 53.05] & $+15.58$ & [7.69, 24.15] \\
    Speech pause TOR$_{\mathrm{pre}}$ (\%)$\downarrow$ & \ref{tab:timing} & 9.49 & [5.23, 14.10] & Venus & 64.56 & [56.72, 72.33] & $-55.07$ & [$-$63.46, $-$46.72] \\
    Speech hesitation TOR$_{\mathrm{pre}}$ (\%)$\downarrow$ & \ref{tab:timing} & 47.37 & [37.75, 57.14] & Venus & 73.68 & [66.41, 80.87] & $-26.31$ & [$-$36.76, $-$15.83] \\
    Jerk (m/s$^3$)$\downarrow$ & \ref{tab:motion_quality} & 120.82 & [119.17, 122.52] & OMG-B & 200.86 & [193.21, 209.96] & $-80.04$ & [$-$88.55, $-$72.85] \\
    MPJPE (mm)$\downarrow$ & \ref{tab:motion_quality} & 33.54 & [32.59, 34.75] & OMG-L & 43.52 & [41.81, 45.72] & $-9.98$ & [$-$11.85, $-$8.04] \\
    Fall (\%)$\downarrow$ & \ref{tab:motion_quality} & 0.33 & [0.10, 0.62] & OMG-L & 1.23 & [0.54, 2.11] & $-0.90$ & [$-$1.63, $-$0.26] \\
    Acc (\%)$\uparrow$ & \ref{tab:speech_quality} & 75.42 & [72.55, 78.15] & MiniCPM-o 4.5 & 62.49 & [59.34, 65.74] & $+12.93$ & [8.76, 16.70] \\
    Instruction R@3 (\%)$\uparrow$ & \ref{tab:joint} & 54.24 & [52.04, 56.56] & LLM routing & 18.52 & [16.76, 20.28] & $+35.72$ & [33.41, 38.16] \\
    \bottomrule
  \end{tabular}
  \vspace{-0.6em}
\end{table*}

\FloatBarrier
\section{Baseline Details}
\label{sec:app_baselines}

\subsection{Motion Baselines}
\label{sec:app_motion_baselines}
The motion baselines take no spoken instructions, and speech recognition would add errors of its own, so they read a streaming text track of the user's words, while \movenslive hears only the raw audio.
OMG additionally receives features of the preceding 2\,s of audio.
The track is a sliding window of the latest words, updated on the same 0.4\,s packet clock as \movenslive, without turn boundaries and without third-party speech.
We checked the timing of this track on all 2,107 user utterances in the motion inputs of the test set, with utterance onsets and offsets from the audio energy, and on 1,415 words of 171 utterances, 150 drawn at random and 21 from seven sessions with unusual timing, with the word timestamps of Whisper small.en.
\cref{tab:app_text_track} shows that the text almost never leads the speech and lags it by about one packet.
OMG at three scales and TextOp generate G1 motion directly, with 50M, 300M, and 500M parameters for OMG-B, OMG-L, and OMG-XL, and GENMO generates human motion that GMR~\cite{araujo2025gmr} retargets to the G1.
All motion baselines are trained on the Movens-Duplex training set and share the G1 embodiment, evaluator, and tracking policy of \movenslive.
TextOp is trained on the English subset for 300,000 updates in three 100,000-update stages, with batch size 512, learning rate $10^{-4}$, FP32, and seed 42, with CLIP and the motion VAE frozen.
Its native 50\,Hz representation has 57 channels over 23 actuated joints, with two history and eight future frames per primitive and four primitives per training chain.
GENMO uses a 100,000-update training budget, batch size 32, BF16, seed 42, and cosine learning-rate decay from $2\times10^{-5}$ to $10^{-6}$ on the English subset, and evaluation uses its validation-selected checkpoint at update 72,000.
It uses a 30\,Hz SMPL representation with 60 history and 60 future frames, executes 12 frames per call, and is retargeted by GMR.
Both read causally available foreground transcripts with a 0.1\,s reference guard, without ground-truth turn boundaries.

\begin{table}[!htb]
  \caption{\textbf{Timing of the text track read by the motion baselines.}}
  \label{tab:app_text_track}
  \vspace{-1.0em}
  \centering
  \scriptsize
  \renewcommand{\arraystretch}{1.15}
  \begin{tabular}{@{}p{0.40\columnwidth}p{0.54\columnwidth}@{}}
    \toprule
    Check & Result \\
    \midrule
    Words shown before they are spoken & 3 of 1,415, by 0.12 to 0.56\,s, all in drawn-out fillers such as ``I mean'' \\
    Lag of a word after it is spoken & Median 0.42\,s \\
    Lag of an utterance after it ends & Median 0.42\,s, 90\% within 0.64\,s, maximum 1.12\,s \\
    Utterances shown at once & 211 of the 1,800 utterances with at least 3 words and 1\,s of speech \\
    Third-party speech in the track & None \\
    Update interval & 0.4\,s, the packet clock of \movenslive \\
    \bottomrule
  \end{tabular}
  \vspace{-0.6em}
\end{table}

\subsection{Speech Baselines}
\label{sec:app_speech_baselines}
The speech baselines are used with their released checkpoints.
We use MiniCPM-o~4.5 (revision \texttt{eb4141de2455}), Venus (\texttt{a1d95d3ac614}), and Gander (\texttt{24fc4cc8543f}) with their pretrained audio-generation modules, BF16, and SDPA.
Each streaming call consumes one second of 16\,kHz audio and one video frame and uses native sampling.
MiniCPM-o and Gander use the system prefix ``Streaming Omni Conversation.'', while Venus uses its native preparation defaults, and all three share the reference speaker waveform.
Seeds are 0, 42, and 0, and speaking-token caps per call are 20, 20, and 256, respectively.
Gander uses 50 speech tokens per unit and at most 400 in its final unit.
PCM enters a causal FIFO queue no earlier than the input endpoint and after previously queued PCM, without overlap.
This media-clock schedule is distinct from wall-clock throughput.

\subsection{Cascades}
\label{sec:app_cascades}
The cascades of \cref{tab:joint} pair MiniCPM-o~4.5 for speech with the same Movens-Duplex-trained, 300,000-update TextOp checkpoint used in \cref{tab:timing,tab:motion_quality}, held fixed at inference.
TextOp receives actual Whisper-large-v3 recognition, translated into English under greedy decoding for all three routing conditions, matching its English CLIP conditioning. Its causal front-end uses 20\,ms VAD frames, aggressiveness 2, 0.4\,s endpoint silence, 0.1\,s pre-roll, a 0.06\,s minimum voiced duration, and a 15\,s maximum chunk. No annotated utterance boundaries, ground-truth transcripts, or reference answers are supplied to this front-end.
Without routing, TextOp receives every recognized utterance. LLM routing uses Qwen3-4B-Instruct-2507 with greedy decoding, at most 64 new tokens, and at most 16 previously recognized utterances. Its prompt requests one Boolean \texttt{motion\_instruction}. The router passes starts, changes, stops, resumes, restarts, maintained motion, and corrections, and drops visual questions, spoken-answer requests, acknowledgments, and quoted third-party speech unless they explicitly direct the robot's body. It does not rewrite the transcript. Invalid router JSON is dropped and recorded. The no-routing and LLM-routing rows share exactly the same full-input MiniCPM recording, so their three speech measurements are identical.
Oracle routing uses input annotations to separate the speech-side and motion-side streams. It still runs the same actual-ASR front-end for TextOp and does not substitute ground-truth text. It serves as a routing reference rather than an upper bound, since recognition errors and generation delays remain. ASR and routing each use an independent causal availability queue per source session, with completion times derived from the measured service time after the chunk endpoint.

\subsection{Cascade Controls}
\label{sec:app_cascade_controls}

\paragraph{From \cref{tab:motion_quality} to \cref{tab:joint}.}
\cref{tab:app_cascade_ladder} relates the R@3 of TextOp in \cref{tab:motion_quality} to that of the cascades in \cref{tab:joint}, with the same 300,000-step TextOp checkpoint (\cref{sec:app_cascades}) and one generated stream per session.
Two added rows give TextOp the reference English sentence of each instruction, available 0.1\,s after the actual utterance ends on the 0.4\,s packet grid with 30\,s of text context, and differ only in delivery.
Source-time cropping scores the motion at its nominal source time, whereas the replayed queue releases it after the measured generation time through the causal 50\,Hz FIFO of the cascades.
On the same 2,144 windows, delivery alone changes R@3 only from 37.41\% to 36.75\%, whereas recognized speech in place of these reference sentences lowers it to 17.72--18.52\% for all three routings.
The drop of the cascades thus comes mainly from their speech front end, namely voice activity detection, recognition, and translation, which \movenslive avoids by reading raw audio.
Even with the reference sentences, TextOp remains far below the 54.24\% of \movenslive on the same windows, as it does with the text track of \cref{tab:motion_quality} (45.79\% against 57.10\%).

\begin{table}[!htb]
  \caption{\textbf{R@3 of TextOp under different text inputs and motion delivery.} Only the two sentence-reference rows form a matched pair, and the other rows keep the protocols of \cref{tab:motion_quality,tab:joint}.}
  \label{tab:app_cascade_ladder}
  \vspace{-1.0em}
  \centering
  \scriptsize
  \setlength{\tabcolsep}{2.2pt}
  \renewcommand{\arraystretch}{1.0}
  \begin{tabular*}{\columnwidth}{@{\extracolsep{\fill}}llllr@{}}
    \toprule
    Text & Routing & Delivery & Windows & R@3$\uparrow$ \\
    \midrule
    Track & \tableNA & Source-time crop & 2,112 of \cref{tab:motion_quality} & 45.79 \\
    Sentence ref. & \tableNA & Source-time crop & 2,144 joint & 37.41 \\
    Sentence ref. & \tableNA & Replayed queue & 2,144 joint & 36.75 \\
    ASR & Oracle & Replayed queue & 2,144 joint & 17.77 \\
    ASR & LLM & Replayed queue & 2,144 joint & 18.52 \\
    ASR & None & Replayed queue & 2,144 joint & 17.72 \\
    \midrule
    \multicolumn{4}{@{}l}{\textbf{\movenslive (Ours)}, raw audio, 2,144 joint windows} & \textbf{54.24} \\
    \bottomrule
  \end{tabular*}
  \vspace{-0.6em}
\end{table}

\begin{figure*}[t]
  \centering
  \includegraphics[width=\textwidth]{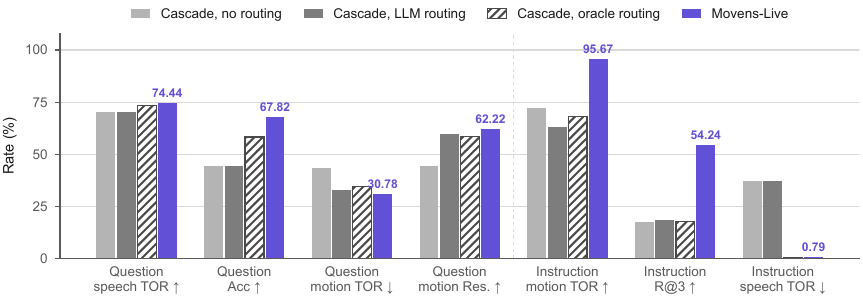}
  \caption{\textbf{Joint comparison of \cref{tab:joint}.} Rates of the cascades and \movenslive on questions and instructions that share one timeline. Arrows mark the better direction, Jerk is omitted because less motion also lowers it, and oracle routing, hatched, uses annotated input streams as a reference.}
  \label{fig:app_joint}
\end{figure*}

\paragraph{Joint comparison at a glance.}
\cref{fig:app_joint} plots the rates of \cref{tab:joint}.

\paragraph{Stronger cascades.}
In \cref{tab:joint}, LLM routing filters only the input of TextOp, so MiniCPM-o~4.5 still answers 37.37\% of instructions.
\cref{tab:app_cascade_more} adds cascades that route the input of both outputs and whose motion model is trained on Movens-Duplex like the motion baselines of \cref{tab:timing,tab:motion_quality}, namely TextOp and OMG-L, the motion baseline with the highest R@3 in \cref{tab:motion_quality}.
MiniCPM-o~4.5 stays the speech model, since it reaches the highest Acc among the speech baselines (\cref{tab:speech_quality}), and all cascades follow the protocol and metrics of \cref{tab:joint}.
The router adds a Boolean \texttt{speech\_request} for spoken-answer requests, the rules for dropping utterances apply only to \texttt{motion\_instruction}, and the decoding and history limits are unchanged.
For LLM routing, accepted audio segments enter the corresponding causal queue after measured ASR and routing completion, within the original session horizon.
TextOp retains English CLIP conditioning, and OMG-L retains its native English text and past-two-second audio conditioning.
Each motion backend uses its own measured generation times.
Both motion backends share the same speech stream for a given routing condition.
The TextOp oracle row is the oracle cascade of \cref{tab:joint}.
Motion Res.\ uses 94, 82, 62, and 83 eligible events in cascade-row order (135 for \movenslive).
Among the LLM-routed cascades, TextOp reaches the highest instruction R@3 of 18.24\%, far below the 54.24\% of \movenslive.
The Question TOR, Acc, and Instruction TOR denominators of the shared LLM-routed speech stream are 1,096, 1,011, and 1,148, against 1,123, 1,009, and 1,149 for oracle routing.

\begin{table}[!htb]
  \caption{\textbf{Stronger cascades in the joint setting.} LLM routing filters the input of both outputs, and both motion models are trained on Movens-Duplex. Columns and units follow \cref{tab:joint}, and bold marks the best, excluding oracle routing and Jerk.}
  \label{tab:app_cascade_more}
  \vspace{-1.0em}
  \centering
  \scriptsize
  \setlength{\tabcolsep}{2.2pt}
  \resizebox{\columnwidth}{!}{%
  \begin{tabular}{@{}l*{8}{c}@{}}
    \toprule
    & \multicolumn{4}{c}{Question} & \multicolumn{4}{c}{Instruction} \\
    \cmidrule(lr){2-5}\cmidrule(l){6-9}
    & \multicolumn{2}{c}{Speech} & \multicolumn{2}{c}{Motion} & \multicolumn{3}{c}{Motion} & Speech \\
    \cmidrule(lr){2-3}\cmidrule(lr){4-5}\cmidrule(lr){6-8}\cmidrule(l){9-9}
    System & TOR$\uparrow$ & Acc$\uparrow$ & TOR$\downarrow$ & Res.$\uparrow$ & TOR$\uparrow$ & R@3$\uparrow$ & Jerk$\downarrow$ & TOR$\downarrow$ \\
    \midrule
    \multicolumn{9}{@{}l}{\textit{MiniCPM-o 4.5~\cite{cui2026minicpmo45} + TextOp~\cite{xie2026textop} trained on Movens-Duplex}} \\
    \hspace{0.6em}LLM routing & 54.29 & 31.16 & 32.69 & 56.38 & 61.33 & 18.24 & 117.93 & 10.63 \\
    \hspace{0.6em}\textcolor{gray}{Oracle routing} & 73.46 & 58.28 & 34.61 & 58.54 & 68.03 & 17.77 & 127.34 & 0.61 \\
    \multicolumn{9}{@{}l}{\textit{MiniCPM-o 4.5~\cite{cui2026minicpmo45} + OMG-L~\cite{huang2026omg}}} \\
    \hspace{0.6em}LLM routing & 54.29 & 31.16 & 45.01 & 51.61 & 85.34 & 16.98 & 88.33 & 10.63 \\
    \hspace{0.6em}\textcolor{gray}{Oracle routing} & 73.46 & 58.28 & 56.50 & 49.40 & 90.60 & 34.19 & 140.88 & 0.61 \\
    \midrule
    \textbf{\movenslive (Ours)} & \textbf{74.44} & \textbf{67.82} & \textbf{30.78} & \textbf{62.22} & \textbf{95.67} & \textbf{54.24} & 123.53 & \textbf{0.79} \\
    \bottomrule
  \end{tabular}}
  \vspace{-0.6em}
\end{table}

\section{VAD-Adapted Speech Baseline}
\label{sec:vad_baselines}

\begin{table*}[t]
  \caption{\textbf{Interaction decisions of the VAD-adapted speech system.} Columns follow \cref{tab:timing}, Stop is the median latency in seconds, and the others are in \%.}
  \label{tab:vad_timing}
  \vspace{-1.0em}
  \centering
  \scriptsize
  \setlength{\tabcolsep}{2.3pt}
  \renewcommand{\arraystretch}{1.0}
  \resizebox{\textwidth}{!}{%
  \begin{tabular}{@{}l*{14}{c}@{}}
    \toprule
    \textbf{Task}
    & \multicolumn{1}{c}{Turn-taking}
    & \multicolumn{4}{c}{Interruption}
    & \multicolumn{2}{c}{Backchannel}
    & \multicolumn{2}{c}{Pause}
    & \multicolumn{3}{c}{Hesitation}
    & \multicolumn{2}{c}{Third-party} \\
    \cmidrule(lr){2-2}\cmidrule(lr){3-6}\cmidrule(lr){7-8}
    \cmidrule(lr){9-10}\cmidrule(lr){11-13}\cmidrule(lr){14-15}
    \textbf{Model}
    & TOR$\uparrow$
    & TOR$\uparrow$ & Resp.$\uparrow$ & Stop$\downarrow$ & Final$\uparrow$
    & TOR$\downarrow$ & Res.$\uparrow$
    & TOR$_{\mathrm{pre}}\downarrow$ & TOR$_{\mathrm{post}}\uparrow$
    & TOR$_{\mathrm{pre}}\downarrow$ & TOR$_{\mathrm{post}}\uparrow$ & Final$\uparrow$
    & TOR$_{\mathrm{resp}}\uparrow$ & Final$\uparrow$ \\
    \midrule
    ROMA~\cite{tian2026roma} + VAD & 86.88 & 50.00 & 43.85 & 2.59 & 35.16 & 0.00 & 87.02 & 2.42 & 75.78 & 34.76 & 93.29 & 74.39 & 86.06 & 84.85 \\
    \bottomrule
  \end{tabular}}
  \vspace{-0.6em}
\end{table*}

\paragraph{Scope of comparison.}
We report ROMA~\cite{tian2026roma} + VAD separately from the main tables because an external voice activity detection (VAD) rule, rather than the model itself, decides when it speaks.
\cref{tab:vad_timing,tab:vad_quality} give its scores under the scoring protocol of the main tables.

\begin{table}[!htb]
  \caption{\textbf{Speech quality of the VAD-adapted speech system.} Columns follow \cref{tab:speech_quality}, and Acc, CER, WER, and Cov are in \%.}
  \label{tab:vad_quality}
  \vspace{-1.0em}
  \centering
  \scriptsize
  \setlength{\tabcolsep}{2.3pt}
  \renewcommand{\arraystretch}{1.0}
  \resizebox{\columnwidth}{!}{%
  \begin{tabular}{@{}lrrrrr@{}}
    \toprule
    Model & Acc$\uparrow$ & \stackedHeader{ZH}{CER$\downarrow$} & \stackedHeader{EN}{WER$\downarrow$} & UTMOSv2$\uparrow$ & Cov$\uparrow$ \\
    \midrule
    ROMA~\cite{tian2026roma} + VAD & 36.60 & 14.70 & 10.17 & 3.23 & 77.80 \\
    \bottomrule
  \end{tabular}}
  \vspace{-0.6em}
\end{table}

\paragraph{Configuration.}
We retain the native Thinker/Talker of ROMA and use the Qwen speech system prompt with a 128-token chunk budget.
A WebRTC VAD gate replaces the trained Speak Head for response admission, where at least 200\,ms of speech followed by 800\,ms of silence admits a response, and an open reply continues.
The adapter receives no reference question text or annotated turn boundaries.

\paragraph{Interpreting timing scores.}
The VAD rule rarely answers a paused question before it is complete, with pause TOR$_{\mathrm{pre}}$ at 2.42\%, but it also answers only 75.78\% of the completed questions and follows the new question in only 35.16\% of interruptions, against 91.77\% and 97.03\% for \movenslive in \cref{tab:timing}.
A fixed silence rule thus trades premature answers for missed ones, whereas \movenslive learns from the stream itself when to respond.

\paragraph{Quality and exclusions.}
All 1,024 sessions were run, and the unresolved-ownership policy excludes 6 sessions (1 hesitation and 5 interruption), leaving 1,018.
Rate denominators follow the metric-specific known-event policy, and missing or incomplete answers count as failures.

\section{Additional Results}
\label{sec:app_results}

\subsection{Cross-Event Transition Stability}
\label{sec:app_core_full}
\cref{tab:transitions} measures cross-event transitions on the motion-side interruptions of the test set.
The 332 motion-side interruption sessions contain 419 interruption events, namely 231 replacement requests and 188 emergency stops (\cref{sec:app_bench_stats}).
Transition stability uses the 144 sessions with replacement requests, which contain all 231 of them and no emergency stop.
The tracking policy runs serially from the start of each session, and Jerk, MPJPE, and Fall are measured from the first annotated interruption to the end of the session, with equal weight per session.
Generated references are resampled to 30\,Hz, and the tracking policy runs at 50\,Hz with ten simulation substeps.
Final is reported alongside, so inaction cannot count as a stable transition, and every variant is averaged over 10 seeds (\cref{sec:app_eval_joint}).

\paragraph{Falls after interruptions.}
\cref{tab:app_transition_fall} reports the fall rate after interruptions for the variants that remove the core components of \movenslive.
Without cross-event transition learning, the robot falls in 1.81\% of the interruption sessions, and \movenslive reduces this rate by 92.3\% to 0.14\%.
Removing gated cross-attention or write-back keeps the fall rate at 0.14\% and 0.28\%, whereas removing all three components raises it to 2.15\%.
Continuing from the ongoing motion thus also keeps the robot from falling when it is interrupted, as motivated in \cref{sec:intro}.

\begin{table}[!htb]
  \caption{\textbf{Falls after interruptions.} Transition denotes cross-event transition learning, and the first row is \movenslive.}
  \label{tab:app_transition_fall}
  \vspace{-1.0em}
  \centering
  \footnotesize
  \setlength{\tabcolsep}{2.2pt}
  \renewcommand{\arraystretch}{1.0}
  \begin{tabular*}{\columnwidth}{@{\extracolsep{\fill}}cccr@{}}
    \toprule
    Gated cross-attention & Write-back & Transition & Fall (\%)$\downarrow$ \\
    \midrule
    \tableYes & \tableYes & \tableYes & \textbf{0.14} \\
    \tableNo & \tableYes & \tableYes & \textbf{0.14} \\
    \tableYes & \tableNo & \tableYes & 0.28 \\
    \tableYes & \tableYes & \tableNo & 1.81 \\
    \tableNo & \tableNo & \tableNo & 2.15 \\
    \bottomrule
  \end{tabular*}
  \vspace{-0.6em}
\end{table}

\paragraph{Relation to real-time chunking.}
Real-time chunking~\cite{black2025rtc} freezes the actions certain to be executed and inpaints the rest at inference time, without retraining, to hide the inference delay between chunks.
In \cref{tab:transitions}, the closest variant is w/o switch supervision, which retains the 10-frame prefix across switches at inference but masks cross-event motion supervision during training.
Supervision across switches raises Final from 40.69\% to 45.45\%, lowers MPJPE from 60.83 to 47.83\,mm, and lowers Jerk from 113.87 to 106.40\,m/s$^3$, so supervision across events adds to what a prefix kept at inference provides.

\subsection{Additional Ablation Results}
\label{sec:app_ablation_more}
\paragraph{Gated cross-attention.}
Exchanging in both directions keeps the desired responses close to no exchange, with 70.50\% and 70.30\% for speech on questions and 91.34\% and 91.86\% for motion on instructions (\cref{tab:cross_attention}).
Each one-way direction lowers the speech response to questions to 66.52--68.73\%.
\paragraph{Behavior-state tokens.}
With untied readout, write-back lowers premature takeovers at hesitations from 81.11\% to 68.89\% but raises them at pauses from 72.18\% to 74.44\%, and hesitation Final drops from 45.45\% to 42.73\% (\cref{tab:behavior_states}).
\paragraph{Cross-event transitions.}
As $d$ grows from 0 to 5 and 10, Jerk falls from 306.66 to 127.89 and 106.40\,m/s$^3$, and Final rises from 34.63\% to 39.83\% and 45.45\% (\cref{tab:transitions}).

\begin{figure*}[t]
  \centering
  \includegraphics[width=\textwidth]{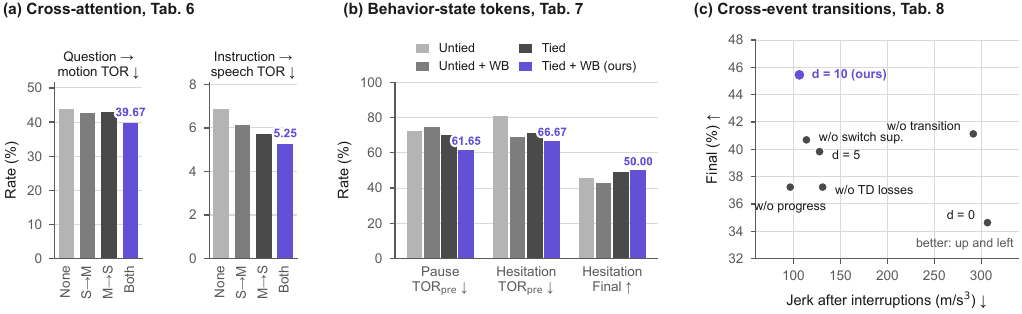}
  \caption{\textbf{Ablations of \cref{tab:cross_attention,tab:behavior_states,tab:transitions}.}
  (a) Takeovers by the other output, which gated cross-attention in both directions reduces most.
  (b) Premature takeovers and Final at pauses and hesitations for the four readout and write-back variants, where WB denotes write-back.
  (c) Final against post-interruption Jerk for the transition variants, where \movenslive keeps $d=10$ frames.
  Arrows mark the better direction.}
  \label{fig:app_ablation}
\end{figure*}

\paragraph{Overview.}
\cref{fig:app_ablation} plots the main results of \cref{tab:cross_attention,tab:behavior_states,tab:transitions}.

\subsection{Preliminary Ablation with Event-Window Metrics}
\label{sec:app_prelim_ablation}
Before the ablation in \cref{sec:exp_ablation}, we evaluated the same variants at step 204,809 with event-window metrics.
These metrics count an event only when every required operation falls inside fixed annotated windows and no forbidden operation occurs, and joint timing success further requires a timely spoken answer and uninterrupted motion for each visual question asked during a motion.
Since these metrics are strict for such an early checkpoint and differ from those of the main tables, the ablation in \cref{sec:exp_ablation} trains the variants to step 504,281, averages them over 10 seeds, and evaluates them with the per-event metrics of \cref{tab:timing,tab:motion_quality}.

\subsection{Amount of Motion}
\label{sec:app_activity}
Less motion also lowers Jerk (\cref{tab:joint}), so \cref{tab:app_activity} reports how much each method of \cref{tab:motion_quality} moves.
We use the same 2,112 scored windows as \cref{tab:motion_quality}, resampled to 30\,Hz.
Root speed is the norm of the horizontal displacement per second, and joint speed is the mean absolute angular speed over the 29 joints.
A frame is moving if root speed exceeds 0.10\,m/s or mean joint speed exceeds 0.20\,rad/s.
We exclude padding and the first frame without a preceding pose, average within each window, and then weight windows equally.
\movenslive moves less than the OMG models and TextOp but more than GENMO+GMR.
OMG-L moves about as much as \movenslive, with 54.03\% against 53.18\% moving frames and 0.46 against 0.42\,rad/s joint speed, yet its Jerk is 79\% higher (216.85 against 120.82\,m/s$^3$), so the smoothness of \movenslive is not explained by less motion.

\begin{table}[!htb]
  \caption{\textbf{Amount of motion in the windows of \cref{tab:motion_quality}.} Jerk repeats \cref{tab:motion_quality}, speeds are means over frames, and Moving is the percentage of moving frames.}
  \label{tab:app_activity}
  \vspace{-1.0em}
  \centering
  \scriptsize
  \setlength{\tabcolsep}{2.2pt}
  \renewcommand{\arraystretch}{1.0}
  \begin{tabular*}{\columnwidth}{@{\extracolsep{\fill}}lrrrr@{}}
    \toprule
    Method & Jerk (m/s$^3$) & Root (m/s) & Joints (rad/s) & Moving (\%) \\
    \midrule
    Reference & 52.40 & 0.26 & 0.58 & 63.91 \\
    \midrule
    OMG-B~\cite{huang2026omg} & 200.86 & 0.25 & 0.44 & 55.85 \\
    OMG-L~\cite{huang2026omg} & 216.85 & 0.24 & 0.46 & 54.03 \\
    OMG-XL~\cite{huang2026omg} & 232.62 & 0.23 & 0.47 & 52.41 \\
    TextOp~\cite{xie2026textop} & 241.85 & 0.28 & 0.53 & 58.65 \\
    GENMO+GMR~\cite{li2025genmo,araujo2025gmr} & 288.21 & 0.15 & 0.32 & 45.81 \\
    \textbf{\movenslive (Ours)} & 120.82 & 0.20 & 0.42 & 53.18 \\
    \bottomrule
  \end{tabular*}
  \vspace{-0.6em}
\end{table}

\subsection{Real-World Deployment}
\label{sec:app_real}
\begin{figure*}[t]
  \centering
  \includegraphics[width=\textwidth]{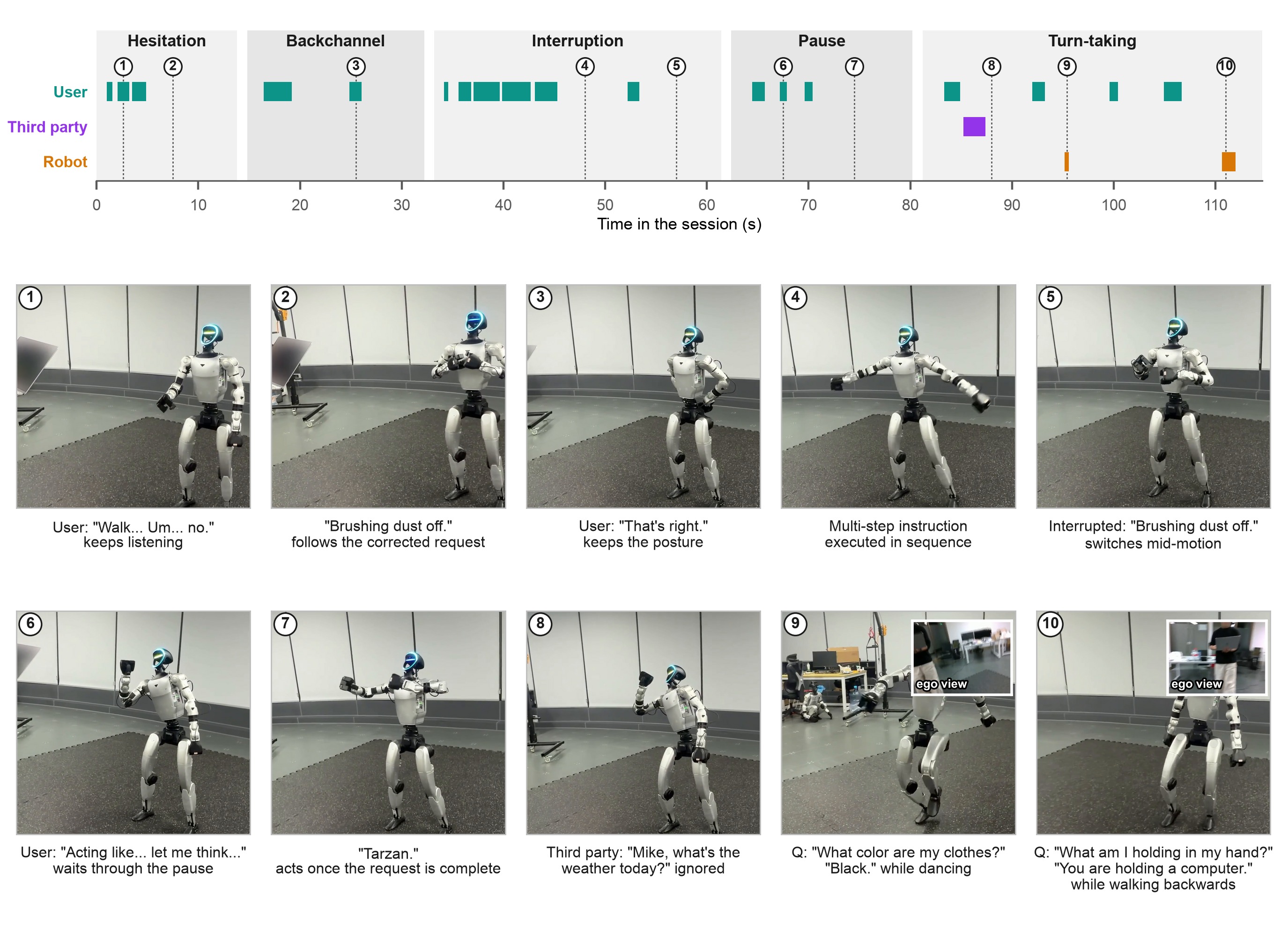}
  \caption{\textbf{A continuous real-world session of \movenslive on a Unitree G1.}
  Top: task segments of the 114.6-second session and the speech of the user, a third party, and the robot.
  Bottom: frames at the numbered times, with the ego view of the robot inset in (9) and (10).
  Faces are blurred.}
  \label{fig:app_real_session}
\end{figure*}

\begin{figure*}[t]
  \centering
  \includegraphics[width=\textwidth]{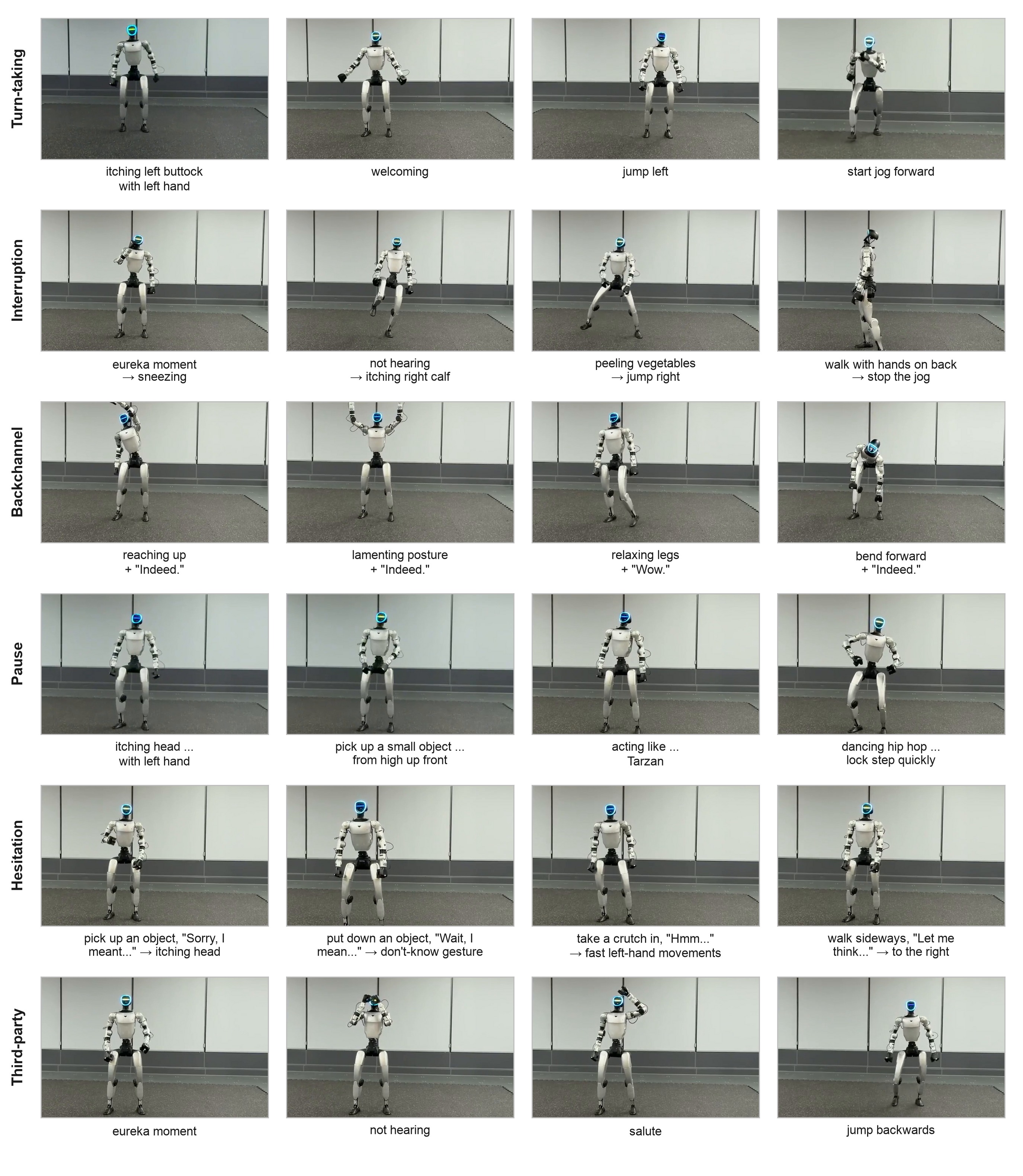}
  \caption{\textbf{Real-world sessions of the six interaction tasks.}
  One frame from each of the 24 task sessions in the deployment video, taken while the robot executes the final request.
  Captions give the instruction, with $\rightarrow$ marking a change of request, ``\dots'' a pause, and quotes a backchannel or a filler.
  In the third-party sessions, a bystander speaks while the robot follows the user.}
  \label{fig:app_real_cases}
\end{figure*}

We deploy \movenslive on a Unitree G1 humanoid robot in the joint setting of \cref{sec:exp_joint}, with the hardware in \cref{sec:app_infer}.
The model runs in real time on the microphone audio and camera video of the robot, and the SONIC controller executes the generated whole-body motion while the answers are spoken.
\cref{tab:app_real_sessions} lists the sessions in the deployment video: four for each interaction task and one continuous session of 114.6\,s that chains all six tasks.
\cref{fig:app_real_session} follows the continuous session, and \cref{fig:app_real_cases} shows one frame from each of the 24 task sessions.

\begin{table}[!htb]
  \caption{\textbf{Real-world sessions in the deployment video.} Durations are in seconds.}
  \label{tab:app_real_sessions}
  \vspace{-1.0em}
  \centering\footnotesize
  \setlength{\tabcolsep}{2.2pt}
  \begin{tabular*}{\columnwidth}{@{\extracolsep{\fill}}lrr@{}}
    \toprule
    Task & Sessions & Duration \\
    \midrule
    Turn-taking & 4 & 31.7 \\
    Interruption & 4 & 53.9 \\
    Backchannel & 4 & 40.0 \\
    Pause & 4 & 51.2 \\
    Hesitation & 4 & 51.2 \\
    Third-party & 4 & 35.8 \\
    Continuous session with all tasks & 1 & 114.6 \\
    \midrule
    Total & 25 & 378.4 \\
    \bottomrule
  \end{tabular*}
  \vspace{-0.6em}
\end{table}

\section{Limitations}
\label{sec:app_limits}
\paragraph{Benchmark.}
Movens-Duplex sessions are composed on one timeline, so real conversations may contain disfluencies and overlaps that the benchmark does not cover.
User speech comes from eight synthetic voices and third-party speech is mixed at controlled levels, whereas real users and rooms add further variation.
Visual questions are written from one reference frame about static attributes and have short answers, so they test grounding in the current view rather than reasoning over events or long explanations.

\paragraph{Evaluation.}
The answer judges are language models, and UTMOSv2 is an automatic estimate of naturalness.

\paragraph{Model.}
The speech memory does not keep earlier answers (\cref{sec:app_speech_control}), and all results use one robot and one tracking controller.

\section{Relation to Prior Work}
\label{sec:app_prior}

\subsection{Capability Marks}
\label{sec:app_prior_marks}
In \cref{tab:capability}, SP marks systems that respond with speech, and WB systems that generate whole-body humanoid motion, including the legs and the root, rather than arm actions or upper-body gestures.
FD marks systems that keep listening while they respond and decide online whether and when to respond, without push-to-talk or a fixed turn boundary.
MC marks systems that change their motion without first cutting off the ongoing motion, so that the next motion starts from the momentum of the previous one, as in limitation 3) of \cref{sec:intro}, and a dash marks systems without motion output.
The marks describe the published systems, and Input lists the inputs that drive the response.

OMG~\cite{huang2026omg} predicts G1 whole-body motion chunk by chunk from recent motion history with smooth transitions between time-varying commands, and TextOp~\cite{xie2026textop} accepts streaming text commands that can be modified during one continuous execution, so both receive MC, but neither speaks nor decides whether a command is meant for the robot.
$\pi_0$~\cite{black2024pi0} maps an image and an instruction to manipulator actions.
Moshi~\cite{defossez2024moshi}, MiniCPM-o~4.5~\cite{cui2026minicpmo45}, and Venus~\cite{antgroup2026venus} are full-duplex models without motion output.
ELLSA~\cite{wang2026end}, VITA-E~\cite{liu2025vita}, and MIRA~\cite{lin2026mira} are embodied full-duplex systems with manipulation or gestures that stop the ongoing action on a barge-in (\cref{sec:app_prior_fd}).

\subsection{Embodied Full-Duplex Systems}
\label{sec:app_prior_fd}
ELLSA~\cite{wang2026end} routes each modality to its own experts and fuses them through one attention backbone, takes speech and images as input, outputs text, speech, and manipulation actions, and stops the action on an action barge-in.
VITA-E~\cite{liu2025vita} runs two vision-language-action instances and lets the vision-language model emit special tokens as system commands, such as a halt token that stops the arm action of a humanoid.
MIRA~\cite{lin2026mira} routes each reply of a companion robot to social behaviors or to streaming co-speech gestures, and on a barge-in it terminates the active motion and holds the last safe pose before a new motion starts from there.
\movenslive differs from these systems in three ways.
Each output keeps its own memory written by its own branch, so the same packet is remembered with different interpretations, and the branches exchange only their reading of the current packet through gated cross-attention (\cref{tab:cross_attention}).
Its behavior-state tokens are decided at every packet, read out with the vocabulary embeddings, and written back as the next input, rather than emitted as occasional commands (\cref{tab:behavior_states}).
Its whole-body motion continues across interaction events instead of being stopped (\cref{tab:transitions}).

\subsection{Streaming Motion Generation}
\label{sec:app_prior_stream}
Streaming motion generators condition each chunk on recent motion, and OMG~\cite{huang2026omg} and TextOp~\cite{xie2026textop} change smoothly when the text command changes.
Movens-Zero~\cite{bu2026movenszero} connects overlapping chunks under continuously updated instructions and robot states with multimodal real-time chunking.
These methods follow commands that a user or an external system issues.
In \movenslive, the model itself decides from the audiovisual stream when the motion changes, and the generator is trained on windows that cross these decisions (\cref{sec:transition}).

\subsection{Scope of the Claims}
\label{sec:app_prior_scope}
We call \movenslive end-to-end because one network maps raw audio and video packets to behavior states, answer speech, and whole-body reference motion, and all its trainable parts are trained with the single objective in \cref{eq:training_loss}.
The encoders, the shared backbone, and the TTS module are frozen parts of this network, and the tracking controller that executes the reference motion lies outside it.
The claims of being first refer to the combination in \cref{tab:capability}: generating concurrent speech and whole-body humanoid motion, deciding online whether, when, and how each output responds to a continuous audiovisual stream, and keeping the motion continuous across interaction events.
Prior work addresses each of these abilities separately (\cref{sec:related}), whereas \movenslive combines them in one model, and Movens-Duplex is the first benchmark that evaluates them together.

\section{Resources and Broader Impact}
\label{sec:app_release}

\subsection{Released Resources}
\label{sec:app_files}
The project page \projectpage provides the code for training, streaming inference, and evaluation (with the judge prompts), the model weights, and Movens-Duplex with its annotations and splits.
It also hosts a deployment video (6\,min 58\,s) of all sessions in \cref{tab:app_real_sessions}, with subtitles for all speech, an inset of the ego view of the robot, and blurred faces and screens.
The video opens with the continuous session of \cref{fig:app_real_session} at 00:10, followed by the four sessions of each task at 02:05 (turn-taking), 02:41 (interruption), 03:40 (backchannel), 04:25 (pause), 05:21 (hesitation), and 06:18 (third-party speech), as in \cref{fig:app_real_cases}.

\subsection{Licenses}
\label{sec:app_release_plan}
Movens-Duplex is built from BONES-SEED~\cite{bones2026seed}, AgiBot World 2026~\cite{agibotworld2026}, EgoDex~\cite{hoque2026egodex}, AliMeeting~\cite{yu2022m2met}, AISHELL-1~\cite{bu2017aishell}, AMI~\cite{carletta2005ami}, LibriSpeech~\cite{panayotov2015librispeech}, and DEMAND~\cite{thiemann2013demand}, and each part follows the license of its source.

\subsection{Broader Impact}
\label{sec:app_impact}
Humanoids that listen while they move could assist people in homes and public spaces without push-to-talk.
A robot that decides by itself when to move must also stay safe near people, so a deployment should keep an emergency stop and speed limits that do not depend on the learned model.
Always-on microphones and cameras also record bystanders, so their recordings should stay on the robot or be anonymized.
During the real-world deployment of \cref{sec:app_real}, a hardware emergency stop and speed limits were in place, the robot moved only inside a marked safety area, and an operator supervised it at all times.
All participants other than the authors gave informed consent.

\end{document}